\documentclass{article} % For LaTeX2e
\let\MukaStandardAddContentsLine\addcontentsline
\PassOptionsToPackage{table}{xcolor}
\usepackage{iclr2027_conference}
\setcitestyle{yysep={,}}
\let\addcontentsline\MukaStandardAddContentsLine

\usepackage{amsmath,amsfonts,bm}

\def\eqref#1{equation~\ref{#1}}
\def\1{\bm{1}}

\DeclareMathAlphabet{\mathsfit}{\encodingdefault}{\sfdefault}{m}{sl}
\SetMathAlphabet{\mathsfit}{bold}{\encodingdefault}{\sfdefault}{bx}{n}

\usepackage{hyperref}
\usepackage{url}
\usepackage{graphicx}
\usepackage{muka_theme}
\usepackage{placeins}
\usepackage{caption}

\newcommand{\rev}[1]{#1}

\DeclareMathSizes{7.5}{7}{5}{5}
\DeclareMathSizes{8.6}{8.6}{6.01997}{5}
\DeclareMathSizes{6.01997}{6.01997}{5}{5}
\DeclareMathSizes{8.4}{8.4}{5.87997}{5}
\DeclareMathSizes{9.4}{9.4}{7}{5}
\DeclareMathSizes{9.2}{9.2}{6}{5}
\DeclareMathSizes{7.7}{7.7}{5.38997}{5}
\DeclareMathSizes{7.6}{7.6}{5.32}{5}

\iclrfinalcopy

\MukaTitleText{TOWER: A Physically Grounded Benchmark for Contact-Rich, Long-Horizon Bimanual Manipulation}
\MukaAuthorList{%
  \mbox{\bfseries Chak-Wing Mak}\MukaRole{1,3,*},
  \mbox{\bfseries Zewen Yang}\MukaRole{1,3,*},
  \mbox{\bfseries Xiaojie Zhang}\MukaRole{2,*,\ensuremath{\dagger}},
  \mbox{\bfseries Guanyu Zhu}\MukaRole{3},
  \mbox{\bfseries Yuhan Rui}\MukaRole{3},
  \mbox{\bfseries Yu-Kai Wang}\MukaRole{1},
  \mbox{\bfseries Yinyu Wu}\MukaRole{1},
  \mbox{\bfseries Chuyao Fu}\MukaRole{3},
  \mbox{\bfseries Kuangzhi Ge}\MukaRole{3},
  \mbox{\bfseries Shengjie Gao}\MukaRole{3},
  \mbox{\bfseries Kevin Zhang}\MukaRole{1,3},
  \mbox{\bfseries Xiaowei Chi}\MukaRole{3},
  \mbox{\bfseries Yike Guo}\MukaRole{2},
  \mbox{\bfseries Sirui Han}\MukaRole{2,\ensuremath{\ddagger}},
  \mbox{\bfseries Shanghang Zhang}\MukaRole{1,\ensuremath{\ddagger}}}
\MukaAffiliation{\mdseries
  \textsuperscript{1}State Key Laboratory of Multimedia Information Processing, School of Computer Science, Peking University\\
  \textsuperscript{2}The Hong Kong University of Science and Technology\\
  \textsuperscript{3}Muka Robotics}
\MukaRoleNotes{\textsuperscript{*}Equal contribution~\textperiodcentered~\textsuperscript{\ensuremath{\dagger}}Project leader~\textperiodcentered~\textsuperscript{\ensuremath{\ddagger}}Corresponding authors.}
\MukaMetaRows{%
  \TowerResource{https://tower-benchmark.com}%
    {\includegraphics[height=11.4pt]{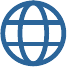}}{Project Page}\\
  \TowerResource{https://huggingface.co/tower-benchmark}%
    {\includegraphics[trim=24bp 31bp 24bp 31bp,height=11.4pt]{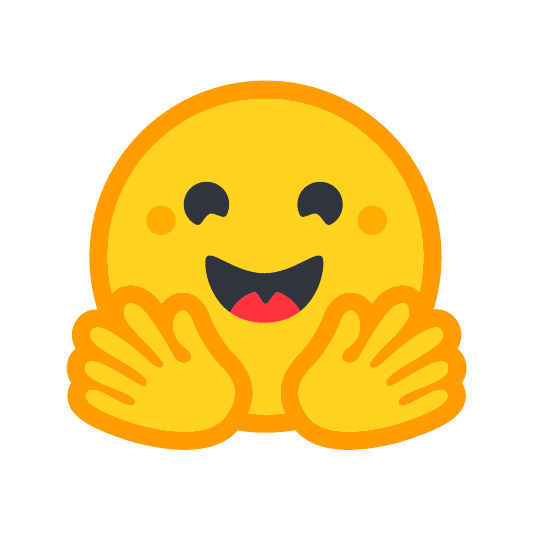}}{Hugging Face}\\
  \TowerResource{https://github.com/tower-benchmark/TOWER}%
    {\includegraphics[height=11.4pt]{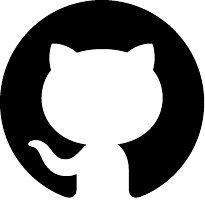}}{GitHub}}

\title{TOWER: A Physically Grounded Benchmark for Contact-Rich, Long-Horizon Bimanual Manipulation}
\author{Chak-Wing Mak, Zewen Yang, Xiaojie Zhang, Guanyu Zhu, Yuhan Rui, Yu-Kai Wang, Yinyu Wu, Chuyao Fu, Kuangzhi Ge, Shengjie Gao, Kevin Zhang, Xiaowei Chi, Yike Guo, Sirui Han, Shanghang Zhang}
\hypersetup{
  bookmarksdepth=2,
  pdftitle={TOWER: A Physically Grounded Benchmark for Contact-Rich, Long-Horizon Bimanual Manipulation},
  pdfauthor={Chak-Wing Mak, Zewen Yang, Xiaojie Zhang, Guanyu Zhu, Yuhan Rui, Yu-Kai Wang, Yinyu Wu, Chuyao Fu, Kuangzhi Ge, Shengjie Gao, Kevin Zhang, Xiaowei Chi, Yike Guo, Sirui Han, Shanghang Zhang},
  colorlinks=true,
  linkcolor=MukaBlue,
  citecolor=MukaBlue,
  urlcolor=MukaBlue,
  filecolor=MukaBlue,
  pdfborder={0 0 0}}

\begin{document}
% Capture hyperref's bookmark-aware \addcontentsline after \AtBeginDocument hooks run,
% keeping printed Supplementary Contents appendix-only while preserving all PDF bookmarks.
\makeatletter
\let\MukaAppendixAddContentsLine\addcontentsline
\renewcommand{\addcontentsline}[3]{%
  \begingroup
  \let\addtocontents\@gobbletwo
  \MukaAppendixAddContentsLine{#1}{#2}{#3}%
  \endgroup}%
\makeatother
\raggedbottom
\setlength{\abovedisplayskip}{6pt plus 1pt minus 2pt}
\setlength{\belowdisplayskip}{6pt plus 1pt minus 2pt}
\setlength{\abovedisplayshortskip}{3pt plus 1pt minus 1pt}
\setlength{\belowdisplayshortskip}{3pt plus 1pt minus 1pt}

\thispagestyle{firstpage}
\MukaTitleBlock{Complex robotic manipulation requires interpreting visual scenes and reasoning over physical interactions whose consequences compound across steps, yet existing benchmarks largely focus on short-horizon skills where actions remain weakly coupled. We introduce \TowerAbstractHighlight{TOWER}, a physically grounded benchmark for \mbox{contact-rich}, \mbox{long-horizon} bimanual manipulation, in which actions alter object contacts, structural stability, and the feasibility of subsequent interactions. Built on repeatable Jenga structures, TOWER defines six configurable task families spanning \TowerAbstractHighlight{bimanual coordination and tool use} across twelve \mbox{two- and three-layer} configurations, with 6,000 teleoperated real and 6,000 scripted simulated demonstrations. A~\mbox{measurement-grounded} \TowerAbstractHighlight{Real2Sim} pipeline calibrates scene geometry, camera views, robot dynamics, and contact friction to construct aligned simulated counterparts for scalable evaluation. Evaluating four policy architectures across 48 paired real--sim settings (960 human-scored rollouts), our \TowerAbstractHighlight{progress and disturbance metrics} uncover substantial partial completion ($11.9\%$--$77.5\%$) hidden by zero binary task success, lower progress in five of six tasks at greater height, and \TowerAbstractHighlight{strong real--sim correspondence} (Pearson~$r=0.880$, normalized MMRV $0.1217$). TOWER provides a unified, reproducible testbed for studying how policies respond to interaction-induced structural change and supports systematic policy evaluation across reality and simulation. Project materials are available at~\href{https://tower-benchmark.com}{https://tower-benchmark.com}.
}

\linespread{1.06}\selectfont
\setlength{\parskip}{6pt plus 1pt minus 0.5pt}
\setlength{\emergencystretch}{1.5em}
\clubpenalty=10000
\widowpenalty=10000
\displaywidowpenalty=10000
\finalhyphendemerits=100000
\postdisplaypenalty=10000
\setlength{\textfloatsep}{12pt plus 2pt minus 2pt}
\setlength{\floatsep}{10pt plus 2pt minus 2pt}
\setlength{\intextsep}{12.5pt plus 2pt minus 2pt}

% Keep the teaser on the title page instead of deferring it as a float.
\begingroup
\setlength{\parskip}{0pt}
\noindent\begin{minipage}{\linewidth}
    \centering
    \includegraphics[width=\linewidth]{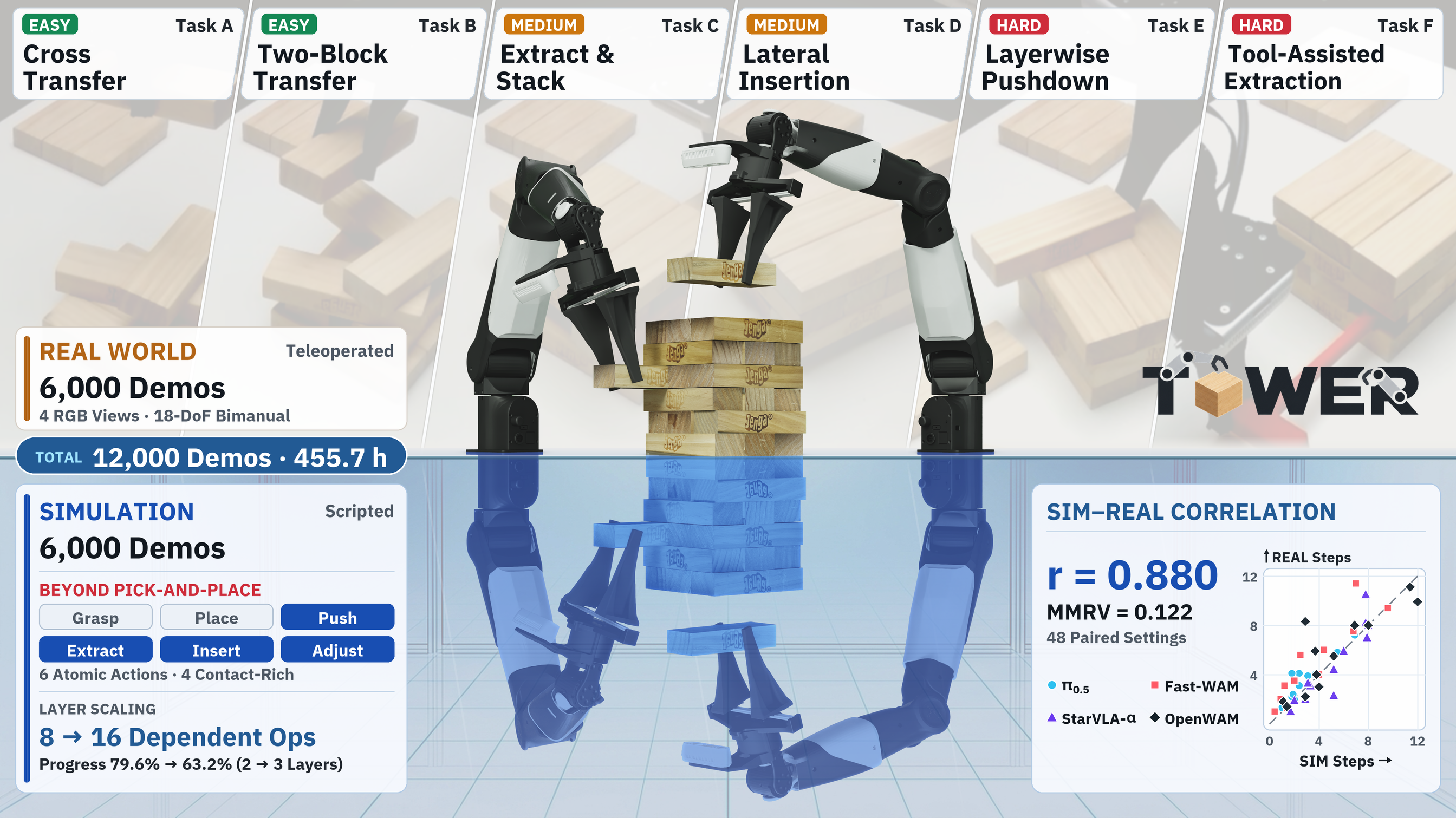}
    \captionsetup{hypcap=false,font=footnotesize,skip=4pt}
    \captionof{figure}{\textbf{TOWER.} Six task families across reality and aligned simulation (central Isaac Sim scene; 12,000 training demos; Task~F scales $8\to 16$ planned ops; $79.6\%\to 63.2\%$ mean 2L$\to$3L LHPR).}
    \label{fig:tower-overview}
\end{minipage}\par
\endgroup
\clearpage

\section{Introduction}
\label{sec:introduction}

Complex robotic manipulation requires interpreting visual scenes and tracking how actions change object contacts and structural support. When objects support or constrain one another, an extraction can remove support and a placement can destabilize neighboring objects, changing the conditions for subsequent execution. Evaluating whether policies adapt as interaction proceeds therefore requires diverse, repeatable tasks in which earlier interactions reshape later operations.

\begin{figure}[t]
  \centering
  \includegraphics[width=\linewidth]{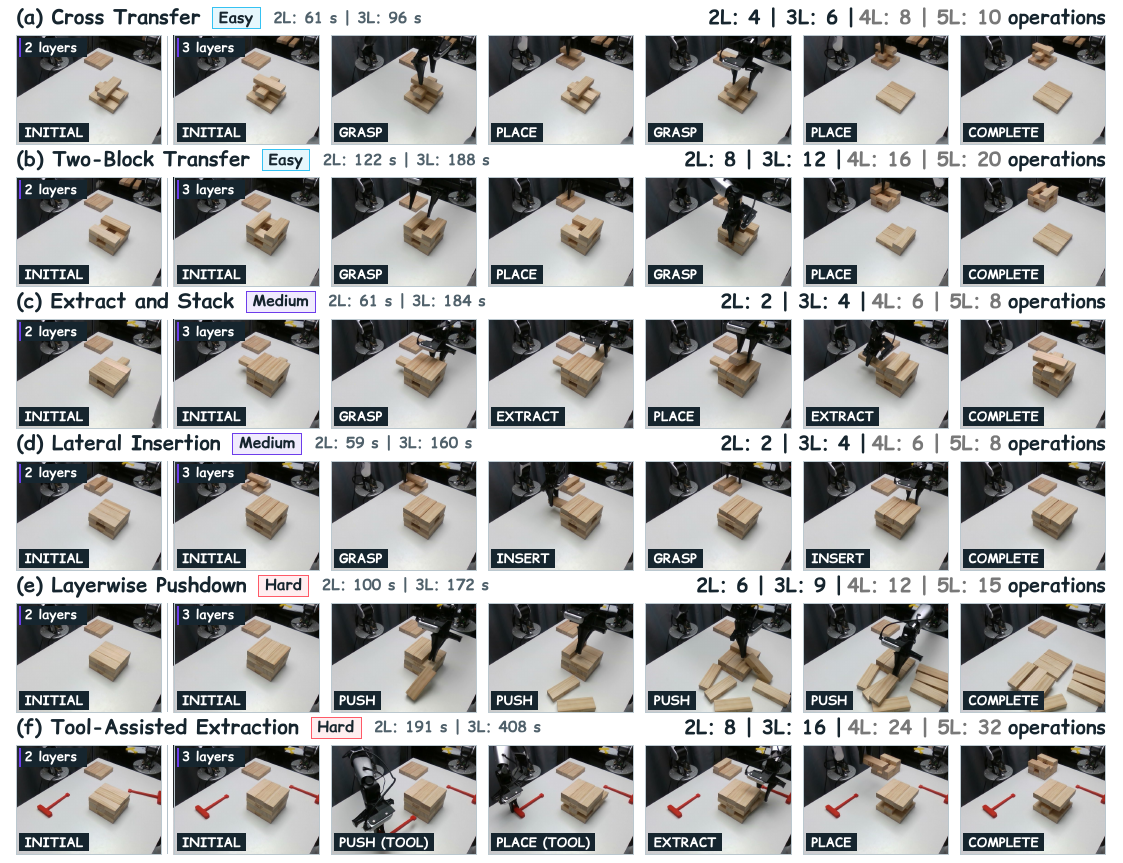}
  \caption{\textbf{TOWER task suite (Tasks A--F).} Each row shows the two- and three-layer initial configurations followed by representative real-world execution frames and a completed arrangement. Tasks A--B, C--D, and E--F form the easy, medium, and hard task categories, respectively.}
  \label{fig:task-suite}
\end{figure}

We introduce \textsc{TOWER}, a physically grounded, Jenga-based benchmark for contact-rich, long-horizon bimanual manipulation across reality and simulation (Figure~\ref{fig:tower-overview}). Regular block geometry supports repeatable configurations, while contact and support relationships couple local actions to later execution. Six task families vary manipulation goals, interaction types, and structural transformations, incorporating bimanual coordination and tool use; transfer, extraction, insertion, and pushing alter the structures on which subsequent actions depend. Each family includes two- and three-layer configurations, yielding twelve evaluation configurations (Figure~\ref{fig:task-suite}) for comparisons within and across task~families.

Systematic real-world evaluation requires repeated scene construction, resets, and policy rollouts, making broad comparisons costly \citep{li2024simpler,jain2025polaris}. A Real2Sim pipeline constructs corresponding simulated environments for scalable experimentation. Scene reconstruction and camera alignment establish corresponding geometry and observations, while robot dynamics alignment and physics alignment ground simulated \mbox{responses} in physical measurements.

\textsc{TOWER} evaluates both progress towards the task goal and the physical consequences of execution. Binary task success cannot distinguish an early failure from a trial that completes most of its planned operations; similarly, completing an operation does not indicate whether it disturbed neighboring blocks. We therefore report task completion, operation success, long-horizon progress, and non-target disturbance separately. Because some tasks intentionally reorganize the tower, the scoring distinguishes required structural changes from unintended effects on non-target objects.

We evaluate four policy architectures across twelve configurations, yielding 48 paired real--sim settings; REAL- and SIM-trained policies are each evaluated in their own domain under matched task definitions and scoring criteria. Among settings with zero Task Success Rate (TSR), Long-Horizon Progress Rate (LHPR) ranges from 11.9\% to 77.5\%, revealing variation hidden by binary outcomes. Progress decreases in five of six task families from two to three layers. \rev{Taller towers lengthen the plan with dependent operations: new layers rest on earlier placements or are exposed by earlier pushes and extractions, so early errors affect more subsequent operations and the final arrangement.}

Across domains, mean successful operation counts exhibit an aggregate Pearson correlation of 0.880, with normalized mean maximum rank violation (MMRV) \rev{\citep{li2024simpler}} of 0.1217, which summarizes policy-ordering disagreements within matched task configurations. \textsc{TOWER} provides a unified testbed for studying how policies respond to interaction-induced scene changes in reality and simulation.

\begingroup
\setlength{\leftmargini}{1.2em}
\setlength{\topsep}{3pt}
\setlength{\partopsep}{0pt}
\setlength{\parsep}{0pt}
\begin{itemize}
  \setlength{\itemsep}{2pt}
  \setlength{\parskip}{0pt}
  \item \textbf{A physically grounded benchmark for contact-rich, long-horizon bimanual manipulation.} Six Jenga-based task families span bimanual coordination, tool use, and dependent operations, with 12 configurations, 12,000 demonstrations, and shared success, progress, and disturbance criteria.
  \item \textbf{A visually aligned, physics-grounded Real2Sim pipeline.} We combine scene reconstruction, camera alignment, measured robot-response fitting, and robot-held force-gauge measurements to construct visually and physically aligned simulated counterparts of the real task configurations.
  \item \textbf{A paired real-world and simulation study.} We examine progress beyond binary success, tower-height scaling, and cross-domain correspondence in performance, rankings, and failure behavior.
\end{itemize}
\endgroup

% Put the section destination on the page that receives the queued task-suite figure.
\newpage
\section{Related Work}
\label{sec:related-work}

\paragraph{Robot Manipulation Benchmarks.}

ManiSkill2, VIMA, and Colosseum test manipulation across tasks and scenes \citep{gu2023maniskill2,jiang2023vima,pumacay2024colosseum}. RoboTwin 2.0 scales bimanual demonstrations and domain randomization \citep{chen2025robotwin2}. PerAct2, DuoBench, and BiCoord study bimanual control \citep{grotz2024peract2,julg2026duobench,peng2026bicoord}, while CALVIN, FurnitureBench, and FMB test sequential skills and assembly \citep{mees2022calvin,heo2023furniturebench,luo2025fmb}. AdaManip tests how robots adapt to hidden constraints in articulated objects \citep{wang2025adamanip}. Work on structural support spans tower building, collapse-aware retrieval \citep{noseworthy2021active,motoda2021bimanualshelf,pathak2026collapse}, Jenga extraction \citep{wang2009robotjenga,fazeli2019seefeelact,puthuveetil2025strategicjenga}, and tower division and block transfer \citep{peng2026bicoord}. TOWER builds on progress metrics \citep{peng2026bicoord,wang2025roboeval} by tracking completed operations and disturbances to non-target blocks.

\paragraph{World Models for Manipulation.}

WristWorld generates wrist views from external video \citep{qian2025wristworld}. Mask World Model predicts future semantic masks \citep{lou2026mask}, while Dream-Tac jointly predicts actions, images, and tactile signals \citep{lou2026dreamtac}. PhysicsMind tests physical reasoning and video prediction \citep{mak2026physicsmind}. TOWER tracks how moving one block affects subsequent operations.

\paragraph{Real-to-Sim Reconstruction and Physical Calibration.}

RoboTwin generates assets and demonstrations, while PolaRiS combines reconstruction with simulation-data co-training \citep{mu2025robotwin,jain2025polaris}. RobotArena$\infty$ and SimFoundry reconstruct scenes from demonstrations or video \citep{jangir2026robotarenainf,ranawaka2026simfoundry}. SIMPLER and Tune to Learn fit control responses to trajectories \citep{li2024simpler,bronars2026tune}. Others infer physical properties from images, interactions, forces, or touch \citep{pfaff2025scalable,fan2025twinaligner,si2024difftactile}. Contact graphs and BrickSim model support and connections \citep{xiang2026clutterreal2sim,wen2026bricksim}. Fitted parameters can differ from measurements \citep{acosta2022impacts}. TOWER combines scene and camera alignment, robot-response fitting, and force-gauge measurements.

\paragraph{Real--Sim Validation for Policy Evaluation.}

SIMPLER evaluates correlation, ranking violations, and robustness \citep{li2024simpler}. REALM and SimFoundry examine task progression and policy-score correspondence \citep{sedlacek2025realm,ranawaka2026simfoundry}. Training-domain choices affect these comparisons \citep{zhang2025real2sim,jain2025polaris}. Progress-aware scoring, matched-action replay, and motion comparisons characterize execution behavior \citep{jiang2025gsworld,zhang2025real2sim,zhang2026robosnap}, while SureSim uses paired real trials to correct simulation bias and quantify uncertainty \citep{badithela2025suresim}. TOWER compares task completion, successful operations, disturbance, policy rankings, and failure behavior across matched task~configurations.\looseness=-1

\Needspace{6\baselineskip}
\section{TOWER Benchmark}
\label{sec:methodology}

\subsection{Task Suite}
\label{sec:design-objectives-task-suite}

\textsc{TOWER} comprises six task families with two- and three-layer variants, yielding 12 configurations. Figure~\ref{fig:task-suite} groups Tasks A--F by difficulty; Table~\ref{tab:atomic-primitives} defines their action vocabulary. Appendix~\ref{sec:appendix-action-primitives} defines scored G/P operations, and Appendix~\ref{sec:appendix-task-definitions} gives task definitions, scenario summaries (Table~\ref{tab:task-suite-overview}), and real-robot sequences. Difficulty grows with horizon, height, contact constraints, and \rev{structural change}: easy tasks relocate blocks, medium tasks extract or insert, and hard tasks add tool use and reconstruction.

\begin{table}[H]
  \centering
  \caption{\textbf{Atomic actions} used in the task suite (Figure~\ref{fig:task-suite}).}
  \label{tab:atomic-primitives}
  \small
  \renewcommand{\arraystretch}{1.08}
  \setlength{\tabcolsep}{6pt}
  \begin{tabularx}{\linewidth}{@{}l>{\raggedright\arraybackslash}X@{}}
    \toprule
    \textbf{Action} & \textbf{Definition} \\
    \midrule
    \textsc{Grasp} & Securely hold a block or tool. \\
    \textsc{Place} & Release stably at the target pose. \\
    \textsc{Push} & Maintain contact to reach the required displacement or pose. \\
    \textsc{Extract} & Pull a held target clear of its layer or slot. \\
    \textsc{Insert} & Reach the required slot pose and depth. \\
    \textsc{Adjust} & Adjust a supported object by contact. \\
    \bottomrule
  \end{tabularx}
\end{table}

\subsection{Real-to-Sim Construction}
\label{sec:environment-construction}
\suppressfloats[t]

\begin{figure}[t]
  \captionsetup{skip=4pt}
  \centering
  \includegraphics[width=\linewidth]{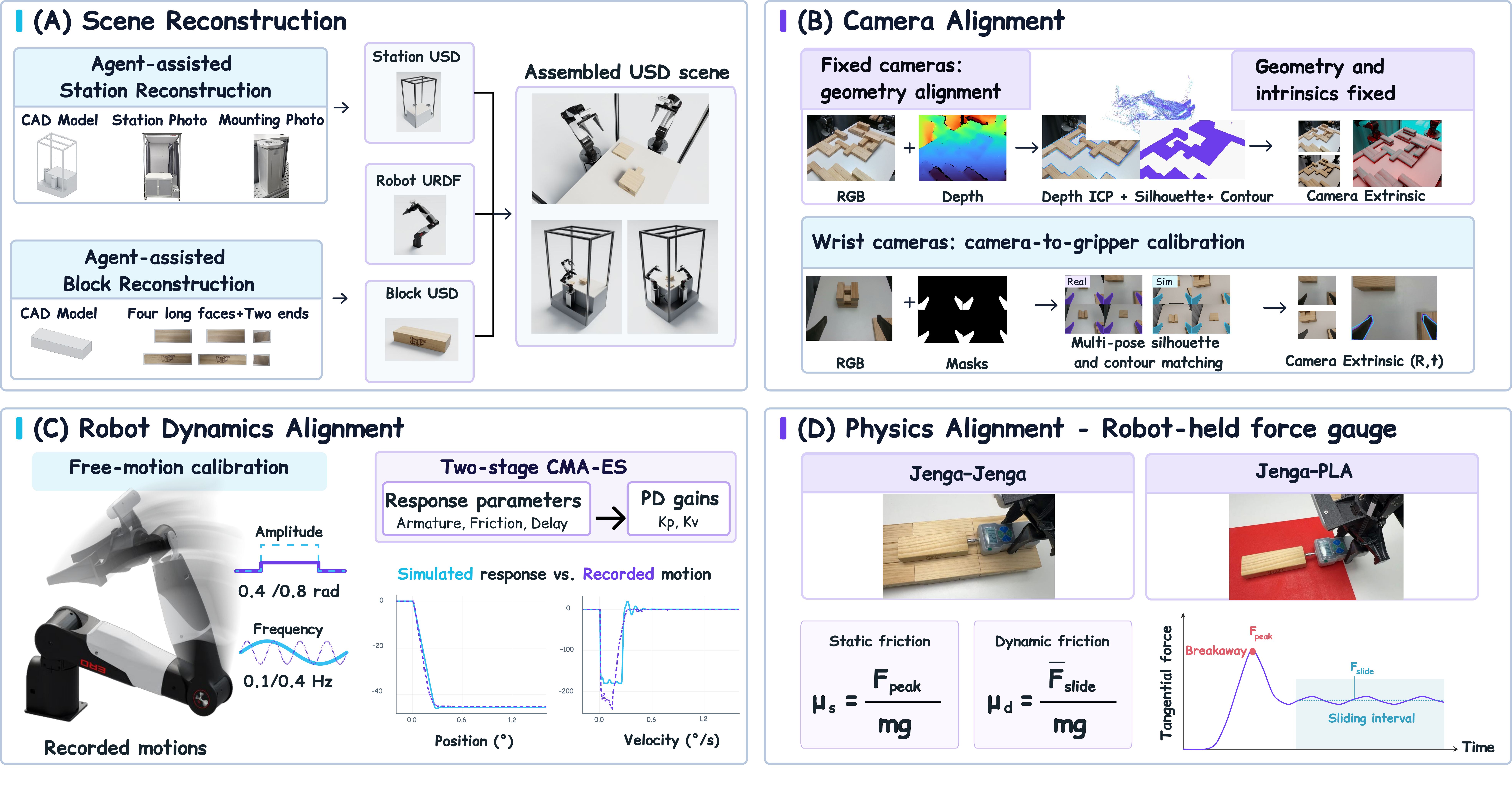}
  \caption{\textbf{Real2Sim construction.} (A) Station and block assets are reconstructed from CAD and photographs and assembled with the robot model. (B) Fixed and wrist cameras are aligned through geometry and silhouette matching. (C) Two-stage CMA-ES fits response parameters and PD gains; curves compare simulated and recorded joint motion. (D) Force-gauge measurements characterize Jenga--Jenga and Jenga--PLA friction; the force schematic illustrates the breakaway peak and sliding interval.}
  \label{fig:real2sim-construction}
\end{figure}

TOWER constructs its simulator from the physical platform through a Real2Sim pipeline combining scene reconstruction, camera alignment, robot dynamics alignment, and physics alignment. Figure~\ref{fig:real2sim-construction} summarizes these stages, \rev{with held-out checks for camera and robot-response alignment}; implementation and calibration \mbox{details appear in Appendices~\ref{sec:appendix-real-platform}--\ref{sec:appendix-real-to-sim}.}

\paragraph{Scene Reconstruction.}
Station CAD, photographs, and measured block properties define the simulated scene. An agent-assisted CAD-to-SimReady workflow converts the station into simulation assets. Photographs guide robot \mbox{placement} and surface appearance, while measured dimensions and mass define the physical properties of individual blocks in the assembled simulation environment.

\paragraph{Camera Alignment.}
Camera extrinsics are refined with fixed scene geometry and intrinsics. For the right-front static camera, a table-plane estimate and pose search initialize point-to-plane ICP:
\begin{equation}
(R^*,t^*)=\mathop{\mathrm{arg\,min}}_{R\in\mathrm{SO}(3),\,t\in\mathbb R^3}
\sum_i\left[n_i^\top(Rp_i+t-s_i)\right]^2,
\label{eq:camera-icp}
\end{equation}
where $p_i$ is an observed depth point and $s_i,n_i$ are its corresponding scene point and normal. Block silhouettes disambiguate symmetric matches before refinement of the camera pose:
\begin{equation}
T^*=\mathop{\mathrm{arg\,min}}_{T\in\mathrm{SE}(3)}
\left[
\lambda_s\mathcal L_{\mathrm{sil}}(T)
+\lambda_c\mathcal L_{\mathrm{contour}}(T)
+\lambda_d\mathcal L_{\mathrm{depth}}(T)
\right].
\label{eq:camera-refinement}
\end{equation}
The losses compare observed and rendered silhouettes, contours, and depth. The second static view verifies the resulting alignment against the geometry of the recorded real-world scene.

\noindent\textit{Wrist camera-to-gripper calibration.} A rigid camera-to-gripper transform determines each wrist camera's pose as the arm moves. Matching silhouettes and contours across recorded robot poses calibrates the transform; Appendix~\ref{sec:appendix-camera-calibration} provides the procedure and visual comparisons.

\paragraph{Robot Dynamics Alignment.}
Recorded step and sinusoidal motions calibrate each arm's response. We minimize the excited joint's position and velocity errors at the recorded timestamps:
\begin{equation}
\mathcal L_r(\theta)=
\operatorname{MSE}(q_{\mathrm{sim}}-q_{\mathrm{real}})
+0.05\,\operatorname{MSE}(\dot q_{\mathrm{sim}}-\dot q_{\mathrm{real}}).
\label{eq:robot-alignment-main}
\end{equation}
Two-stage CMA-ES fits joint armatures, viscous and Coulomb friction, and command delay before proportional and derivative gains. Held-out position RMSE decreases by 28.0\% and 18.5\% for the left and back arms, respectively; velocity RMSE decreases by 45.2\% and 51.1\%. The fitted response parameters and command delays are applied during SIM evaluation (Appendix~\ref{sec:appendix-robot-response}).

\paragraph{Physics Alignment.}
A robot-held force gauge measures static and sliding friction for Jenga--Jenga and Jenga--PLA contact. For normal load $mg$, breakaway and mean sliding forces determine the contact coefficients; material parameters are estimated using the average combination rule:
\begin{equation}
\mu_s=\frac{F_{\mathrm{peak}}}{mg},\qquad
\mu_d=\frac{\overline F_{\mathrm{slide}}}{mg},\qquad
\mu_{AB}=\frac{\mu_A+\mu_B}{2},
\label{eq:contact-alignment-main}
\end{equation}
where $F_{\mathrm{peak}}$ and $\overline F_{\mathrm{slide}}$ denote breakaway and mean sliding forces. Block coefficients of $0.551/0.263$ (static/dynamic) are applied in SIM; Appendix~\ref{sec:appendix-friction-calibration} details the material estimates. These stages address complementary components of the interaction: camera alignment establishes the observation geometry, response fitting matches robot motion, and friction calibration characterizes resistance at object contacts. Together, they define the simulated counterpart used for the shared task suite and evaluation protocol across all six tasks and both tower heights.

\subsection{Evaluation Protocol and Metrics}
\label{sec:task-configurations-metrics}
\suppressfloats[t]
\begingroup
\setlength{\parskip}{4pt plus 1pt minus 0.5pt}

TOWER evaluates both task achievement and the disturbances caused during execution. Five metrics capture task completion, operation success, long-horizon progress, and non-target disturbance. Scores are computed separately in REAL and SIM over $N$ valid episodes per model-task-layer configuration. Two annotators assess each episode, and a third reviewer resolves disagreements. The simulator implements an automatic scorer checked against human-annotated SIM evaluation episodes. All reported results use human annotations; Appendix~\ref{sec:appendix-criteria} details the scoring criteria, and \rev{Appendix~\ref{sec:appendix-human-annotation} reports inter-annotator agreement across all 960 evaluated episodes}.

Tasks comprise predefined G and P operations: grasping and placing for transfer tasks, with task-specific definitions for pushing and tool use (Appendix~\ref{sec:task-details}). For episode $i$, $N_i^G,N_i^P$ denote planned counts and $S_i^G,S_i^P$ successful counts. Each planned operation earns credit at most once. Failed attempts and unstarted operations receive no credit in the reported operation counts. \rev{Table~\ref{tab:gp-plan} lists the fixed planned G/P counts for all twelve configurations (canonical sequences in Table~\ref{tab:task-operation-denominators}); REAL and SIM use identical counts, so GSR, PSR, and LHPR share denominators across domains and each configuration is scored against the same operation plan in REAL and SIM.}

\begin{table}[tb]
  \centering
  \captionsetup{font=footnotesize}
  \caption{\textbf{Planned G/P operations} ($N^G/N^P$); the shared LHPR denominator is $N^G{+}N^P$ across REAL and SIM.}
  \label{tab:gp-plan}
  \small\renewcommand{\arraystretch}{1.08}
  \begin{tabular*}{\linewidth}{@{}l@{\extracolsep{\fill}}cccccc@{}}
    \toprule
    \textbf{Layers} & \textbf{A} & \textbf{B} & \textbf{C} & \textbf{D} & \textbf{E} & \textbf{F} \\
    \midrule
    2L & 2/2 & 4/4 & 1/1 & 1/1 & 3/3 & 5/3 \\
    3L & 3/3 & 6/6 & 2/2 & 2/2 & 6/3 & 10/6 \\
    \bottomrule
  \end{tabular*}
\end{table}

\paragraph{Task completion.}
Task Success Rate (TSR) measures completion of all prescribed operations with a stable final arrangement satisfying the task criteria. With binary episode success $s_i$,
\begin{equation}
\mathrm{TSR}=\frac{1}{N}\sum_{i=1}^{N}s_i.
\label{eq:tsr}
\end{equation}

\paragraph{Supplementary operation success.}
The main analysis focuses on TSR, LHPR, and ODR; complete task-level metrics are provided in Appendix~\ref{sec:episode-variability}. Grasp Success Rate (GSR) and Place Success Rate (PSR) divide successful G and P counts by their respective planned totals:
\begin{equation}
\mathrm{GSR}=\frac{\sum_{i=1}^{N}S_i^G}{\sum_{i=1}^{N}N_i^G},
\qquad
\mathrm{PSR}=\frac{\sum_{i=1}^{N}S_i^P}{\sum_{i=1}^{N}N_i^P}.
\label{eq:operation-success}
\end{equation}
Standard transfers require a secure grasp and stable placement after release; other operations follow their task-specific criteria. The denominators include all planned operations, even unstarted ones.\par
\endgroup

\paragraph{Long-horizon progress.}
Long-Horizon Progress Rate (LHPR) measures successful operations relative to the full planned sequence. With $C_i=S_i^G+S_i^P$,
\begin{equation}
\mathrm{LHPR}=\frac{\sum_{i=1}^{N}C_i}
{\sum_{i=1}^{N}(N_i^G+N_i^P)}.
\label{eq:lhpr}
\end{equation}
Full operation progress can still fail the final-state criterion, so LHPR is reported alongside TSR. LHPR credits successful planned operations without requiring an uninterrupted successful prefix, while retaining unstarted operations in the planned total used as its denominator.

\paragraph{Non-target disturbance.}
Operation Disturbance Rate (ODR) measures non-target block-disturbance occurrences relative to a conventionally counted step total:
\begin{equation}
E_i=C_i+(1-s_i),\qquad
\mathrm{ODR}=\frac{\sum_{i=1}^{N}D_i}{\sum_{i=1}^{N}E_i},
\label{eq:odr}
\end{equation}
where $D_i$ counts disturbances, once per non-target block per operation, with repeated counting across operations. The denominator counts successful operations plus one for an unsuccessful episode; it does not count actual attempts or retries. Lower ODR is better; values can exceed one. Model comparisons use the same configuration set; missing results are not replaced with zero.

\section{Experiments}
\label{sec:experiments}
\label{sec:results-discussion}

\subsection{Experimental Setup}
\label{sec:experimental-setup}

\paragraph{Evaluated policies.}
\label{sec:evaluated-policies}
We evaluate two VLAs, $\pi_{0.5}$ \citep{black2025pi05} and StarVLA-$\alpha$ \citep{ye2026starvlaalpha}, and two WAMs, Fast-WAM \citep{yuan2026fastwam} and OpenWAM \citep{wang2026openwam}, using four RGB views, a task instruction, and model-specific state inputs and action adapters. Each configuration uses separate REAL- and SIM-trained checkpoints, evaluated in their respective domains. Architectures, tasks, and scoring criteria are \mbox{matched (Appendix~\ref{sec:appendix-domain-matrix}).}\looseness=-1

\paragraph{Training settings.}
\label{sec:training-evaluation-settings}
Each task-layer configuration provides 500 training demonstrations and two held-out validation demonstrations per domain, shared across policies. REAL demonstrations are collected through teleoperation, and SIM demonstrations through scripted task controllers. \rev{Table~\ref{tab:baseline-finetuning-configs} reports the fine-tuning hyperparameters and update budgets for each baseline model.}

\paragraph{Execution schedule.}
Both domains execute 16 predicted targets before acquiring observations and requesting the next prediction. Episodes have a 420 s limit; SIM lifts remain fixed for all policies. Appendix~\ref{app:action-execution} describes the action interface, Appendix~\ref{sec:appendix-dataset} details demonstration collection, and Appendix~\ref{sec:appendix-metric-implementation} specifies the evaluation cohort, trial counts, and metric aggregation rules. The balanced evaluation contains 960 episodes: ten trials for every policy, task, layer count, and domain. Each domain therefore contributes 480 episodes, giving all configurations equal representation in the task-level comparisons under shared definitions of task success and operation~progress.\looseness=-1

\setlength{\textfloatsep}{15pt plus 3pt minus 3pt}
\setlength{\floatsep}{12pt plus 2pt minus 2pt}
\Needspace{6\baselineskip}
\subsection{SIM--REAL Correspondence}
\label{sec:real-sim-agreement}
\label{sec:cross-domain-failure-analysis}
\suppressfloats[t]

We compare progress, disturbance, and failure patterns across domains. The four policies share twelve task-layer settings, yielding 48 paired ten-episode means.

\begin{figure}[tb]
\captionsetup{skip=4pt}
\centering
\includegraphics[width=0.82\linewidth]{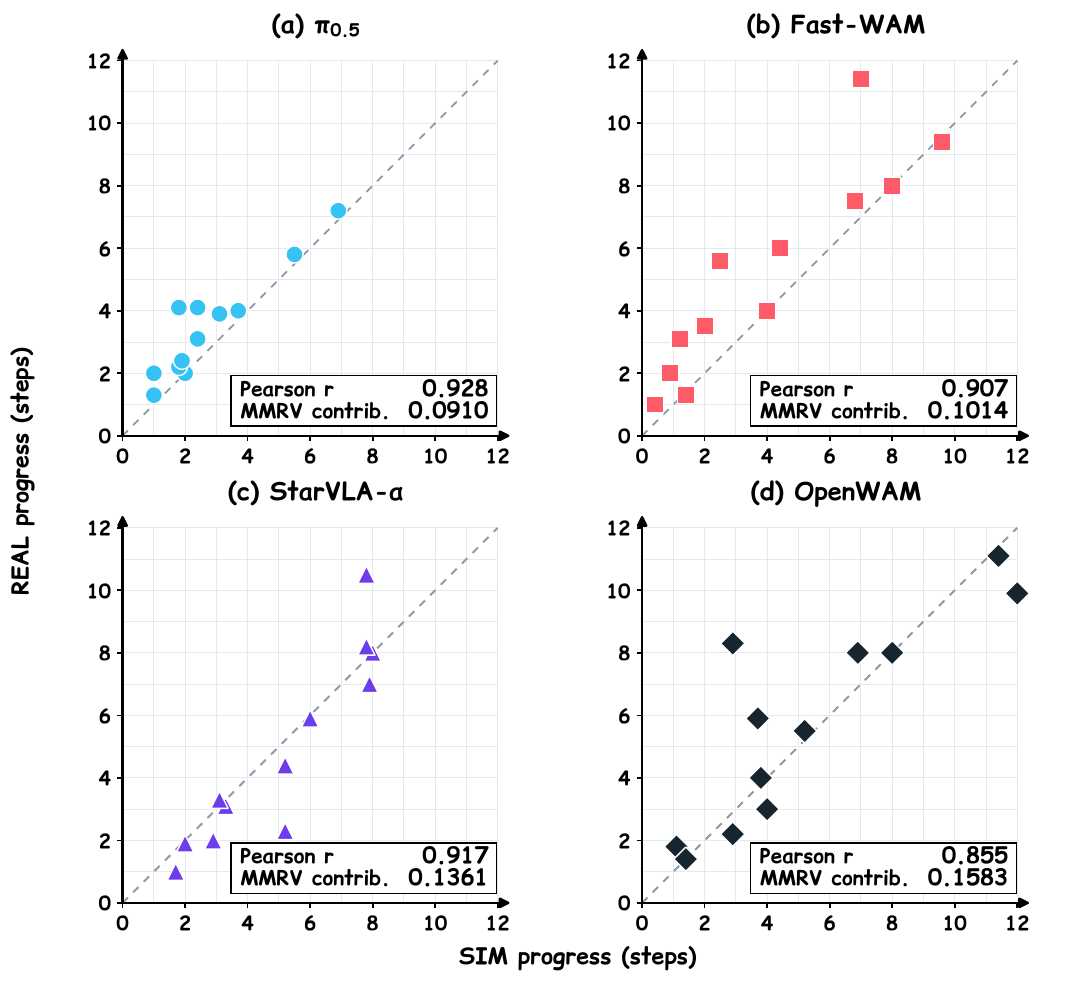}
\caption{\rev{\textbf{SIM--REAL progress by policy.} Twelve task-layer pairs per panel; each point averages ten episodes. The diagonal marks equality. Insets show within-policy Pearson $r$ and policy contributions to normalized MMRV (Appendix~\ref{sec:agreement-statistical-analysis}).}\looseness=-1}
\label{fig:real-sim-progress-agreement}
\end{figure}

\noindent\textbf{Cross-domain progress.}
\rev{Figure~\ref{fig:real-sim-progress-agreement} shows Pearson correlations of 0.928 for $\pi_{0.5}$, 0.907 for Fast-WAM, 0.917 for StarVLA-$\alpha$, and 0.855 for OpenWAM. All four policies therefore show positive SIM--REAL association across the evaluated configurations.} Across all 48 pairs, Pearson $r=0.880$ and the mean absolute gap is 0.994 successful operations per episode. The comparison uses policies trained and evaluated separately in REAL and SIM under matched task definitions and scoring criteria.

\noindent\textbf{Policy ordering.}
Normalized MMRV is 0.1217. Within each task-layer setting, it compares the four policies using progress normalized by planned operation count. \rev{The panel values are each policy's mean contribution across twelve settings; their equal average recovers the overall MMRV.} Lower contributions indicate smaller real-performance margins associated with ranking disagreements. These values complement within-policy Pearson correlation, which measures progress association across settings. Appendix~\ref{sec:agreement-statistical-analysis} defines the calculations; correlated progress across domains does not imply equal performance in each.

Progress and disturbance describe complementary aspects of execution. \rev{Tables~\ref{tab:model-odr} and~\ref{tab:task-model-odr} summarize ODR by policy and by task, respectively: both divide pooled disturbance counts by pooled counted operations, rather than averaging episode-level ratios (Section~\ref{sec:task-configurations-metrics}), so configurations with more counted operations carry proportionally greater weight in the pooled ratio.}

\begin{table}[t]
\centering
\caption{\textbf{Model-level ODR$\downarrow$.} Pools 120 episodes per policy and domain; bold marks minimum, ranks show SIM$\to$REAL.}
\label{tab:model-odr}
\normalsize\renewcommand{\arraystretch}{1.14}\setlength{\tabcolsep}{10pt}
\begin{tabular*}{\linewidth}{@{}l@{\extracolsep{\fill}}rrc@{}}
\toprule
\textbf{Policy} & \textbf{SIM ODR$\downarrow$} & \textbf{REAL ODR$\downarrow$} & \textbf{Rank} \\
\midrule
OpenWAM & 0.386 & \textbf{0.296} & $2\to1$ \\
StarVLA-$\alpha$ & \textbf{0.369} & 0.428 & $1\to2$ \\
Fast-WAM & 0.502 & 0.493 & $3\to3$ \\
$\pi_{0.5}$ & 0.851 & 0.556 & $4\to4$ \\
\bottomrule
\end{tabular*}
\end{table}

\begin{table}[t]
\centering
\caption{\rev{\textbf{Task-wise ODR$\downarrow$.} Each entry pools 40 episodes across domains and heights; bold marks the minimum.}}
\label{tab:task-model-odr}
\normalsize\renewcommand{\arraystretch}{1.14}\setlength{\tabcolsep}{10pt}
\begin{tabular*}{\linewidth}{@{}l@{\extracolsep{\fill}}rrrr@{}}
\toprule
\textbf{Task} & \textbf{$\pi_{0.5}$} & \textbf{StarVLA-$\alpha$} & \textbf{OpenWAM} & \textbf{Fast-WAM} \\
\midrule
A & 0.071 & \textbf{0.025} & 0.068 & 0.042 \\
B & 0.222 & 0.078 & \textbf{0.031} & 0.056 \\
C & 0.964 & 0.966 & 0.847 & \textbf{0.793} \\
D & 1.663 & \textbf{1.153} & 1.634 & 1.474 \\
E & 0.839 & 0.631 & \textbf{0.175} & 1.077 \\
F & 1.390 & 0.359 & \textbf{0.343} & 0.588 \\
\bottomrule
\end{tabular*}
\end{table}

\noindent\textbf{Model-level disturbance.}
OpenWAM and StarVLA-$\alpha$ exchange the top two ODR positions between SIM and REAL; Fast-WAM and $\pi_{0.5}$ remain third and fourth. This single reversal leaves five of the six model-pair orderings unchanged. Fast-WAM has close values (0.502/0.493), whereas $\pi_{0.5}$ retains fourth place despite a larger gap (0.851/0.556). Ranks summarize ordering; ODR values quantify domain differences.

\noindent\rev{\textbf{Task-wise disturbance.}}
\rev{Pooling both domains and heights exposes task-dependent differences. A and B have low ODR (0.025--0.222), whereas D reaches 1.153--1.663 despite requiring only two or four planned operations. Even short sequences can substantially disturb the tower. C has a narrower range of 0.793--0.966 across policies. In E, ODR ranges from 0.175 for OpenWAM to 1.077 for Fast-WAM; in F, $\pi_{0.5}$ records 1.390 versus 0.359 for StarVLA-$\alpha$. Disturbance thus depends on both the operation structure and the policy, which model-level ranks alone do not reveal.}

\begin{figure}[tb]
  \captionsetup{skip=4pt}
  \centering
  \includegraphics[width=\linewidth]{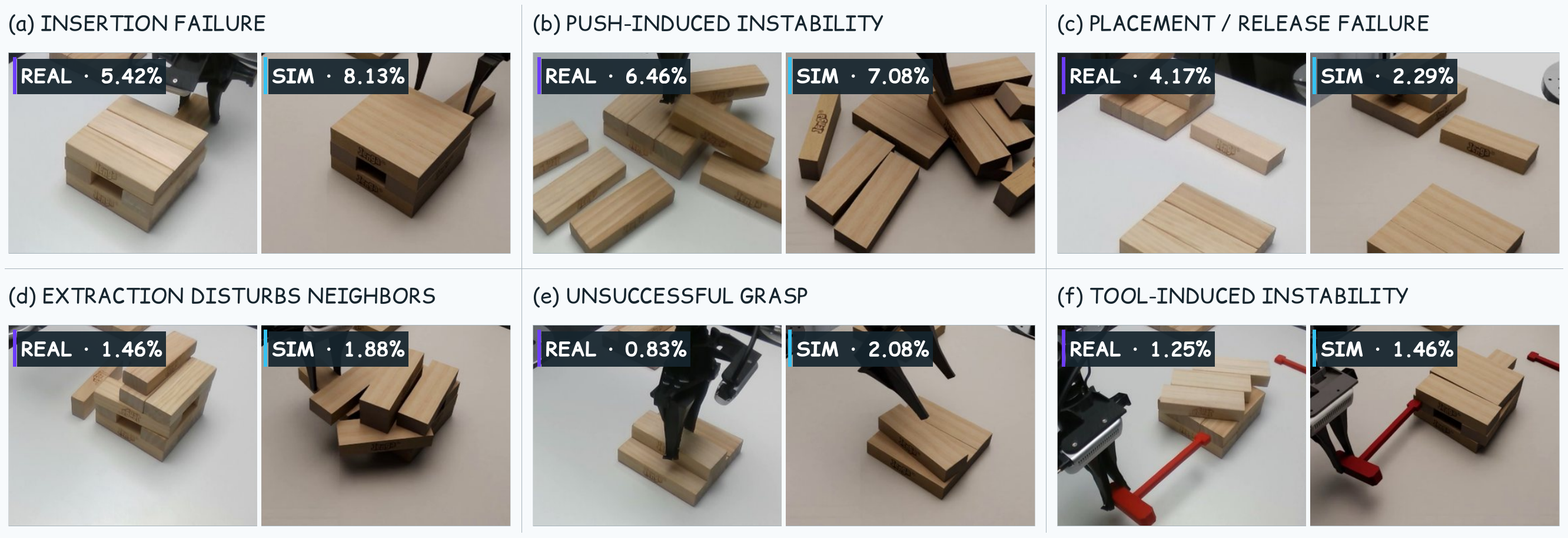}
  \caption{\textbf{Representative SIM--REAL failure modes.} REAL (left) and SIM (right) examples match the task, but may use different policies. Percentages indicate provisional prevalence across all episodes per domain; \mbox{counts appear in Table~\ref{tab:failure-mode-counts}.}}
  \label{fig:cross-domain-failure-analysis}
\end{figure}

\noindent\textbf{Cross-domain failure patterns.}
Figure~\ref{fig:cross-domain-failure-analysis} pairs six failure modes observed in both domains. Insertion failure is more frequent in SIM (8.13\% versus 5.42\%), while placement/release failure is more frequent in REAL (4.17\% versus 2.29\%). \rev{Push-induced instability is the most common mode in REAL (6.46\%) and the second most common in SIM (7.08\%), where insertion failure leads.} Appendix~\ref{sec:appendix-additional-analysis} provides the mode definitions, episode counts, and additional representative cases.

% Keep the short interpretation together across the bottom failure-mode figure.
\begingroup
\interlinepenalty=10000
\noindent\textbf{Structural evolution and subsequent execution.}
Operations change both their targets and the conditions for subsequent actions. Pushing can displace neighbors, extraction changes contacts and support, and placement transfers support from gripper to tower. Completing one operation therefore does not preserve the conditions for the next. These cases illustrate how earlier operations alter subsequent execution conditions, so policies must use post-interaction observations to adapt as gaps, contacts, and support relationships~evolve.\par
\endgroup

\rev{The categories also distinguish failures of the commanded action from effects on the rest of the tower. An unsuccessful grasp limits progress at the current operation; a disturbed neighbor can change the support available for the next one. Recording progress and disturbance separately therefore preserves information that either metric alone would omit, which is why TOWER reports LHPR and ODR alongside TSR. The paired images illustrate these shared failure mechanisms at the task level, complementing the quantitative progress and disturbance summaries across domains.}

\Needspace{6\baselineskip}
\subsection{Beyond Binary Success: Long-Horizon Progress}
\label{sec:task-performance}
\label{sec:progress-beyond-success}

\begin{figure}[H]
\captionsetup{skip=5pt}
\centering
\includegraphics[width=0.82\linewidth]{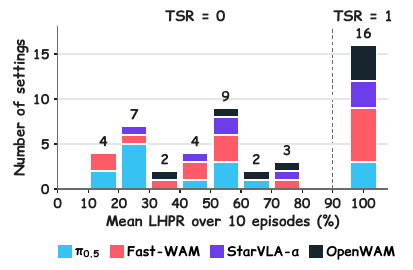}
\caption{\rev{\textbf{Progress when all episodes fail (TSR$=0$) vs.\ all succeed (TSR$=1$).} Bars count policy-task-layer settings per domain (10 episodes each) by mean LHPR; colors denote policies, with SIM and REAL pooled.}}
\label{fig:tsr-lhpr-evidence}
\end{figure}

TOWER combines its manipulation primitives into dependent sequences. TSR treats early termination and failure near completion alike. LHPR instead measures the fraction of planned scored operations completed under each task's G/P scheme, distinguishing progress at the same success rate. Each policy-task-layer setting contains ten episodes per evaluation domain.

\noindent\textbf{Progress despite failure.} \rev{The 31 settings with no successful episode} span 11.9\%--77.5\% LHPR (Figure~\ref{fig:tsr-lhpr-evidence}). Fast-WAM completes 77.5\% of planned operations on REAL Task D--3L despite failing all ten episodes\rev{, averaging 3.1 of four operations}. All 16 TSR$=1$ settings reach 100\% LHPR, separating complete execution from partial progress. Appendix~\ref{sec:episode-variability} lists complete metrics and episode-level standard deviations.

\Needspace{6\baselineskip}
\subsection{Scaling Task Difficulty with Tower Height}
\label{sec:tower-height-scaling}

\begin{figure}[H]
\captionsetup{skip=5pt}
\centering
\includegraphics[width=\linewidth]{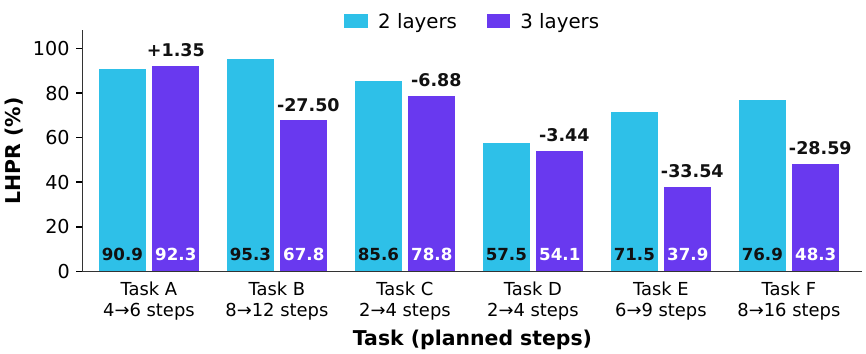}
\caption{\textbf{LHPR across tower heights.} \rev{Cyan and purple bars denote two- and three-layer configurations, respectively.} Values average equally over four policies and two domains (10 episodes each). \rev{Upper labels show percentage-point changes from two to three layers; task labels report the planned scored steps for each height.}}
\label{fig:tower-height-lhpr}
\end{figure}

Figure~\ref{fig:tower-height-lhpr} compares two- and three-layer configurations, averaging equally over four policies and both domains. Mean LHPR falls from 79.62\% to 63.19\%, with decreases in five of six tasks. B, E, and F show the largest drops (27.50, 33.54, and 28.59 percentage points) as their plans grow from 8, 6, and 8 operations to 12, 9, and 16. LHPR measures each plan's completed fraction, showing reduced completion even as policies complete more~operations.\looseness=-1

For B, successful operations rise from 7.625 to 8.138; for F, from 6.150 to 7.725. Both gains trail plan growth. A remains high at 90.94\% and 92.29\% LHPR. C and D double their plans to four operations but lose only 6.88 and 3.44 points. The distinct responses reflect both sequence length and task structure: earlier deviations can affect later operations differently in transfer, insertion, and tool use. The platform supports up to 18 layers for extending these comparisons under the same scoring scheme.

\section{Conclusion}
\label{sec:conclusion}

We introduced \textsc{TOWER}, a physically grounded benchmark for contact-rich, long-horizon bimanual manipulation in which actions alter object contacts, structural stability, and subsequent interactions. Six Jenga-based task families combine six atomic actions into dependent operation sequences across two tower heights. A measurement-grounded Real2Sim pipeline and shared success, progress, and disturbance metrics support paired comparison across reality and simulation. Evaluation of four policies across 48 paired settings shows strong progress correspondence (Pearson $r=0.880$; normalized MMRV 0.1217). Model-level ODR rankings agree except for an exchange of the top two policies, while shared failure modes provide complementary behavioral evidence. LHPR distinguishes partial completion at zero task success and reveals lower completion fractions in five of six tasks at greater height. Together, these findings support evaluating final outcomes, intermediate progress, and structural effects through composable tasks of varying scale. Future work will extend tower heights, materials, and cross-domain~transfer.\looseness=-1

\clearpage
\postdisplaypenalty=0
\setlength{\textfloatsep}{12pt plus 2pt minus 2pt}
\setlength{\floatsep}{10pt plus 2pt minus 2pt}
\setlength{\intextsep}{11pt plus 2pt minus 2pt}
\raggedbottom
\begingroup
\small
\interlinepenalty=10000
\setlength{\bibsep}{2pt plus 0.5pt}
\pdfbookmark[1]{References}{sec:references}

\endgroup

\clearpage
\appendix
\let\addcontentsline\MukaAppendixAddContentsLine
\renewcommand{\contentsname}{Supplementary Contents}
\setcounter{tocdepth}{2}
\pdfbookmark[1]{Supplementary Contents}{sec:supp-contents}
\begingroup
\setlength{\parskip}{0pt}
\tableofcontents
\endgroup
\thispagestyle{fancy}
\clearpage
\newcommand{\appendixheadingbreak}{}

\section{Benchmark Specification}
\label{sec:appendix}
\label{sec:task-details}
\appendixheadingbreak

\subsection{Atomic Action Vocabulary}
\label{sec:appendix-action-primitives}

We describe task execution using six semantic action primitives that visibly change an object or its relation to the tower. Intermediate motion phases---including approach, lift, free-space transport, pre-alignment, gripper opening, and retraction---are included within the corresponding semantic primitive and are not counted independently. Table~\ref{tab:atomic-primitives} in Section~\ref{sec:design-objectives-task-suite} fixes the English names, meanings, and completion boundaries used throughout the task definitions, demonstration annotations, and evaluation protocol.

The primitives describe \emph{what the robot does}; G- and P-group steps describe \emph{what the evaluation counts}. A G step covers the task-specific acquisition or controlled-interaction unit, whereas a P step covers its task-specific terminal placement, insertion, tool return, or pose-adjustment unit. A counting step may therefore contain more than one primitive: for example, \textsc{Grasp}$\rightarrow$\textsc{Extract} forms one G step when extraction is the acquisition objective. The mapping is fixed before collection and is stated once in Section~\ref{sec:appendix-collection-protocol}.

\begin{figure}[H]
  \centering
  \begin{minipage}[t]{0.49\linewidth}
    \centering
    \includegraphics[width=\linewidth]{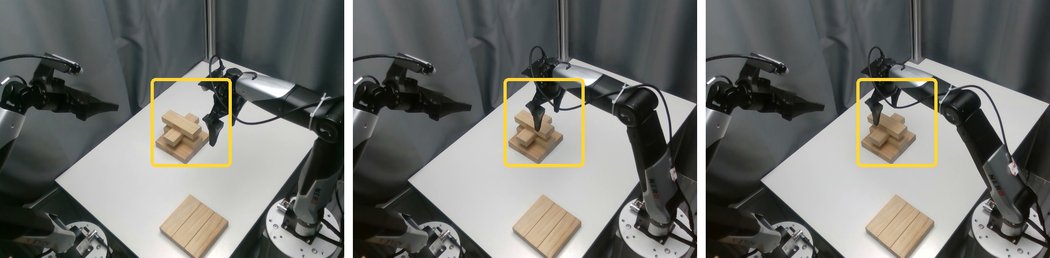}\\[-1pt]
    {\small \textsc{Grasp}}
  \end{minipage}\hfill
  \begin{minipage}[t]{0.49\linewidth}
    \centering
    \includegraphics[width=\linewidth]{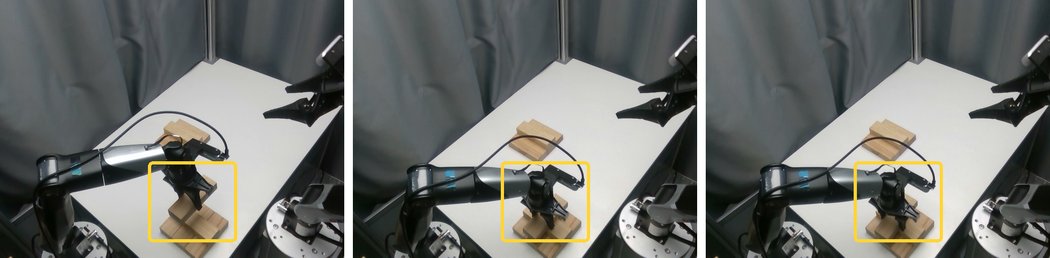}\\[-1pt]
    {\small \textsc{Place}}
  \end{minipage}\\[3pt]
  \begin{minipage}[t]{0.49\linewidth}
    \centering
    \includegraphics[width=\linewidth]{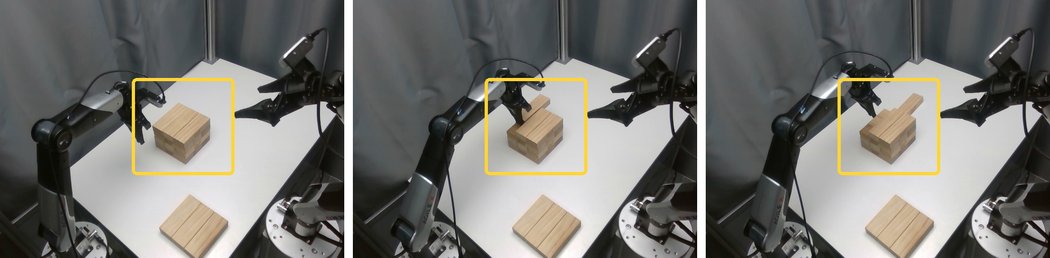}\\[-1pt]
    {\small \textsc{Push}}
  \end{minipage}\hfill
  \begin{minipage}[t]{0.49\linewidth}
    \centering
    \includegraphics[width=\linewidth]{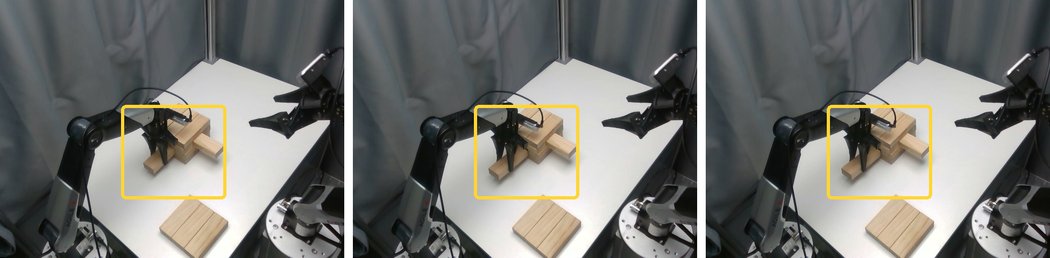}\\[-1pt]
    {\small \textsc{Extract}}
  \end{minipage}\\[3pt]
  \begin{minipage}[t]{0.49\linewidth}
    \centering
    \includegraphics[width=\linewidth]{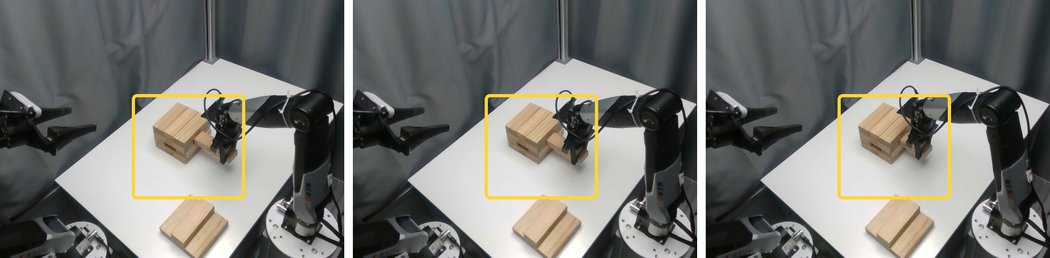}\\[-1pt]
    {\small \textsc{Insert}}
  \end{minipage}\hfill
  \begin{minipage}[t]{0.49\linewidth}
    \centering
    \includegraphics[width=\linewidth]{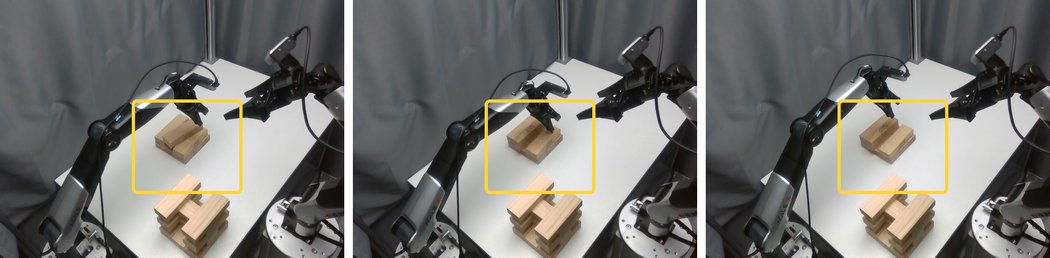}\\[-1pt]
    {\small \textsc{Adjust}}
  \end{minipage}
  \caption{Three-frame examples of the six atomic action primitives.}
  \label{fig:atomic-primitive-sequences}
\end{figure}

Figure~\ref{fig:atomic-primitive-sequences} shows three temporally ordered real-robot frames for every primitive: action onset, action in progress, and the resulting state. All images use the left-back camera, and the yellow box marks only the interaction region.

\subsection{Task Definitions and Visual Sequences}
\label{sec:appendix-task-summary}
\label{sec:appendix-task-definitions}

\begin{figure}[H]
  \centering
  \includegraphics[width=\linewidth]{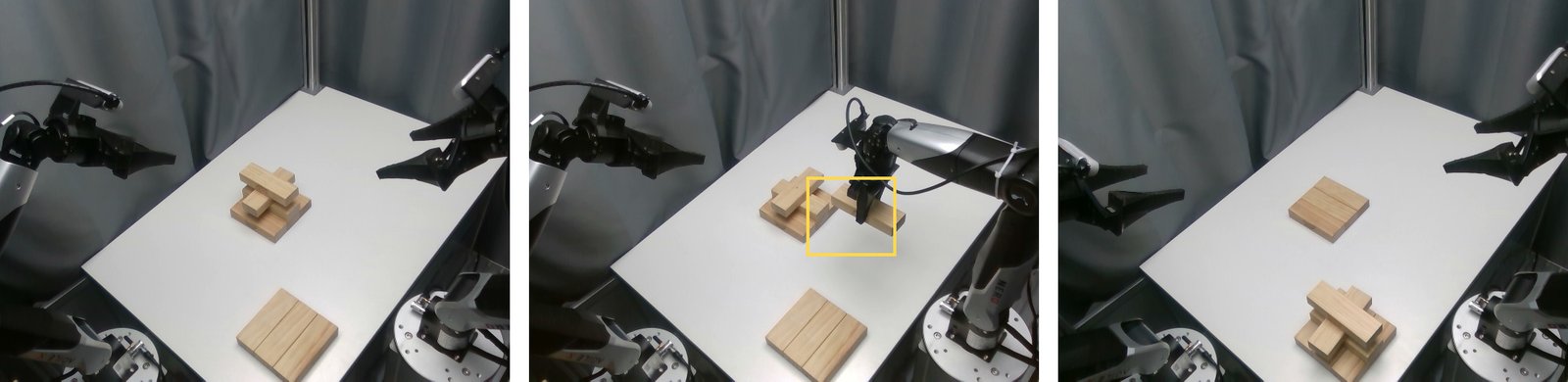}
  \caption{\textbf{Task A: Cross Transfer.} Initial state, representative transfer, and \mbox{complete-task final state.}}
  \label{fig:task-a}
\end{figure}

\begin{figure}[H]
  \centering
  \includegraphics[width=\linewidth]{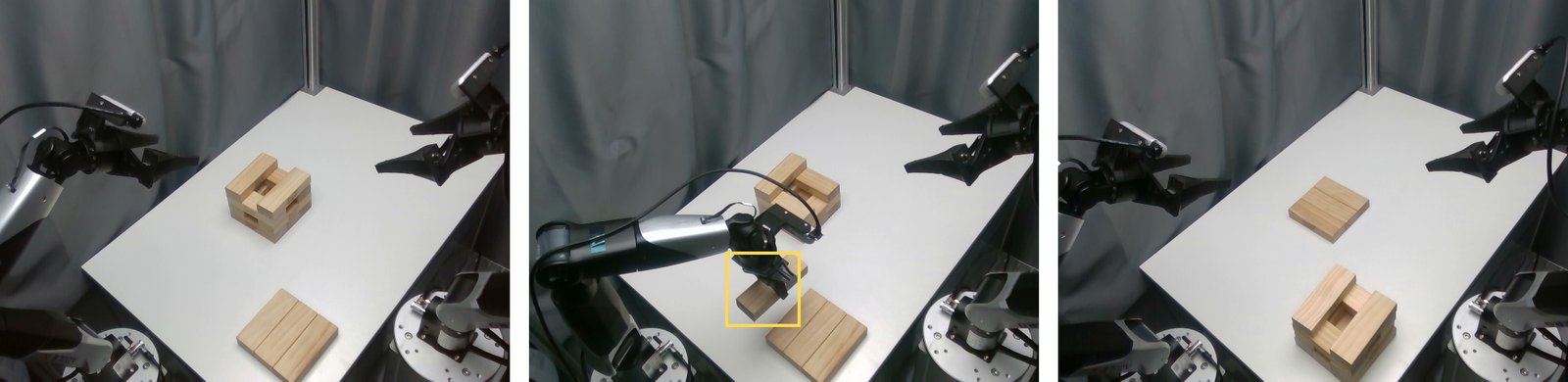}
  \caption{\textbf{Task B: Two-Block Transfer.} Initial state, representative transfer, and \mbox{complete-task final state.}}
  \label{fig:task-b}
\end{figure}

\begin{figure}[H]
  \centering
  \includegraphics[width=\linewidth]{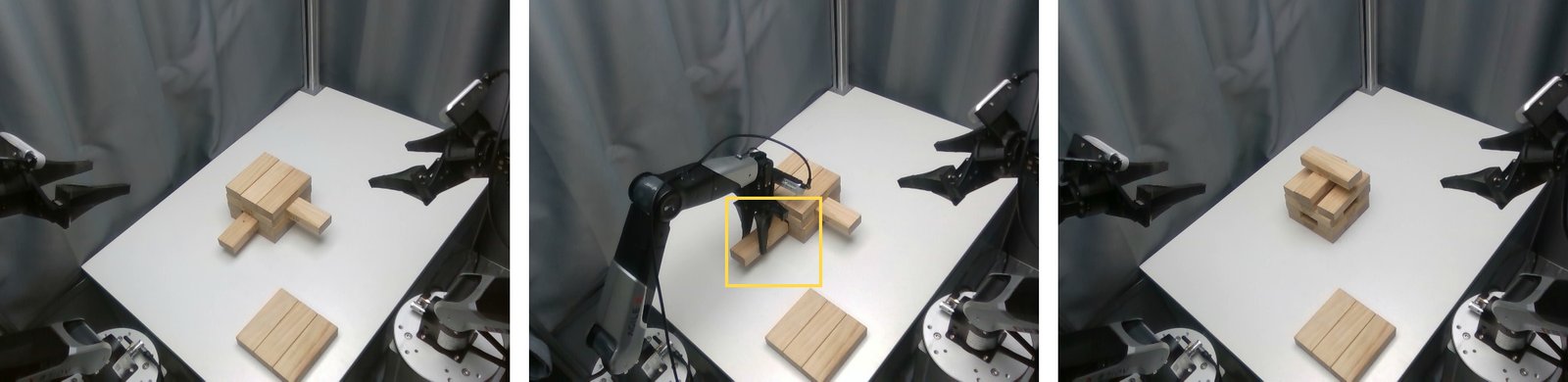}
  \caption{\textbf{Task C: Extract and Stack.} Initial state, representative extraction, and \mbox{complete-task final state.}}
  \label{fig:task-c}
\end{figure}

\begin{figure}[H]
  \centering
  \includegraphics[width=\linewidth]{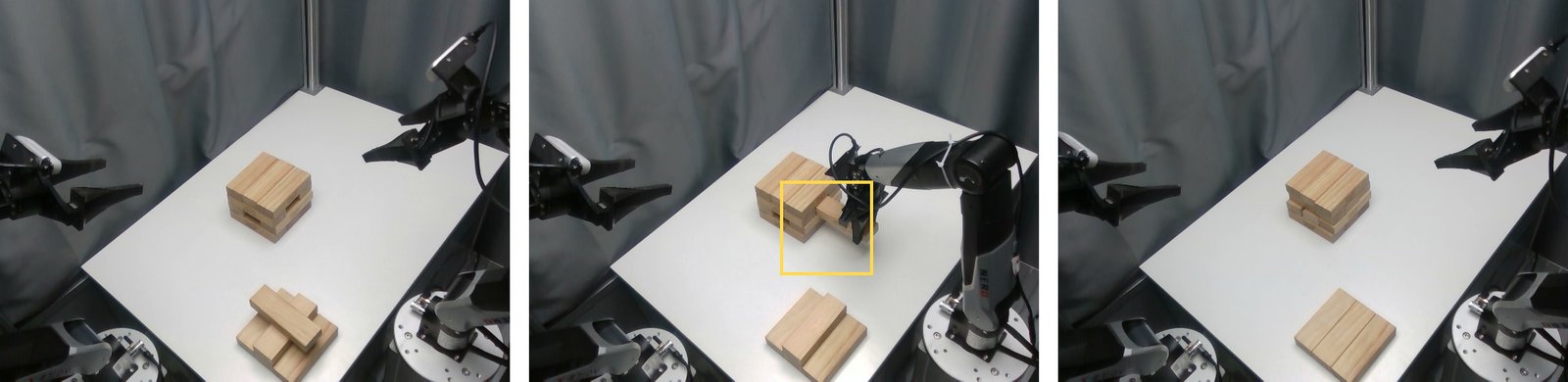}
  \caption{\textbf{Task D: Lateral Insertion.} Initial state, representative insertion, and \mbox{complete-task final state.}}
  \label{fig:task-d}
\end{figure}

\begin{figure}[H]
  \centering
  \includegraphics[width=\linewidth]{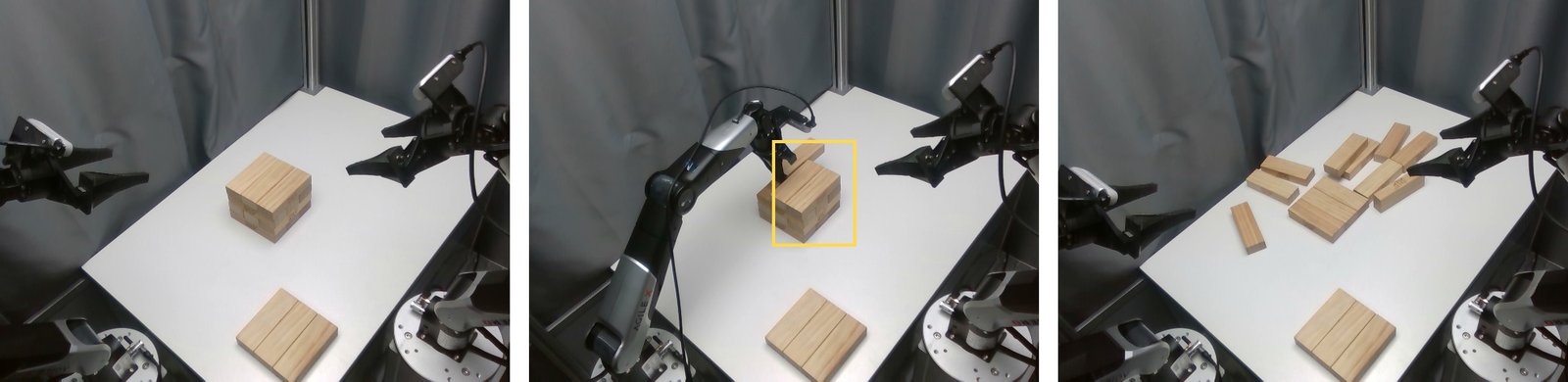}
  \caption{\textbf{Task E: Layerwise Pushdown.} Initial state, representative push, and \mbox{complete-task final state.}}
  \label{fig:task-e}
\end{figure}

\begin{figure}[H]
  \centering
  \includegraphics[width=\linewidth]{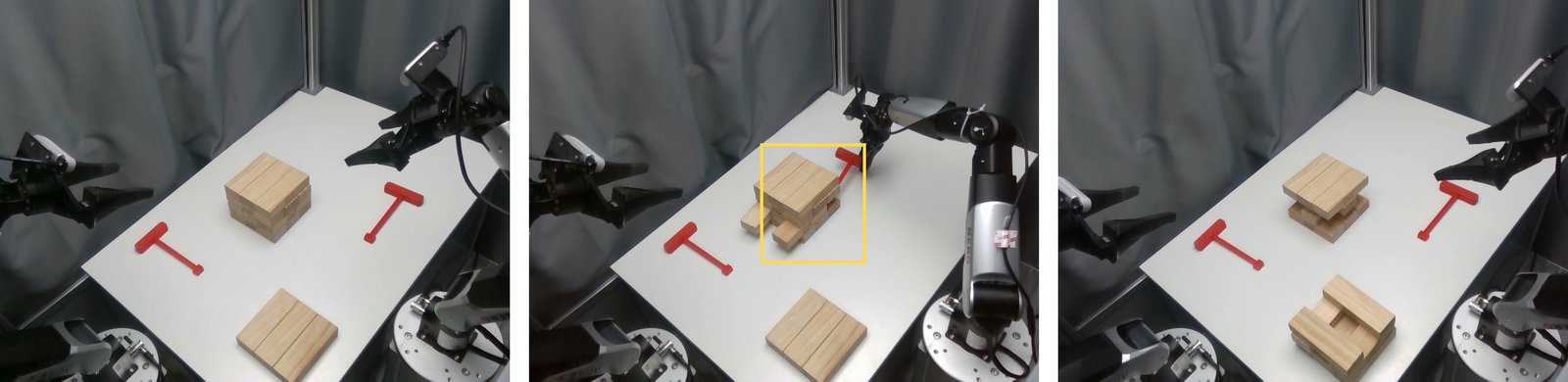}
  \caption{\textbf{Task F: Tool-Assisted Extraction.} Initial state, representative tool-assisted push, and complete-task final state.}
  \label{fig:task-f}
\end{figure}

Table~\ref{tab:task-suite-overview} names the six task families and their difficulty groups. Figures~\ref{fig:task-a}--\ref{fig:task-f} then show the initial state, one representative intermediate operation, and the final state of the complete task. Each task is paired with its own three-frame figure. All panels are real-robot observations from the left-back camera; the yellow box marks the representative operation region rather than an object mask.

\begin{table}[H]
  \centering
  \caption{The six task families and their difficulty groups. Each family has two- and three-layer variants.}
  \label{tab:task-suite-overview}
  \small
  \renewcommand{\arraystretch}{1}
  \setlength{\tabcolsep}{3pt}
  \begin{tabular}{>{\raggedright\arraybackslash}p{0.12\linewidth}>{\raggedright\arraybackslash}p{0.32\linewidth}>{\raggedright\arraybackslash}p{0.48\linewidth}}
    \toprule
    Difficulty & Task & Scenario \\
    \midrule
    \multirow{2}{*}{Easy}
      & Task A: Cross Transfer
      & Cross-oriented single-block tower relocation. \\
      & Task B: Two-Block Transfer
      & Paired-block relocation with alternating layers. \\
    \midrule
    \multirow{2}{*}{Medium}
      & Task C: Extract and Stack
      & Extract center blocks and stack them on top. \\
      & Task D: Lateral Insertion
      & Insert blocks into constrained center slots. \\
    \midrule
    \multirow{2}{*}{Hard}
      & Task E: Layerwise Pushdown
      & Push designated blocks in a fixed layerwise order. \\
      & Task F: Tool-Assisted Extraction
      & Tool-assisted extraction and ordered relocation. \\
    \bottomrule
  \end{tabular}
\end{table}

\paragraph{Task A: Cross Transfer.}
Each source layer contains one target block, and adjacent layers alternate by approximately $90^\circ$. The robot transfers blocks one by one and reconstructs the layer order and cross orientation on the destination base. Success requires every block to be transferred with the prescribed orientation and the reconstructed tower \mbox{to remain stable.}

\paragraph{Task B: Two-Block Transfer.}
Each layer contains two side blocks, with adjacent layers alternating in orientation. The robot must preserve both the within-layer spacing and the layer-to-layer orientation while rebuilding the tower at a new location. Errors in an early placement change the support surface for every subsequent block.

\paragraph{Task C: Extract and Stack.}
The target center block is initially protruded to expose a limited grasping surface. The robot grasps the exposed end, extracts the block horizontally without destabilizing neighboring supports, and places it at the prescribed tower-top pose. The operation combines constrained extraction with a stability-sensitive placement.

\Needspace{18\baselineskip}
\paragraph{Task D: Lateral Insertion.}
The robot grasps an additional block, aligns it with the narrow gap between two side blocks, inserts it, and pushes it to the required depth. Small angular errors can jam the block or disturb \mbox{the surrounding structure.}

\paragraph{Task E: Layerwise Pushdown.}
Starting at the top of a full tower, the robot pushes designated blocks according to the prescribed arm-specific order before proceeding to the next layer. Each contact changes the structure presented to later actions. Premature motion of an unprocessed block is recorded as non-target~disturbance.\looseness=-1

\paragraph{Task F: Tool-Assisted Extraction.}
One arm grasps a dedicated red tool, pushes two designated side blocks into graspable configurations, and returns the tool. The other arm then extracts the exposed blocks and places them in the destination region. The task combines tool use, sequential bimanual roles, and execution under \mbox{changing scene geometry.}

\subsection{Task Demonstration Collection and Annotation Protocol}
\label{sec:appendix-collection-protocol}

Each demonstration begins from the task-specific canonical reset and is assigned a two- or three-layer configuration before recording starts. Synchronized observations and robot commands are recorded continuously from the initial state until the complete task reaches its final stability check or the episode is terminated. The operator follows the fixed primitive sequence for that configuration. Any change in order, omitted target, or recovery action is logged explicitly for quality review rather than being silently absorbed into a neighboring~primitive.\looseness=-1

Every semantic action is annotated using the vocabulary in Table~\ref{tab:atomic-primitives}, together with the manipulated object, its parent G/P step, start and completion boundaries, success flag, failure reason, and the identities of disturbed non-target blocks. Table~\ref{tab:task-operation-denominators} gives the canonical collection sequence and its G/P assignment. The two count columns cover all 12 task-layer configurations. We omit a separate total column because the LHPR denominator is always $N^G+N^P$.

\begin{table}[H]
\caption{Canonical collection sequences and fixed G/P counts for the 12 task configurations. Entries $x/y$ denote $N^G=x$ and $N^P=y$; the LHPR denominator is $x+y$.}
  \label{tab:task-operation-denominators}
  \centering
  \small
  \renewcommand{\arraystretch}{1}
  \setlength{\tabcolsep}{3pt}
  \begin{tabular}{c>{\raggedright\arraybackslash}p{0.62\linewidth}cc}
    \toprule
    Task & Canonical primitive sequence and G/P assignment & 2L G/P & 3L G/P \\
    \midrule
    A & Per source layer: \textsc{Grasp} [G] $\rightarrow$ \textsc{Place} [P]. & 2/2 & 3/3 \\
    B & Per source block: \textsc{Grasp} [G] $\rightarrow$ \textsc{Place} [P]; two blocks are transferred in every layer. & 4/4 & 6/6 \\
    C & Per target: \textsc{Grasp}$\rightarrow$\textsc{Extract} [one G] $\rightarrow$ \textsc{Place} [P]. & 1/1 & 2/2 \\
    D & Per insertion block: \textsc{Grasp} [G] $\rightarrow$ \textsc{Insert} [P]. & 1/1 & 2/2 \\
    E & Each prescribed \textsc{Push} is one step; pushes in the first phase occupy G and those in the second phase occupy P. & 3/3 & 6/3 \\
    F & Per cycle: \textsc{Grasp} tool [G] $\rightarrow$ two \textsc{Push} steps [G,G] $\rightarrow$ \textsc{Place} tool [P] $\rightarrow$ two repetitions of \textsc{Grasp}$\rightarrow$\textsc{Extract} [G] $\rightarrow$ \textsc{Place} [P]. & 5/3 & 10/6 \\
    \bottomrule
  \end{tabular}

\end{table}

\subsection{Stepwise Evaluation Procedure}
\label{sec:appendix-operation-accounting}

Evaluation trajectories are scored against the same planned operation sequence using \mbox{the following procedure:}\looseness=-1
\begin{enumerate}
  \item Load the ordered G/P plan associated with the task and layer configuration in Table~\ref{tab:task-operation-denominators}.
  \item Mark a step as attempted when its first required primitive begins, and separately determine whether its success criterion is met. Only successfully completed G/P steps enter the LHPR numerator; failed, unstarted, or skipped steps do not. Retries do not create additional progress credit.
  \item Mark the step successful only when all primitives assigned to that step meet their completion conditions. A failure of any required primitive makes the parent G/P step unsuccessful without creating an additional step.
  \item For each executed step, record the identities of disturbed non-target blocks across all constituent primitives. The same block is counted at most once within that step and is counted again if disturbed during a later step.
  \item At episode termination, determine TSR from the complete task state and aggregate successful G steps, successful P steps, executed steps, and disturbed block occurrences according to the metric definitions in Section~\ref{sec:task-configurations-metrics}.
\end{enumerate}

Task F illustrates the mapping without repeating a separate accounting narrative for every task. In its two-layer configuration, grasping the tool, two tool-assisted pushes, and the two grasp--extract transfers form five G steps. Returning the tool and placing the two extracted blocks form three P steps. The planned sequence is therefore $5\mathrm{G}+3\mathrm{P}$ and has an LHPR denominator of eight. The three-layer configuration repeats the same collection cycle, yielding $10\mathrm{G}+6\mathrm{P}$ and a denominator of sixteen. All other task counts follow directly from the corresponding row of Table~\ref{tab:task-operation-denominators}.

\section{Success, Failure, and Annotation Criteria}
\label{sec:appendix-criteria}

\subsection{Objective Episode Criteria}
\label{sec:appendix-objective-criteria}

We derive all reported metrics from a common set of episode-level event
records.  Each task is first decomposed into predefined atomic operations,
which are assigned to the G and P groups described in
Section~\ref{sec:task-configurations-metrics}.  For standard transport tasks,
G denotes acquiring or extracting a target block and P denotes placing or
inserting it.  For pushing and tool-mediated tasks, G and P denote the
task-specific operation stages fixed in the corresponding protocol.  The
operation order and the number of planned G and P steps are fixed before
evaluation and are shared by all policies in SIM and REAL.

An episode succeeds only when all prescribed operations are completed and the
terminal arrangement meets the task definition: intended blocks occupy their
target locations and orientations, the required structure is preserved, and
the arrangement remains stable after release. Momentary goal contact followed
by displacement or collapse is insufficient. Human review uses the full
trajectory to distinguish target contact from stable completion. The operational criteria below specify the placement, restacking,
and disturbance thresholds used for annotation, together with the
\mbox{video-based task-completion criteria.}

\paragraph{Task-specific scoring criteria.}
Table~\ref{tab:task-scoring-evidence} summarizes the G/P boundaries, terminal
conditions, and observation criteria used for human evaluation.

\begin{table}[H]
\caption{Task-specific human-scoring specification. G/P assignments follow
Appendix~\ref{sec:appendix-collection-protocol}. Observation criteria apply to the corresponding task-specific operations.}
\label{tab:task-scoring-evidence}
\centering\small
\setlength{\tabcolsep}{3pt}
\begin{tabularx}{\linewidth}{@{}p{0.08\linewidth}XX@{}}
\toprule
Task & G/P boundaries and terminal success & Pose and observation criteria \\
\midrule
A & G: secure acquisition; P: released transfer. All blocks reconstruct the ordered cross tower. & Prescribed orientation judged from video; block placement stable for 10 s. \\
B & G: acquire each block; P: release at destination. All paired layers preserve spacing and orientation. & Spacing and orientation judged from video; block placement stable for 10 s. \\
C & G: grasp and fully extract; P: release at tower top. All designated center blocks are restacked. & Restacking height $\pm15$ mm; stable placement for 10 s; final arrangement judged from video. \\
D & G: secure acquisition; P: release into slot. All designated insertions completed. & Insertion judged from video; block remains in its prescribed slot for at least 10 s after release. \\
E & Each prescribed push is one G/P step according to its assigned phase. All ordered pushes completed. & Completion of the prescribed displacement and end state judged from video. \\
F & G: tool acquisition, each tool push, and each grasp--extraction; P: tool return and block placement. All cycles completed. & Tool return and graspable protrusion judged from video; block placement stable for 10 s. \\
\bottomrule
\end{tabularx}

\end{table}

\paragraph{Disturbance, termination, and validity.}
For each operation, non-target block-center translation greater than $10$\,mm
counts as disturbance; the fixed foundation and current target are excluded.
A block counts once within an operation and again if disturbed in a later
operation. Episodes have a 420 s time limit. A policy-induced safety stop or
irrecoverable task failure is retained as failure; hardware-failure trials
are~excluded.\looseness=-1

The archived automatic grasp proxy additionally used $0.3$ s of prior holding,
a $25$ mm grasp-point distance, a $70$ mm gripper opening, and force/relative-motion
checks. These implementation-specific proxies define the archived automatic check;
reported episode scores follow the human criteria above.

For episode $i$, we record terminal success $s_i$, successful G/P operation counts $S_i^G,S_i^P$, cumulative non-target disturbance $D_i$, and validity $v_i$. Successful progress is $C_i=S_i^G+S_i^P$. The ODR denominator is derived as $E_i=C_i+(1-s_i)$, not independently annotated. For the disturbance numerator, let $A_i$ denote the number of operations actually started and $\mathcal B_{ij}$ the non-target blocks disturbed during operation $j$:
\begin{equation}
D_i=\sum_{j=1}^{A_i}|\mathcal B_{ij}|.
\label{eq:episode-disturbance-count}
\end{equation}
A block contributes once per operation and may contribute again in a later
operation. The denominator adds one counted step to each unsuccessful episode,
including a terminal-state failure. Thus,
$\sum_i E_i=\sum_i C_i+N-\sum_i s_i$. This derived count summarizes successful
operations and episode outcome; it is distinct from an attempt or retry log.
Disturbances from failed operations remain in $D_i$.
Table~\ref{tab:annotation-records} summarizes the records and their uses.

\paragraph{Metric interpretation.}
Each planned G/P operation receives success credit at most once. LHPR is the
planned-count-weighted combination of GSR and PSR and measures total completed
operations. TSR additionally checks the terminal arrangement. Disturbance
counts refer to blocks outside the prescribed target set and exclude tools.
ODR uses the counted-step denominator defined above; zero denominators and
missing annotations produce \mbox{an unavailable metric.}

\begin{table}[H]
\caption{Primitive episode records and their use in the benchmark metrics.
}
  \label{tab:annotation-records}
  \centering
  \small
  \setlength{\tabcolsep}{4pt}
  \begin{tabular}{>{\centering\arraybackslash}p{0.12\linewidth}p{0.56\linewidth}p{0.20\linewidth}}
    \toprule
    Record & Episode-level meaning & Derived use \\
    \midrule
    $s_i$ & Entire task and terminal state satisfy the protocol & TSR \\
    $S_i^G$ & Successfully completed G-group operations & GSR \\
    $S_i^P$ & Successfully completed P-group operations & PSR \\
    $C_i$ & Successful G/P operations, $S_i^G+S_i^P$ & LHPR \\
    $E_i$ & Derived counted steps, $C_i+1-s_i$ & ODR \\
    $D_i$ & Cumulative non-target block-disturbance occurrences & ODR \\
    $v_i$ & Whether the trial is valid and enters the denominator & All metrics \\
    \bottomrule
  \end{tabular}

\end{table}

Among valid episodes, any episode that does not satisfy the complete success
predicate is a task failure.  A timeout, a policy-induced safety stop, or a
policy action that makes further completion impossible remains a valid task
failure.  A trial is marked invalid only when evaluation integrity is lost for
reasons external to the policy, such as hardware or communication failure,
missing observations, corrupted records, or an incorrect initial scene.
Hardware-failure trials are excluded from the reported cohort; policy-induced
failures remain in the denominator. The episode time \mbox{limit is 420 s.}

\subsection{Human Annotation and Agreement}
\label{sec:appendix-human-annotation}

\paragraph{Annotation protocol.}
Each evaluation episode receives two human annotations, with third-person
adjudication of disagreements, using the same criteria in REAL and SIM. Annotators record task success, successful G/P counts, disturbance,
and trial validity from the trajectory. Agreed fields are retained; disputed
fields are reviewed by a third evaluator against the corresponding video
segment. The annotation record associates source ratings and adjudication decisions
with the episode identity. All reported metrics are computed from the final human labels
in both domains.

\paragraph{Paired ratings.}
\rev{We compare the two annotators' original ratings, recorded before
adjudication, for each of the 960
evaluation episodes across Tasks A--F (80 REAL and 80 SIM episodes per task).
When more than two annotators rated an episode, we select the first two in
Unicode name order, independently of their scores.}

\paragraph{Agreement measures.}
For $q\in\{s,S^G,S^P,\ell\}$, exact agreement is
\begin{equation}
 A_q=\frac{1}{N}\sum_{i=1}^N\mathbf{1}[q_i^{(1)}=q_i^{(2)}].
\end{equation}
Here $\ell_i^{(a)}=(S_i^{G,(a)}+S_i^{P,(a)})/K_i$ is the
LHPR assigned by annotator $a$, with the same planned denominator $K_i$ for
both ratings. LHPR agreement is the fraction of episodes with identical
normalized progress; G and P agreement is also reported separately.

\rev{For each operation, a non-target block contributes one disturbance occurrence
if its center moves more than $10$\,mm. Motion near this threshold can be difficult to resolve
from video, both for human observers and for vision models. Because a single
episode can contain several such judgments, we allow a difference of up to
two occurrences when comparing the two human annotators' episode totals.
The disturbance column reports the percentage of episodes satisfying
$|D_i^{(1)}-D_i^{(2)}|\leq 2$, where $D_i^{(a)}$ is annotator $a$'s
total for episode $i$. ODR uses the \mbox{adjudicated disturbance counts.}}

\begin{table}[H]
\caption{\rev{Agreement across Tasks A--F. Each cell lists REAL / SIM.
For task success, successful G and P counts, and LHPR, agreement requires an
exact match. The disturbance column counts an episode as agreeing when the two
annotators' totals differ by 0, 1, or 2 occurrences.}}
\label{tab:annotation-agreement}
\centering\footnotesize
\setlength{\tabcolsep}{3pt}
\resizebox{\linewidth}{!}{%
\begin{tabular}{@{}lcccccc@{}}
\toprule
 & Episodes & \multicolumn{5}{c}{Agreement (\%) $\cdot$ REAL / SIM} \\
\cmidrule(l){3-7}
Task & REAL / SIM & Task success & G count & P count & LHPR & Disturbance ($|\Delta D|\leq 2$) \\
\midrule
A & 80 / 80 & 100.00 / 97.50 & 100.00 / 100.00 & 100.00 / 93.75 & 100.00 / 93.75 & 98.75 / 100.00 \\
B & 80 / 80 & 98.75 / 100.00 & 95.00 / 96.25 & 95.00 / 98.75 & 92.50 / 95.00 & 98.75 / 95.00 \\
C & 80 / 80 & 97.50 / 97.50 & 100.00 / 78.75 & 100.00 / 97.50 & 100.00 / 76.25 & 98.75 / 86.25 \\
D & 80 / 80 & 98.75 / 100.00 & 93.75 / 100.00 & 97.50 / 96.25 & 91.25 / 96.25 & 100.00 / 90.00 \\
E & 80 / 80 & 97.50 / 98.75 & 77.50 / 90.00 & 88.75 / 93.75 & 76.25 / 91.25 & 90.00 / 98.75 \\
F & 80 / 80 & 100.00 / 98.75 & 87.50 / 100.00 & 92.50 / 98.75 & 83.75 / 98.75 & 83.75 / 97.50 \\
\midrule
Overall & 480 / 480 & 98.75 / 98.75 & 92.29 / 94.17 & 95.63 / 96.46 & 90.63 / 91.88 & 95.00 / 94.58 \\
\bottomrule
\end{tabular}}
\end{table}

\paragraph{Final evaluation records.}
\label{sec:annotation-consolidation}
Metrics are computed from the final episode labels obtained through the
annotation and adjudication protocol above.

\paragraph{Automatic scoring.}
\label{sec:appendix-sim-annotation-alignment}
\label{sec:appendix-unified-scoring}
The automatic SIM scorer is checked against human-annotated SIM episodes.
All reported benchmark results use human labels. The agreement statistics in
Table~\ref{tab:annotation-agreement} compare human ratings; the automatic
scorer is evaluated separately.

\section{Real-World Platform}
\label{sec:appendix-real-platform}

\begin{figure}[H]
  \centering
  \includegraphics[width=\linewidth]{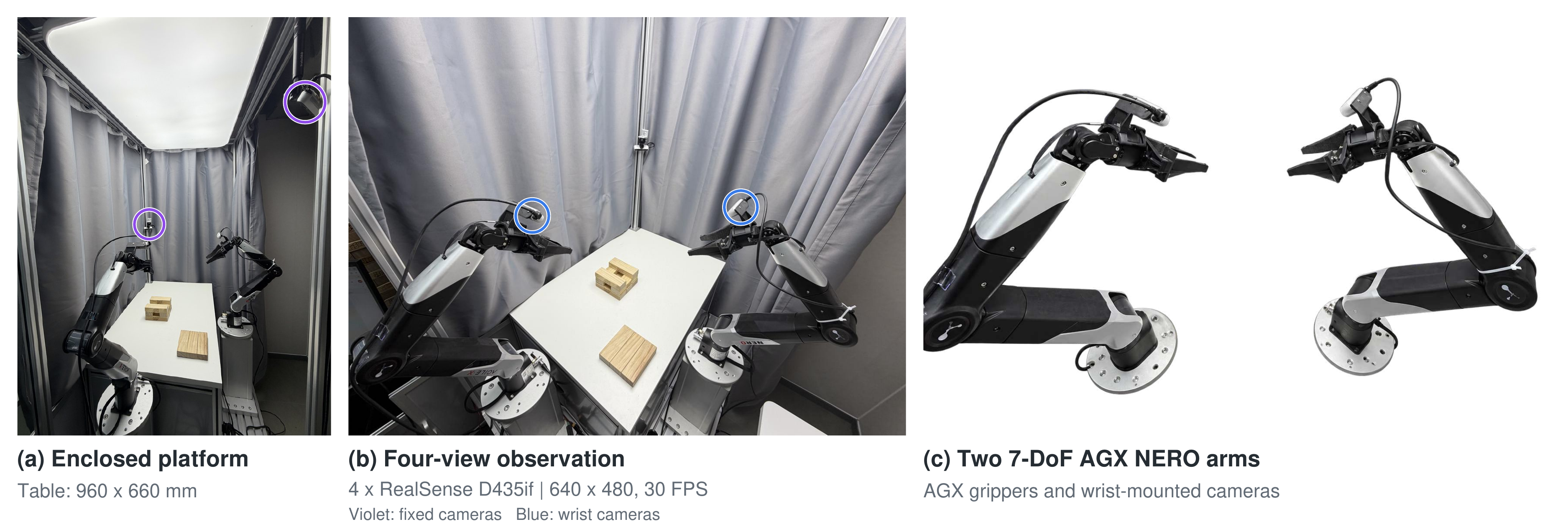}
  \caption{\textbf{TOWER real-world platform.} (a) The enclosed station with
  overhead lighting; violet circles mark the two fixed cameras.
  (b) The bimanual workspace; blue circles mark the two wrist-mounted cameras.
  (c) An AI-assisted background-removal illustration of the robot arms,
  grippers, and wrist cameras. Panels (a) and (b) are original photographs
  with camera annotations.}
  \label{fig:real-world-platform}
\end{figure}

This section describes the physical hardware, camera arrangement, and task
objects used for real-world data collection and evaluation.
Figure~\ref{fig:real-world-platform} shows the station and camera arrangement.

\subsection{Robot and Control System}
\label{sec:appendix-real-robot-control}

The platform uses two seven-degree-of-freedom AGX NERO manipulators,
referred to as the left and back (rear) arms. Each arm carries an AGX Gripper.
The arms run firmware version 1.20 and communicate over CAN at
$1\,\mathrm{Mbps}$. Four Geschwister Schneider CAN--USB adapters provide
the leader and follower CAN channels for the two arm systems.
Each robot is mounted on a BY-D1200-500 lifting column with an effective
travel of $500\,\mathrm{mm}$ and a dedicated BY-D1200 control unit
communicating over Modbus TCP.

The PNP-1200-3 station has a $1200\times900\,\mathrm{mm}$ chassis and a
$960\times660\,\mathrm{mm}$ work surface. Its external support frame is
approximately $2250\,\mathrm{mm}$ high and carries the lighting and
light-shielding enclosure. Illumination is provided by two adjustable
three-colour light panels, each approximately $110\times70\,\mathrm{cm}$
and rated at $196\,\mathrm{W}$. A GPU workstation handles camera
acquisition, policy inference, robot control, and data storage.

\subsection{Camera System}
\label{sec:appendix-real-camera-system}

Four Intel RealSense D435if RGB-D cameras observe the workspace.
Two cameras are mounted on the left and back wrists, and two are fixed
at the left-rear and right-front viewpoints. The RGB streams are
configured at $640\times480$ pixels and $30\,\mathrm{FPS}$. This arrangement
provides both stationary workspace views and views that move with the
end effectors. Camera mounting hardware includes two PNP-Vision-D435if
support kits with extension cables, angle flanges, and adjustable mounts.
The four cameras connect through a Genesys Logic USB~3.1 hub.
Camera alignment and correspondence with the simulated viewpoints are
reported in Appendix~\ref{sec:appendix-camera-calibration}.

\subsection{Blocks, Foundations, and Initial-State Construction}
\label{sec:appendix-real-initial-state}

The real-world platform uses rectangular wooden blocks with nominal
dimensions of $150\times50\times30\,\mathrm{mm}$. Measurements of ten
physical specimens yielded lengths of $150.19\pm0.25\,\mathrm{mm}$,
widths of $50.23\pm0.31\,\mathrm{mm}$, and masses of
$102.04\pm3.37\,\mathrm{g}$; the recorded heights ranged from
$29.2$ to $30.2\,\mathrm{mm}$. Here, $\pm$ denotes the sample standard
\mbox{deviation across specimens.}

\begin{figure}[t]
\centering
\includegraphics[width=\linewidth]{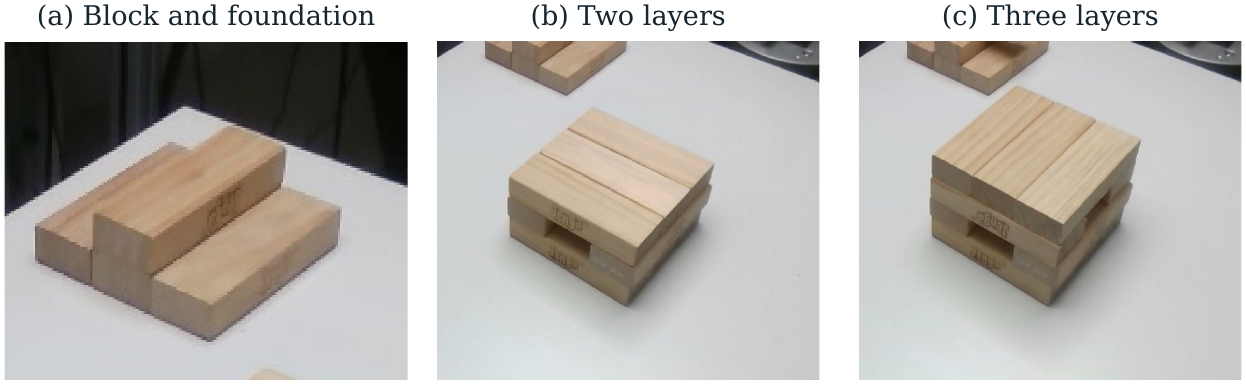}
\caption{\textbf{Blocks, foundations, and initial structures.} Crops from
recorded REAL frames show a target block, its supporting foundation, and
two- and three-layer Task D configurations. Images retain the physical scene;
only display rotation and cropping are applied.}
\label{fig:real-blocks-initial-states}
\end{figure}

Each foundation comprises three side-by-side blocks, forming a nominal
$150\times150\,\mathrm{mm}$ footprint with a height of $30\,\mathrm{mm}$.
Figure~\ref{fig:real-blocks-initial-states} illustrates the objects and initial structures. The foundations provide fixed positional references for constructing the
task configurations and are distinguished from the blocks manipulated
during a trial. Task-specific arrangements include paired, crossed, and
aligned upper layers, as well as central gaps for insertion and initially
protruding center blocks for extraction.

For real-world initial-state construction, the foundations remain at
their designated locations. Initial configurations are varied manually
by rotating a set of manipulated blocks relative to these references,
while preserving the structure required by each task, including layer
arrangements, insertion gaps, and protruding extraction blocks.

\clearpage
\section{Simulation Environment}
\label{sec:appendix-simulation}

This section specifies the simulation environment used for evaluation,
including scene implementation and rendering, physics and contact parameters,
robot control, and initialization. These settings define how policy commands
are executed and how observations are generated in simulation.

\subsection{Simulator and Scene Implementation}
\label{app:simulator-implementation}

\begin{figure}[t]
\centering
\includegraphics[width=\linewidth]{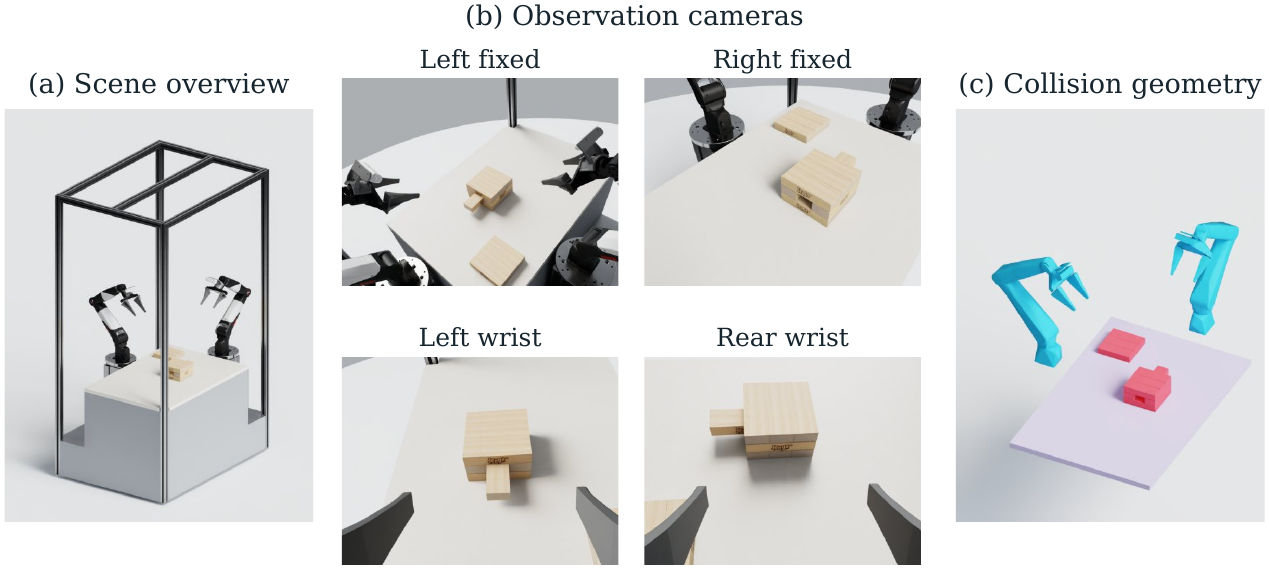}
\caption{\textbf{Simulation scene and observations.} Task C--2 shown through
an overview camera, four observation cameras, and a collision-geometry view.
Cyan denotes robot geometry, coral denotes blocks, and pale purple denotes
the table. Camera mounts are shown as authored input meshes for decomposition.}
\label{fig:simulation-overview}
\end{figure}

Simulation experiments are conducted in NVIDIA Isaac Sim 5.1.0 with
GPU-accelerated PhysX dynamics.
The public benchmark release runs the same task suite on Isaac Sim 6.1
(Appendix~\ref{sec:appendix-reproducibility}).
Images are generated using the RTX real-time
renderer in \texttt{RaytracedLighting} mode. Each evaluator process
instantiates one environment on a selected GPU; parallel evaluations run as
independent processes. Figure~\ref{fig:simulation-overview} shows the scene, camera observations, and collision geometry. Scenes are composed in Universal Scene Description
(USD), with a task manifest selecting the station, object layout, runtime
parameters, and initial robot state.

The station contains two seven-degree-of-freedom Nero manipulators with
parallel-jaw grippers. Robot links and task objects use separate visual and
collision geometry, with convex collision approximations for robot links and
standard blocks. Foundation blocks are kinematic, whereas all manipulated
blocks are dynamic rigid bodies. For one taller task-specific support, an
override replaces the mesh collider with a cuboid while retaining its visual
geometry.

The USD stage is Z-up and uses millimetres
(\texttt{metersPerUnit}$=10^{-3}$), while the evaluator interface uses SI
units: metres for translation and gripper opening, radians for revolute joints,
and seconds for time. Block poses are expressed in the environment frame, and
serialized quaternions follow $(x,y,z,w)$ ordering. Four RGB cameras provide
right-front, left-back, left-wrist, and back-wrist observations at
$640\times480$ resolution. Rendering is decoupled from physics stepping, so
capturing an observation does not advance the simulation.

\paragraph{Rendering and lighting.}
Four RGB views are rendered at $640\times480$ pixels using RTX
real-time rendering (\texttt{RaytracedLighting}) with Deep Learning
Anti-Aliasing (DLAA). The direct-lighting, indirect-diffuse, reflection,
dome-light, and shadow sampling settings are each set to $16$.
Regular captures use four render subframes. Motion blur and DLSS
frame generation are disabled, while the runtime retains
the ray-tracing cache. Image capture does \mbox{not advance physics.}

Lighting combines the station's rectangular overhead light with a
runtime dome light. The overhead light has intensity $3000$, exposure
$0$, and enabled colour-temperature adjustment at $5600$ K; intensity
normalization is disabled. The dome light has intensity $650$ and
exposure $0$. Intensities are reported in native USD light units.
These light-exposure values are distinct from camera exposure and
renderer post-processing.

\subsection{Physics Parameters}
\label{app:physics-parameters}

Table~\ref{tab:sim-physics} lists the simulation configuration. We use the
Temporal Gauss--Seidel solver with GPU dynamics and GPU broad-phase collision
detection.

\begin{table}[H]
\caption{Simulation configuration.}
  \label{tab:sim-physics}
  \centering
  \small
  \begin{tabular}{p{0.55\linewidth}p{0.34\linewidth}}
    \toprule
    Parameter & Reported configuration \\
    \midrule
    Physics step / simulator step & $1/120$ s / $1/30$ s \\
    Physics substeps per simulator step & $4$ \\
    Gravity & $(0,0,-9.81)\,\mathrm{m\,s^{-2}}$ \\
    Constraint solver & TGS; GPU dynamics and broad phase \\
    Block solver iterations (position / velocity) & $16/4$ \\
    Robot solver iterations (position / velocity) & $32/1$ \\
    Maximum block depenetration speed & $1\,\mathrm{m\,s^{-1}}$ \\
    Block friction (static / dynamic) & $0.551/0.263$ \\
    Block restitution & $0.02$ \\
    Finger friction (static / dynamic) & $2.4/2.0$ \\
    Standard block size and mass &
      $0.150\times0.050\times0.030\,\mathrm{m}$; $0.1056\,\mathrm{kg}$ \\
    Taller task-specific support size and mass &
      $0.150\times0.050\times0.032\,\mathrm{m}$; $0.11264\,\mathrm{kg}$ \\
    Finger effort limit & $3\,\mathrm{N}$ per finger \\
    Initial settling duration & $1\,\mathrm{s}$ \\
    \bottomrule
  \end{tabular}

\end{table}

Robot-link inertial properties are inherited from the composed USD assets.
The implementation supports arm-specific drive-gain, armature, and
joint-friction bundles with runtime readback checks. Their correspondence with measured robot
motion is evaluated separately in Appendix~\ref{sec:appendix-robot-response}.
The block masses above are assigned at runtime; the taller support mass is
scaled in proportion to its height.

The final SIM evaluations use block coefficients $0.551/0.263$, matching the
force-gauge estimates in \mbox{Appendix~\ref{sec:appendix-friction-calibration}.}\looseness=-1

\subsection{Robot Controller and Action Execution}
\label{app:action-execution}

The archived simulator interface accepts a 16-dimensional absolute-position command comprising
seven joint targets and one gripper-opening target for each arm. Joint targets
are expressed in radians and gripper openings in metres. Commands are mapped
to named articulation degrees of freedom and applied through position drives;
the non-commanded lifter joints remain fixed in this implementation. This rollout path uses
joint-space commands directly and does not invoke inverse kinematics or an
operational-space controller.

SIM evaluation applies the fitted robot-dynamics parameters and arm delays.

\paragraph{Action channels and execution.}
The $\pi_{0.5}$ adapter receives 18 absolute physical channels,
ordered as seven joints, lift, and gripper for each arm. It selects zero-based
indices $(0{:}6,8,9{:}15,17)$ for the simulator and records but discards lift
targets at indices 7 and 16. Simulator observations insert logical zeros in
those two lift slots; the physical lifters remain at their configured poses.
Both lifts remain fixed for all four SIM~policies.\looseness=-1

Both SIM and REAL execute the first 16 targets from each predicted action sequence, then acquire new observations and request the next prediction (Section~\ref{sec:experimental-setup}).

Gripper openings are clipped to $[0,0.1]\,\mathrm{m}$ and converted to equal
and opposite finger displacements. Commands with an invalid dimension or a
non-finite entry are rejected. Arm targets are not additionally clipped in
command space; the articulation's joint, velocity, and effort limits remain
active. At reset, the evaluator restores object poses, clears dynamic-object
velocities, initializes robot state and position targets, and allows the scene
to settle for $1$ s. It then restores the task-specific robot state with zero
joint velocity and clears the episode clock and controller \mbox{history before
rollout.}

\subsection{Simulation Initialization and Randomization}
\label{app:simulation-initialization}

Each environment is initialized from a scene manifest and a saved robot
configuration. Reset restores object poses and clears dynamic-body
velocities. Following $1$ s of physical settling, robot joint positions
are restored with zero joint velocities, and the simulation clock and
controller history are reset.

Layout generation is reproducible through a seed derived from the base
scene seed and a layout identifier. The reported evaluations reuse
fixed layout identifiers and robot initializations across repetitions;
scene perturbations are not resampled, and optional asset randomization
is disabled. Repetitions therefore share the configured layout \mbox{and robot initialization.}

\section{Real-to-Sim Alignment}
\label{sec:appendix-real-to-sim}

This section describes how the simulated environment is aligned with the
physical setup through scene reconstruction, camera alignment, contact and
friction measurements, and robot-response calibration. We report each component's measurement procedure, fitted parameters,
and validation results.

\subsection{Scene Reconstruction}
\label{sec:appendix-scene-reconstruction}
\appendixheadingbreak

\begin{figure}[t]
  \centering
  \includegraphics[width=\linewidth]{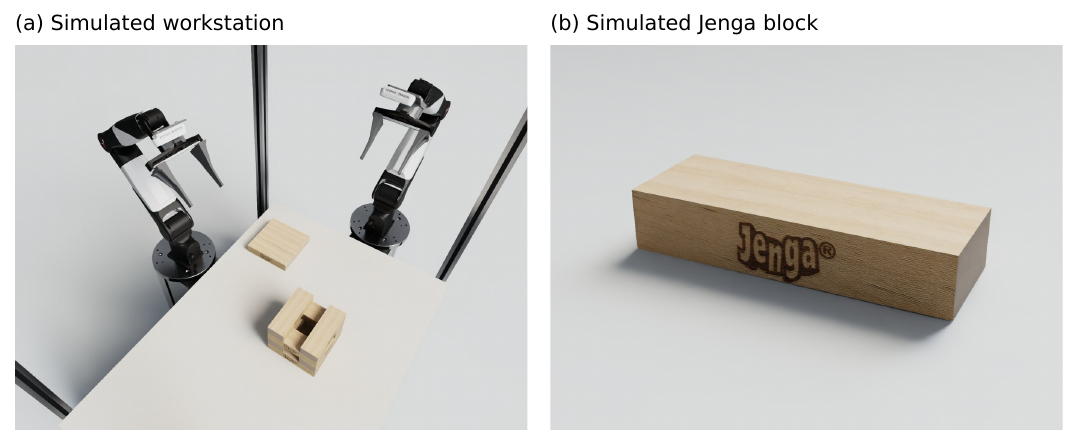}
  \caption{\textbf{Scene reconstruction.} Reconstructed assets for the
  simulation environment: (a) the simulated workstation and (b) the simulated
  Jenga block.}
  \label{fig:scene-reconstruction}
\end{figure}

\paragraph{Workstation.}
The physical workstation was reconstructed through an agent-assisted
CAD-to-USD workflow. The station CAD assembly provided the geometric basis for
the simulated work surface and supporting structure, while photographs of the
physical setup guided the refinement of visible materials and appearance. The
station was assembled with the two robot models and task objects in a common
simulation scene. Figure~\ref{fig:scene-reconstruction}(a) shows the resulting
workstation using the station asset referenced by the local $\pi_{0.5}$
evaluation~configuration.\looseness=-1

\paragraph{Jenga blocks.}
The block asset combines a supplied mesh with photo-guided surface
reconstruction. The mesh was cleaned and normalized to nominal dimensions of
$150\times50\times30\,\mathrm{mm}$. Photographs guided the generation of
face-specific textures representing wood grain and printed markings; roughness
and normal maps provide additional surface detail. Thus, the asset combines
explicit geometry with photograph-conditioned appearance, rather than
constituting a photogrammetric reconstruction of an individual specimen.
Figure~\ref{fig:scene-reconstruction}(b) shows the resulting simulation asset.

\paragraph{Measured object variability.}
The physical blocks are not dimensionally identical. Measurements of ten
specimens yielded lengths of $150.19\pm0.25\,\mathrm{mm}$ and widths of
$50.23\pm0.31\,\mathrm{mm}$, while observed heights ranged from $29.2$ to
$30.2\,\mathrm{mm}$. Their masses were $102.04\pm3.37\,\mathrm{g}$. Here,
$\pm$ denotes the sample standard deviation across specimens. These measurements characterize the
physical objects and distinguish their variability from the nominal geometry
of the canonical simulation asset. Simulation mass and contact parameters are
reported separately with physics alignment.

\subsection{Camera Alignment}
\label{sec:appendix-camera-calibration}

\paragraph{Static-camera data and conventions.}
We align the static RGB-D camera poses with the metric station model without
using fiducial tags as optimization evidence. Each camera contributes 20
synchronized \(640\times480\) RGB frames with depth aligned to the color
imager. Frames 0--14 are used for pose selection and frames 15--19 are held
out until the pose is frozen. Intrinsics are taken from the recorded camera
profiles and remain fixed. The cameras are physically inverted; the
\(180^\circ\) rotation is applied only for visualization and is not included
in either the intrinsic or extrinsic matrices. The right-front camera is the
optimized view, whereas the left-back camera is evaluated as a
verification-only view and is not re-optimized on the final~capture.\looseness=-1

\paragraph{Static-camera optimization.}
The calibration scene contains the \(960\times660\,\mathrm{mm}\) worktop and
41 measured Jenga-block placements distributed over three heights. A robust
table-plane estimate initializes roll, pitch, and camera height. For the
right-front camera, a Sobol search evaluates 8,192 hypotheses over yaw and
the optical-axis intersection with the worktop. Independent pose basins are
then refined using coarse-to-fine point-to-plane ICP on tabletop and fixed
hardware points. Occlusion-aware Jenga silhouettes disambiguate symmetric
tabletop solutions. The selected basin undergoes a final six-degree-of-freedom
refinement using equally normalized table and Jenga silhouette, contour, and
depth residuals. Pixels lacking simulated support receive a fixed penalty
rather than being discarded. Movable robot pixels are excluded from the
objective and are used only for qualitative full-frame inspection.

\paragraph{Static-camera held-out evaluation.}
Table~\ref{tab:static-camera-validation} reports evaluation after freezing the
camera poses. Depth entries are the median, 75th-percentile, and
90th-percentile absolute errors over fixed real pixels.

\begin{table}[H]
  \centering
  \caption{Held-out static-camera alignment on frames 15--19. Depth errors are
  in millimetres.}
  \label{tab:static-camera-validation}
  \small
  \setlength{\tabcolsep}{4pt}
  \begin{tabular}{lccc}
    \toprule
    Camera role & Jenga IoU & Table P50/P75/P90 & Jenga P50/P75/P90 \\
    \midrule
    Right-front (optimized) & 0.9353 & 2.39/3.71/6.60 & 3.59/8.63/15.91 \\
    Left-back (verification) & 0.9095 & 5.11/10.68/22.13 & 7.92/14.44/24.49 \\
    \bottomrule
  \end{tabular}
\end{table}

\begin{figure}[!htbp]
  \centering
  \includegraphics[width=\linewidth]{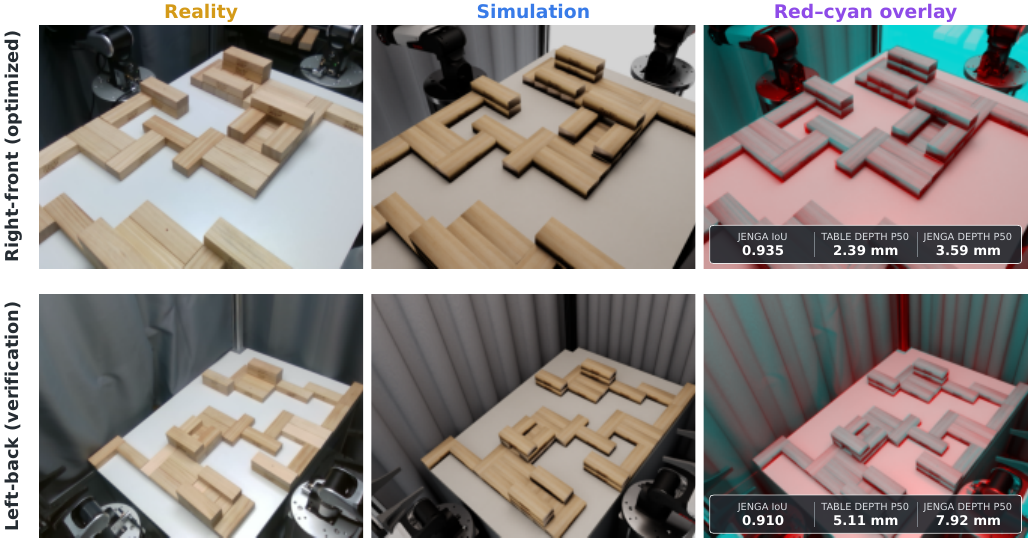}
  \caption{Qualitative validation of the frozen static-camera extrinsics.
  Each row shows the recorded image, the simulation rendered from the
  corresponding camera, and a red--cyan overlay (red: reality; cyan:
  simulation). The right-front camera is optimized, whereas the left-back
  camera is a verification-only view. Images are rotated $180^\circ$ for
  display; the calibration remains in the original optical frame.}
  \label{fig:static-camera-overlay}
\end{figure}

The right-front result is the calibrated static-camera extrinsic (Figure~\ref{fig:static-camera-overlay}). The
left-back row quantifies cross-view verification rather than an independently
optimized final pose. Remaining disagreement can arise from robot-state
timing, station-asset geometry, illumination, and material appearance; these
effects are not absorbed into the camera transform.

\paragraph{Wrist camera-to-gripper calibration.}
Each wrist camera is calibrated as a rigid camera-to-gripper transform using
manually reviewed silhouettes of the two gripper fingers. We sample four
temporally separated frames (0, 1600, 3200, and 4787) from a 4,788-frame
episode. Fingers are annotated separately, while the camera mount, gripper
base, robot body, blocks, table, and background are excluded. Let
\(\boldsymbol{\xi}\in\mathbb{R}^6\) be a translation and axis--angle residual
applied to the nominal transform, such that
\(T(\boldsymbol{\xi})=\Delta T(\boldsymbol{\xi})T_0\). Isaac Sim renders
per-link instance masks at each recorded arm configuration. For frame \(k\),
we minimize
\begin{equation}
  \mathcal{L}_k
  =
  \left(1-\overline{\operatorname{IoU}}_k\right)
  {}+0.25\left(1-\operatorname{IoU}^{\cup}_k\right)
  {}+0.05\,d^{\mathrm{edge}}_k,
  \label{eq:wrist-camera-loss}
\end{equation}
where the first term averages the two finger IoUs, the second measures their
union, and \(d^{\mathrm{edge}}\) is the mean symmetric edge Chamfer distance
in pixels. The frame-average objective includes \(0.01\) times a
bound-normalized quadratic prior. Fixed-seed differential evolution followed by Powell
refinement searches within \(\pm25\,\mathrm{mm}\) and \(\pm12^\circ\).

\paragraph{Wrist-camera selection and validation.}
For the left wrist, calibration raises the mean per-finger IoU from 0.727 to
0.855 and reduces median edge error from 7.83 to 4.23 pixels. Fits from
separate episode splits agree within \(1.37\,\mathrm{mm}\) and
\(0.65^\circ\). For the back wrist, the nominal transform already achieves
0.912 mean IoU and a 2.35-pixel median edge error; the optimized candidate is
worse and inconsistent across splits. We therefore accept the optimized
left-wrist residual but retain a zero residual for the back wrist.
Table~\ref{tab:wrist-camera-selection} summarizes the quantitative evidence
for these choices.

\begin{table}[H]
  \centering
  \caption{Wrist-camera model selection. IoU is mean per-finger intersection
  over union (higher is better); edge error is the median symmetric Chamfer
  distance in pixels (lower is better).}
  \label{tab:wrist-camera-selection}
  \small
  \setlength{\tabcolsep}{3pt}
  \begin{tabular}{lccccc}
    \toprule
    Camera & \shortstack{Nominal\\IoU} & \shortstack{Optimized\\IoU}
      & \shortstack{Nominal\\edge} & \shortstack{Optimized\\edge}
      & Retained \\
    \midrule
    Left wrist & 0.727 & \textbf{0.855} & 7.83 & \textbf{4.23} & Optimized \\
    Back wrist & \textbf{0.912} & 0.856 & \textbf{2.35} & 3.98 & Nominal \\
    \bottomrule
  \end{tabular}
\end{table}

For completeness, the retained residual vectors are
\begin{equation}
  \boldsymbol{\xi}_{\mathrm{left}}
  =(16.46,-10.54,-2.55;\,-4.71,-7.14,1.34),
  \qquad
  \boldsymbol{\xi}_{\mathrm{back}}=\boldsymbol{0},
  \label{eq:wrist-camera-accepted-residuals}
\end{equation}
where the first three entries are translation in millimetres and the final
three are axis--angle \mbox{rotation in degrees.}

\begin{figure}[!htbp]
  \centering
  \includegraphics[width=\linewidth]{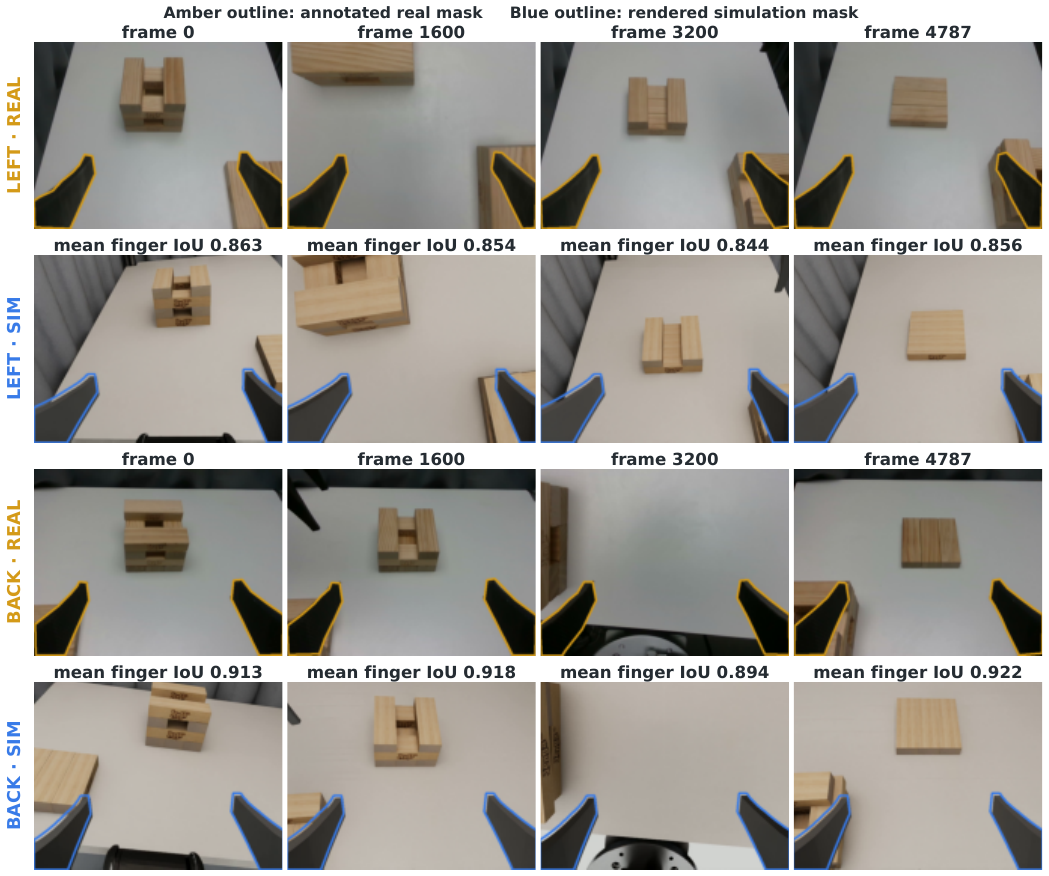}
  \caption{Accepted wrist-camera silhouette alignment at all four sampled
  poses. The optimized left-wrist transform remains consistent across the
  episode, while the back wrist retains its nominal transform. Amber outlines
  show the annotated real masks and blue outlines show the rendered simulation
  masks.}
  \label{fig:wrist-camera-accepted-alignment}
\end{figure}

The final transforms are checked over the complete 4,788-frame replay and at
all four sampled poses (Figure~\ref{fig:wrist-camera-accepted-alignment}). The calibration aligns gripper silhouettes across
views and provides a visual-proxy estimate of the wrist-camera~transform.\looseness=-1

\subsection{Physics Alignment}
\label{sec:appendix-friction-calibration}

\begin{figure}[!htbp]
  \centering
  \begin{minipage}[t]{0.48\linewidth}
    \centering
    \includegraphics[width=\linewidth]{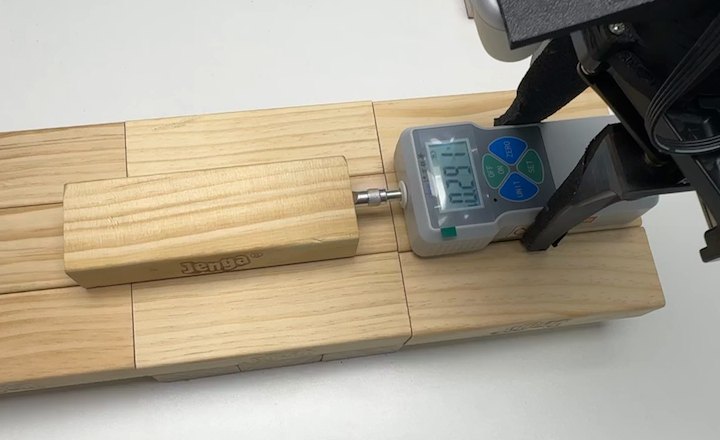}
    \\[0.3em]\small (a) Jenga--Jenga contact
  \end{minipage}\hfill
  \begin{minipage}[t]{0.48\linewidth}
    \centering
    \includegraphics[width=\linewidth]{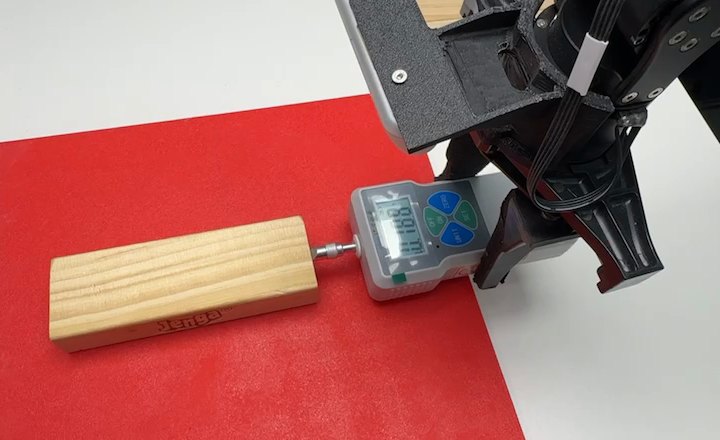}
    \\[0.3em]\small (b) Jenga--PLA contact
  \end{minipage}
  \caption{Contact-friction setup. The robot-held force gauge pushes the test block on (a) Jenga and (b) PLA.}
  \label{fig:friction-calibration-setup}
\end{figure}

\paragraph{Apparatus and protocol.}
We measured Jenga--Jenga and Jenga--PLA contact using a NERO robot arm, a
digital force gauge, and a single \(96.6\,\mathrm{g}\) test block (Figure~\ref{fig:friction-calibration-setup}). The block was
placed on a level Jenga or PLA support and loaded only by its own weight,
giving a normal force of \(F_n=mg=0.9473\,\mathrm{N}\). The robot translated the
gauge horizontally against the block. We performed ten static and ten dynamic
trials for each contact pair. The static measurement was the maximum force
immediately before breakaway. For the dynamic measurement, the force-gauge
display was sampled from \(30\,\mathrm{fps}\) video at \(2\,\mathrm{Hz}\),
perspective-rectified, and manually reviewed. Unreadable frames and frames
outside the sliding interval were excluded. For each trial, we averaged the
readings from \(0.5\) to \(1.5\,\mathrm{s}\) after force first exceeded
\(0.1\,\mathrm{N}\), thereby excluding the initial loaded sample and the
stationary holding~tail.\looseness=-1

\paragraph{Coefficient estimates.}
For each trial, we computed \(\mu=F_t/F_n\), where \(F_t\) is the measured
tangential force. Table~\ref{tab:friction-calibration} reports the mean and
sample standard deviation across the ten trials.

\begin{table}[H]
  \centering
  \caption{Measured friction coefficients (mean \(\pm\) sample SD; ten trials
  per contact pair and regime).}
  \label{tab:friction-calibration}
  \small
  \setlength{\tabcolsep}{8pt}
  \begin{tabular}{lcc}
    \toprule
    Contact pair & Static coefficient & Dynamic coefficient \\
    \midrule
    Jenga--Jenga & \(0.551 \pm 0.046\) & \(0.263 \pm 0.029\) \\
    Jenga--PLA   & \(0.392 \pm 0.073\) & \(0.242 \pm 0.027\) \\
    \bottomrule
  \end{tabular}
\end{table}

\paragraph{Simulator material parameters.}
Under the average material-combination rule,
\(\mu_{AB}=(\mu_A+\mu_B)/2\), the measured Jenga--Jenga coefficient sets the
Jenga material value. Solving
\(\mu_{\mathrm{PLA}}=2\mu_{\mathrm{Jenga,PLA}}-\mu_{\mathrm{Jenga}}\)
yields \((\mu_s,\mu_d)=(0.551,0.263)\) for Jenga and
\((0.234,0.221)\) for PLA (from unrounded sample means). The PLA values are inverse-fit settings for the
measured cross-material contact, distinct from a PLA--PLA measurement.
Dynamic coefficients are estimated from the sliding-force window; velocity
and gauge response delay were not synchronously recorded. The measured Jenga
pair was applied in the final SIM evaluations. Result-linked deployment
records document the Jenga pair; the inverse-fit PLA values and average
combination rule are reported as proposed settings
(Appendix~\ref{app:physics-parameters}).\looseness=-1

\subsection{Robot-Response Calibration}
\label{sec:appendix-robot-response}

\paragraph{Scope and data collection.}
We align each NERO arm independently to free-motion joint trajectories. The procedure identifies effective closed-loop response parameters for
simulation. For each of the
seven joints, we recorded small- and medium-step motions and slow- and
fast-sine motions. This produced 28 fitting and 28 disjoint held-out
trajectories per arm. Each recording contains commanded and measured joint
positions, measured motor velocity, and command and feedback timestamps.

\paragraph{Replay and fitting objective.}
Commands are replayed in Isaac Lab using zero-order hold.
Simulated states are interpolated to the original, nonuniform feedback
timestamps before comparison. Only the intentionally excited joint
contributes to a trajectory's loss. For trajectory \(r\), the objective is
\begin{equation}
  \mathcal{L}_r(\theta)
  =
  \operatorname{MSE}\!\left(q_{\mathrm{sim}}-q_{\mathrm{real}}\right)
  {}+0.05\,\operatorname{MSE}\!\left(
    \dot q_{\mathrm{sim}}-\dot q_{\mathrm{real}}\right).
  \label{eq:robot-response-loss}
\end{equation}
Losses are first averaged within each motion type and then equally across the
four types, preventing the longer sine trajectories from dominating the
step trajectories. Identification uses a robot-only scene; the second arm,
table contacts, and Jenga objects are excluded.

\paragraph{Optimization.}
We use two-stage CMA-ES with population eight, 12 generations per stage, and
seed zero. Stage~1 fits seven armatures, seven viscous-friction coefficients,
seven Coulomb-friction coefficients, and one shared command delay per arm.
The respective search ranges are \([10^{-5},1]\,\mathrm{kg\,m^2}\),
\([0,7]\), \([0,0.5]\), and zero to five control steps. Stage~2 freezes these
values and fits seven \(K_p\) and seven \(K_d\) gains in logarithmic space,
with ranges \([1,10^5]\) and \([0.01,4000]\), respectively. The fitted shared
delays are \(5\,\mathrm{ms}\) for the left arm and \(10\,\mathrm{ms}\) for the
back arm. The fitted arm delays are applied during SIM evaluation.

\paragraph{Held-out validation.}
Table~\ref{tab:robot-response-validation} compares the source-scene baseline
with the fitted model on the 28 held-out trajectories per arm. The fit reduces aggregate position and velocity errors in both arms;
per-joint validation \mbox{is summarized below.}

\begin{table}[H]
  \centering
  \caption{\textbf{Robot-response validation.} Aggregate held-out trajectory
  error (improvements from unrounded RMSE); lower is better.}
  \label{tab:robot-response-validation}
  \begingroup
  \color{black}
  \small
  \setlength{\tabcolsep}{5pt}
  \renewcommand{\arraystretch}{1}
  \begin{tabular}{llccc}
    \toprule[0.9pt]
    \textbf{Arm} & \textbf{Metric} & \textbf{Baseline} & \textbf{Fitted}
      & \textbf{Improvement} \\
    \midrule[0.5pt]
    Left & Position RMSE (\(\mathrm{deg}\))
      & \textcolor{black}{1.693}
      & \textcolor{black}{\textbf{1.218}}
      & \textcolor{black}{\textbf{28.0\%}} \\
    & Velocity RMSE (\(\mathrm{rad\,s^{-1}}\))
      & \textcolor{black}{0.507}
      & \textcolor{black}{\textbf{0.278}}
      & \textcolor{black}{\textbf{45.2\%}} \\
    Back & Position RMSE (\(\mathrm{deg}\))
      & \textcolor{black}{1.705}
      & \textcolor{black}{\textbf{1.390}}
      & \textcolor{black}{\textbf{18.5\%}} \\
         & Velocity RMSE (\(\mathrm{rad\,s^{-1}}\))
      & \textcolor{black}{0.508}
      & \textcolor{black}{\textbf{0.248}}
      & \textcolor{black}{\textbf{51.1\%}} \\
    \bottomrule[0.9pt]
  \end{tabular}
  \endgroup
\end{table}

\paragraph{Held-out response results.}
The fitted model reduces held-out position RMSE by \(28.0\%\) and
\(18.5\%\), and velocity RMSE by \(45.2\%\) and \(51.1\%\), for the left
and back arms, respectively. Per-joint checks identify a left joint~7 friction
value of \(6.943\), within one percent of its search bound, and back-arm
position-error increases of \(26.2\%\) and \(19.1\%\) for joints~4 and~7.
The latter exceed the five-percent degradation criterion, so the fit retains
provisional status under the validation protocol. Multiple-seed fits yield
similar trajectory errors with different gain settings. These results
characterize the effective free-motion response model used for~calibration.\looseness=-1

\FloatBarrier
\Needspace{8\baselineskip}
\section{Dataset and Demonstration Collection}
\label{sec:appendix-dataset}

\subsection{Demonstration Collection}
\label{sec:appendix-real-demonstrations}
\label{sec:appendix-sim-demonstrations}

REAL demonstrations are collected through leader--follower teleoperation on
the platform in Appendix~\ref{sec:appendix-real-platform}. SIM demonstrations
are generated by scripted task controllers in the environment in
Appendix~\ref{sec:appendix-simulation}. Both follow the task-specific initial
states and G/P operation sequences in Appendix~\ref{sec:task-details}.
Each episode contains one task and layer setting and records four camera
streams, robot state, command targets, end-effector poses, and timestamps.
Corresponding camera views are matched by physical viewing direction.
Hardware and scene illustrations are provided in the platform and simulation
appendices and are not repeated here.

The demonstration dataset spans 455.7 hours across six tasks, two tower heights,
and two domains. Each of the 24 domain-task-layer settings provides 500 training
and two validation episodes: 12,000 training and 48 validation episodes in total
(6,000 training and 24 validation episodes per domain). The 960 policy-evaluation
episodes are reported separately from these demonstrations.

Original recordings are retained. Demonstration selection screens recording
integrity and suitability for training; it is distinct from evaluation
validity. Policy-induced failures remain valid evaluation outcomes under
Appendix~\ref{sec:appendix-criteria}.

\subsection{Unified Data Representation}
\label{sec:appendix-unified-data-representation}

REAL and SIM trajectories use a shared physical representation, summarized
in Table~\ref{tab:data-representation}. The 18-dimensional vector is ordered as
left-arm J1--J7, left lift J8, left gripper, followed by the corresponding
channels of the back arm. Original HDF5 recordings store the fourteen arm
joints and two grippers separately from the two lift channels; conversion
assembles them into the shared vector.

\begin{table}[H]
\caption{Shared trajectory representation. Training samples are built at 10\,Hz; source files retain original timestamps.}
\label{tab:data-representation}
\centering\small
\setlength{\tabcolsep}{4pt}
\begin{tabular}{p{0.18\linewidth}p{0.29\linewidth}p{0.43\linewidth}}
\toprule
Modality & Representation & Semantics and use \\
\midrule
Images & Four RGB streams & Two global and two wrist views; policy observations. \\
Robot state & 18 dimensions & Measured arm angles (rad), lift heights (mm), and absolute gripper widths. \\
Action & 18 dimensions & Recorded command targets; model-specific relative transforms are applied during policy adaptation. \\
End-effector pose & 14 dimensions & Position and quaternion $(x,y,z,w)$ per arm in its base frame; retained for auditing, not the joint-policy action target. \\
Task instruction & One string per episode & Shared instruction for corresponding SIM and REAL task settings. \\
Timing & Frame indices and timestamps & Preserve observation--command alignment and source-frame correspondence. \\
SIM annotations & Object states and events & Support automatic evaluation; excluded from shared policy inputs. \\
\bottomrule
\end{tabular}

\end{table}

Recorded lift state is the measured height; the demonstration interface stores
lift command targets on the $\{0,50,\ldots,500\}$\,mm grid. This recording
convention is distinct from a policy's continuous output representation.
Absolute physical quantities are retained in the source data. Action horizons,
relative-action transforms, and normalization are specified per model rather
than encoded as a universal policy target. The complete storage schema is
retained in the accompanying implementation documentation.

\subsection{Data Construction and Split}
\label{sec:appendix-data-construction}

Curated episodes are ordered by collection start time within each
domain-task-layer setting. Of the 502 demonstrations in each setting, the first
two are held out for validation and the remaining 500 supply training data. Held-out episodes do not contribute
to normalization statistics. The chronological holdout supports offline data and model checks;
closed-loop performance is measured through the evaluation rollouts. Model-specific internal splits can further reduce the effective training subset.

Training samples are converted at 10\,Hz with common sampling indices across
modalities, preserving observation--command correspondence and source-frame
indices. Post-conversion checks verify \mbox{dimensions}, episode counts, instructions,
and video readability. The shared representation is separated from each
policy's action transform and normalization, which are applied during model-specific adaptation.

\section{Complete Evaluation Protocol}
\label{sec:appendix-evaluation}
\appendixheadingbreak

\subsection{Training--Evaluation Domain Matrix}
\label{sec:appendix-domain-matrix}

The reported comparison evaluates REAL-trained policies in REAL and
SIM-trained policies in SIM. Each architecture is trained separately for each
task-layer configuration and domain (Section~\ref{sec:experimental-setup}).
Matching is defined at the configuration level through shared architectures,
task definitions, and scoring criteria. Each pair compares domain-specific
checkpoints and aggregates independently collected episodes within the
corresponding configuration. REAL demonstrations are collected through
teleoperation, and SIM demonstrations are generated by \mbox{scripted controllers
(Appendix~\ref{sec:appendix-real-demonstrations}).}

\Needspace{18\baselineskip}
\subsection{Baseline Training Configurations}
\label{sec:baseline-training-configs}

\begin{table}[H]
\centering
\caption{\rev{Fine-tuning configurations for the REAL and SIM baselines.
Batch is the number of samples per optimizer update across all devices.
Warmup and budget are measured in optimizer updates.}}
\label{tab:baseline-finetuning-configs}
\small
\setlength{\tabcolsep}{4pt}
\begin{tabular}{@{}lcccc@{}}
\toprule
 & $\pi_{0.5}$ & Fast-WAM & StarVLA-$\alpha$ & OpenWAM \\
\midrule
Initialization & $\pi_{0.5}$ Base & Wan2.2-TI2V-5B & Qwen3-VL-4B-Instruct & OpenWAM-Alpha \\
 & & + ActionDiT & + action head & (step 154,000) \\
Global batch & 16 & 16 & 128 & 64 \\
Learning rate & $2.5\times10^{-5}$ & $10^{-4}$ & $10^{-5}$ (backbone) & $10^{-4}$ \\
 & & & $10^{-4}$ (action head) & \\
Decay target / floor & $2.5\times10^{-6}$ & $10^{-6}$ & $5\times10^{-7}$ & $10^{-6}$ \\
Warmup & 2,000 & 1,500 & 750 & 500 \\
Training budget & 30,000 & 30,000 & 15,000 & 10,000 \\
Prediction horizon (frames) & 16 & 32 & 16 & 32 \\
\bottomrule
\end{tabular}

\smallskip
\begin{minipage}{\linewidth}\footnotesize
\rev{We report the default settings used to fine-tune each baseline on REAL and SIM demonstrations.}
\end{minipage}
\end{table}

\subsection{Trial Counts and Metric Implementation}
\label{sec:appendix-metric-implementation}

\paragraph{Reported cohort.}
The quantitative comparison covers Tasks A--F at two and three layers, with
four policies and ten valid episodes per domain and configuration. This gives
120 episodes per policy and domain, 480 per domain, and 960 in total.
Invalid-trial criteria follow Appendix~\ref{sec:appendix-objective-criteria}.

\paragraph{Paper-compatible aggregation reference.}
The accompanying \texttt{reproduction/paper\_metrics} package implements TSR,
GSR, PSR, successful-operation LHPR, ODR, pooled model ODR, Pearson
correlation, normalized MMRV, and CCC from episode labels. The reference
implementation checks incomplete labels, duplicate identities, group counts,
aggregation, and tie handling. It is separate from automatic trajectory~scoring.\looseness=-1

\paragraph{Configuration-level aggregation.}
The operation definitions and planned G/P counts are given in
Appendix~\ref{sec:task-details}, and primitive annotation fields in
Table~\ref{tab:annotation-records}. For each policy-task-layer--domain group,
the computation proceeds as follows:
\begin{enumerate}
  \item Retain valid episodes and verify that success labels, successful G/P
  counts, disturbance counts, and planned counts are available. Missing
  annotations are not replaced with zero; an affected metric remains
  unavailable until its required fields are resolved.
  \item Derive successful progress $C_i=S_i^G+S_i^P$ and counted steps
  $E_i=C_i+1-s_i$ for each episode, using the convention in
  Section~\ref{sec:task-configurations-metrics}. Failed attempts do not earn
  progress credit, and $E_i$ is not a measured attempt count.
  \item Compute TSR from the mean binary success label. Sum successful and
  planned G/P counts before dividing to obtain GSR, PSR, and LHPR; sum
  disturbances and counted steps before dividing to obtain ODR. Use the
  equations in Section~\ref{sec:task-configurations-metrics}. A zero denominator
  yields an undefined metric rather than an imputed value.
\end{enumerate}
Success and progress rates are displayed as percentages; ODR is reported as
block-disturbance occurrences per conventionally counted step, without
percentage scaling. Mean successful progress, $\bar C$, retains units of
operations per episode and is distinct from LHPR.

\paragraph{Model-level and cross-domain summaries.}
For model-level ODR, pool disturbance counts and counted steps over the same
twelve configurations before division; do not average configuration-level
ratios. Lower pooled ODR ranks higher. \rev{Table~\ref{tab:task-model-odr}
uses the same ratio for each task--policy pair, pooling both domains and
both heights (40 episodes per entry). Thus, task-wise ODR weights each
configuration by its counted-step total, rather than averaging the four
configuration-level ODR values.} For the correlation analysis, compute
one mean successful-step count per model and configuration in each domain,
then pair the domain means. Appendix~\ref{sec:agreement-statistical-analysis}
defines the resulting association and ranking statistics. All summaries use the same twelve task-layer configurations.

\paragraph{\rev{Sensitivity to the failure term.}}
\rev{Table~\ref{tab:odr-robustness} compares pooled model-level ODR with
disturbances per successful operation, $\sum_i D_i/\sum_i C_i$, which removes
the failure term $(1-s_i)$ from the denominator. The model ranking is
unchanged in both SIM and REAL.}

\begin{table}[H]
\caption{\rev{Model-level disturbance with and without the failure term
(lower is better; ranks in parentheses). Each entry pools 120 episodes per
policy and domain.}}
\label{tab:odr-robustness}
\centering\footnotesize
\setlength{\tabcolsep}{4pt}
\begin{tabular}{@{}lcccc@{}}
\toprule
 & \multicolumn{2}{c}{SIM} & \multicolumn{2}{c}{REAL} \\
\cmidrule(lr){2-3}\cmidrule(lr){4-5}
Policy & ODR & $\sum D/\sum C$ & ODR & $\sum D/\sum C$ \\
\midrule
StarVLA-$\alpha$ & 0.369 (1) & 0.409 (1) & 0.428 (2) & 0.481 (2) \\
OpenWAM          & 0.386 (2) & 0.427 (2) & 0.296 (1) & 0.320 (1) \\
Fast-WAM         & 0.502 (3) & 0.598 (3) & 0.493 (3) & 0.533 (3) \\
$\pi_{0.5}$      & 0.851 (4) & 1.075 (4) & 0.556 (4) & 0.658 (4) \\
\bottomrule
\end{tabular}
\end{table}

\Needspace{8\baselineskip}
\subsection{Statistical Analysis}
\label{sec:agreement-statistical-analysis}

\paragraph{Matched observations.}
The cohort specified in Appendix~\ref{sec:appendix-metric-implementation} yields 48 paired model--configuration means. Each pair comprises the SIM and REAL mean for the same model and task-layer configuration.

For model $m$, task-layer setting $t$, and domain $d$, let
$C_i^d=S_i^{G,d}+S_i^{P,d}$ and
$\bar C_{m,t}^d=n^{-1}\sum_i C_i^d$. Planned length is
$K_t=N_t^G+N_t^P$, giving normalized progress
$L_{m,t}^d=\bar C_{m,t}^d/K_t$. Raw means measure successful operations per
episode; normalized means measure the completed fraction of the task plan.
Counts follow the \mbox{G/P rules in Appendix~\ref{sec:task-details}.}

\paragraph{Association and ranking agreement.}
For a set of matched model--configuration pairs $\mathcal I$, write
$x_i=\bar C^{\mathrm{SIM}}_{m,t}$ and $y_i=\bar C^{\mathrm{REAL}}_{m,t}$.
We compute Pearson correlation on these mean successful step counts:
\begin{equation}
 r_{\mathcal I}=\frac{\sum_{i\in\mathcal I}(x_i-\bar x)(y_i-\bar y)}
 {\sqrt{\sum_{i\in\mathcal I}(x_i-\bar x)^2\sum_{i\in\mathcal I}(y_i-\bar y)^2}}.
 \label{eq:progress-pearson}
\end{equation}
Pearson summarizes linear association in execution progress. We complement
it with normalized mean maximum rank
violation (MMRV), following the directed comparison rule of
\citet{li2024simpler}. Let $R_{m,t}=\bar C^{\mathrm{REAL}}_{m,t}/K_t$ and
$S_{m,t}=\bar C^{\mathrm{SIM}}_{m,t}/K_t$. For $M=4$ policies and the
shared set $\mathcal T$ of twelve task-layer configurations,
\begin{align}
 V_{m,t}&=\max_{j\ne m}|R_{m,t}-R_{j,t}|\,\mathbf{1}
 \big[(S_{m,t}>S_{j,t})\ne(R_{m,t}>R_{j,t})\big],\\
 \mathrm{MMRV}_{\mathcal T}&=\frac{1}{|\mathcal T|}
 \sum_{t\in\mathcal T}\frac{1}{M}\sum_{m=1}^{M}V_{m,t}.
 \label{eq:normalized-mmrv}
\end{align}
A policy with no ordering disagreement contributes zero. Strict comparisons
retain directed ties: a SIM tie can disagree with a strict REAL ordering.
We average over policies and then equally over configurations.
Normalization by $K_t$ bounds MMRV to $[0,1]$ and removes task-length scaling
from its margins; scatter coordinates and Pearson \mbox{remain in raw steps.}

\paragraph{\rev{Policy-specific panels.}}
\rev{Each panel of Figure~\ref{fig:real-sim-progress-agreement} contains twelve
pairs for one policy, $\mathcal I_m$. Its Pearson coefficient follows
Eq.~\ref{eq:progress-pearson}; its MMRV contribution is
$v_m=|\mathcal T|^{-1}\sum_{t\in\mathcal T}V_{m,t}$, still comparing that
policy with the other three within each setting. In panel order
($\pi_{0.5}$, Fast-WAM, StarVLA-$\alpha$, OpenWAM), contributions are
0.0910, 0.1014, 0.1361, and 0.1583. Their unrounded mean is 0.1217.}

\paragraph{Absolute error.}
MAE is $|\mathcal I|^{-1}\sum_{i\in\mathcal I}|x_i-y_i|$, in successful
operations per episode. These statistics summarize the fixed set of
48 matched configuration means.

\paragraph{Normalized agreement and CCC.}
For the same 48 pairs, set $u_i=x_i/K_{t(i)}$ and $v_i=y_i/K_{t(i)}$.
For normalized analysis, Pearson correlation is computed on $(u_i,v_i)$,
and $100|\mathcal I|^{-1}\sum_i|u_i-v_i|$ gives MAE in percentage points.
The concordance correlation coefficient (CCC) is
\begin{equation}
 \rho_c=\frac{2\sigma_{uv}}
 {\sigma_u^2+\sigma_v^2+(\bar u-\bar v)^2},
 \qquad
 \sigma_{uv}=\frac{1}{|\mathcal I|}\sum_i(u_i-\bar u)(v_i-\bar v),
\end{equation}
where both variances also use divisor $|\mathcal I|$. Unlike Pearson
correlation alone, CCC penalizes differences in location and scale as well
as imperfect association. Normalization retains the same 48 configuration-mean pairs and scales
each pair by its prescribed task length. A zero variance makes Pearson undefined, and a zero
CCC denominator is also reported as undefined rather than imputed.

\begingroup
\newcommand{\towerepisodestatpair}[4]{\begin{tabular}{@{}c@{}}#1\,{\fontsize{7.5}{8.5}\selectfont$\pm$#2}\\[-2.5pt]#3\,{\fontsize{7.5}{8.5}\selectfont$\pm$#4}\end{tabular}}
\Needspace{12\baselineskip}
\subsection{Complete Metrics and Episode-Level Variability}
\label{sec:episode-variability}
Tables~\ref{tab:complete-metrics-2l} and~\ref{tab:complete-metrics-3l} provide the complete five-metric results for the two- and three-layer configurations, supporting the domain, progress, and height analyses in Sections~\ref{sec:real-sim-agreement}--\ref{sec:tower-height-scaling}.
Tables~\ref{tab:episode-stats-2l} and~\ref{tab:episode-stats-3l} report the mean and sample standard deviation of the five recorded fields for each policy-task-layer configuration in each domain. For ten episodes, $\bar{x}=\frac{1}{10}\sum_{i=1}^{10}x_i$ and $\mathrm{SD}(x)=\sqrt{\frac{1}{9}\sum_{i=1}^{10}(x_i-\bar{x})^2}$. These statistics describe variation across episodes using the original binary success labels and operation or disturbance counts.

\newcommand{\towercompletepair}[2]{\begin{tabular}{@{}c@{}}#1\\[-2.5pt]#2\end{tabular}}
\begin{table}[H]\centering
\caption{Complete policy performance: Two-layer configurations. Each task column pairs SIM (top) and REAL (bottom). TSR, GSR, PSR, and LHPR are percentages ($\uparrow$); ODR is disturbed block-occurrences per counted step ($\downarrow$).}
\label{tab:complete-metrics-2l}
\begingroup\fontsize{9}{10.5}\selectfont\renewcommand{\arraystretch}{1.02}\setlength{\tabcolsep}{1.5pt}
\begin{tabularx}{\linewidth}{@{}p{52pt} p{32pt} *{6}{>{\centering\arraybackslash}X}@{}}\toprule
Policy & Metric & \shortstack{A\\{\scriptsize SIM / REAL}} & \shortstack{B\\{\scriptsize SIM / REAL}} & \shortstack{C\\{\scriptsize SIM / REAL}} & \shortstack{D\\{\scriptsize SIM / REAL}} & \shortstack{E\\{\scriptsize SIM / REAL}} & \shortstack{F\\{\scriptsize SIM / REAL}}\\\midrule
 & TSR $\uparrow$ & \towercompletepair{80.0}{100.0} & \towercompletepair{70.0}{80.0} & \towercompletepair{100.0}{100.0} & \towercompletepair{0.0}{10.0} & \towercompletepair{0.0}{10.0} & \towercompletepair{0.0}{0.0}\\
 & GSR $\uparrow$ & \towercompletepair{95.0}{100.0} & \towercompletepair{87.5}{90.0} & \towercompletepair{100.0}{100.0} & \towercompletepair{100.0}{100.0} & \towercompletepair{20.0}{50.0} & \towercompletepair{36.0}{44.0}\\
$\pi_{0.5}$ & PSR $\uparrow$ & \towercompletepair{90.0}{100.0} & \towercompletepair{85.0}{90.0} & \towercompletepair{100.0}{100.0} & \towercompletepair{0.0}{30.0} & \towercompletepair{83.3}{80.0} & \towercompletepair{0.0}{0.0}\\
 & LHPR $\uparrow$ & \towercompletepair{92.5}{100.0} & \towercompletepair{86.2}{90.0} & \towercompletepair{100.0}{100.0} & \towercompletepair{50.0}{65.0} & \towercompletepair{51.7}{65.0} & \towercompletepair{22.5}{27.5}\\
 & ODR $\downarrow$ & \towercompletepair{0.05}{0.00} & \towercompletepair{0.07}{0.05} & \towercompletepair{0.50}{0.50} & \towercompletepair{0.00}{1.05} & \towercompletepair{0.61}{0.21} & \towercompletepair{1.50}{1.34}\\
\addlinespace[4pt]
 & TSR $\uparrow$ & \towercompletepair{40.0}{20.0} & \towercompletepair{90.0}{70.0} & \towercompletepair{100.0}{90.0} & \towercompletepair{50.0}{0.0} & \towercompletepair{60.0}{10.0} & \towercompletepair{60.0}{100.0}\\
 & GSR $\uparrow$ & \towercompletepair{95.0}{95.0} & \towercompletepair{100.0}{87.5} & \towercompletepair{100.0}{100.0} & \towercompletepair{100.0}{100.0} & \towercompletepair{86.7}{56.7} & \towercompletepair{100.0}{100.0}\\
StarVLA-$\alpha$ & PSR $\uparrow$ & \towercompletepair{70.0}{60.0} & \towercompletepair{97.5}{87.5} & \towercompletepair{100.0}{90.0} & \towercompletepair{70.0}{0.0} & \towercompletepair{86.7}{90.0} & \towercompletepair{100.0}{100.0}\\
 & LHPR $\uparrow$ & \towercompletepair{82.5}{77.5} & \towercompletepair{98.8}{87.5} & \towercompletepair{100.0}{95.0} & \towercompletepair{85.0}{50.0} & \towercompletepair{86.7}{73.3} & \towercompletepair{100.0}{100.0}\\
 & ODR $\downarrow$ & \towercompletepair{0.00}{0.03} & \towercompletepair{0.00}{0.11} & \towercompletepair{0.30}{0.50} & \towercompletepair{1.36}{0.00} & \towercompletepair{0.11}{0.15} & \towercompletepair{0.00}{0.00}\\
\addlinespace[4pt]
 & TSR $\uparrow$ & \towercompletepair{100.0}{0.0} & \towercompletepair{100.0}{100.0} & \towercompletepair{10.0}{60.0} & \towercompletepair{40.0}{20.0} & \towercompletepair{0.0}{90.0} & \towercompletepair{20.0}{80.0}\\
 & GSR $\uparrow$ & \towercompletepair{100.0}{100.0} & \towercompletepair{100.0}{100.0} & \towercompletepair{100.0}{100.0} & \towercompletepair{100.0}{100.0} & \towercompletepair{26.7}{96.7} & \towercompletepair{90.0}{100.0}\\
OpenWAM & PSR $\uparrow$ & \towercompletepair{100.0}{50.0} & \towercompletepair{100.0}{100.0} & \towercompletepair{10.0}{80.0} & \towercompletepair{40.0}{40.0} & \towercompletepair{96.7}{100.0} & \towercompletepair{80.0}{100.0}\\
 & LHPR $\uparrow$ & \towercompletepair{100.0}{75.0} & \towercompletepair{100.0}{100.0} & \towercompletepair{55.0}{90.0} & \towercompletepair{70.0}{70.0} & \towercompletepair{61.7}{98.3} & \towercompletepair{86.2}{100.0}\\
 & ODR $\downarrow$ & \towercompletepair{0.00}{0.00} & \towercompletepair{0.00}{0.04} & \towercompletepair{2.50}{0.18} & \towercompletepair{1.40}{1.05} & \towercompletepair{0.09}{0.05} & \towercompletepair{0.34}{0.21}\\
\addlinespace[4pt]
 & TSR $\uparrow$ & \towercompletepair{100.0}{100.0} & \towercompletepair{100.0}{100.0} & \towercompletepair{0.0}{100.0} & \towercompletepair{0.0}{0.0} & \towercompletepair{0.0}{60.0} & \towercompletepair{20.0}{70.0}\\
 & GSR $\uparrow$ & \towercompletepair{100.0}{100.0} & \towercompletepair{100.0}{100.0} & \towercompletepair{90.0}{100.0} & \towercompletepair{40.0}{100.0} & \towercompletepair{36.7}{93.3} & \towercompletepair{86.0}{96.0}\\
Fast-WAM & PSR $\uparrow$ & \towercompletepair{100.0}{100.0} & \towercompletepair{100.0}{100.0} & \towercompletepair{0.0}{100.0} & \towercompletepair{0.0}{0.0} & \towercompletepair{46.7}{93.3} & \towercompletepair{83.3}{90.0}\\
 & LHPR $\uparrow$ & \towercompletepair{100.0}{100.0} & \towercompletepair{100.0}{100.0} & \towercompletepair{45.0}{100.0} & \towercompletepair{20.0}{50.0} & \towercompletepair{41.7}{93.3} & \towercompletepair{85.0}{93.8}\\
 & ODR $\downarrow$ & \towercompletepair{0.00}{0.00} & \towercompletepair{0.00}{0.00} & \towercompletepair{1.79}{0.50} & \towercompletepair{0.71}{1.00} & \towercompletepair{0.86}{0.12} & \towercompletepair{0.09}{0.09}\\
\addlinespace[4pt]
\bottomrule\end{tabularx}\par\endgroup
\vspace{4pt}\parbox{\linewidth}{\footnotesize TSR: task success rate; GSR: planned G-operation success rate; PSR: planned P-operation success rate; LHPR: successful operations divided by planned operations; ODR: cumulative disturbance divided by counted steps. Each configuration uses 10 episodes per domain. Ratios are computed after pooling their numerators and denominators within each configuration. Counted steps follow $E_i=C_i+1-s_i$. Planned G/P counts and operation definitions follow Appendix~\ref{sec:task-details}.}
\end{table}

\clearpage
\begin{table}[H]\centering
\caption{Complete policy performance: Three-layer configurations. Each task column pairs SIM (top) and REAL (bottom). TSR, GSR, PSR, and LHPR are percentages ($\uparrow$); ODR is disturbed block-occurrences per counted step ($\downarrow$).}
\label{tab:complete-metrics-3l}
\begingroup\fontsize{9}{10.5}\selectfont\renewcommand{\arraystretch}{1.02}\setlength{\tabcolsep}{1.5pt}
\begin{tabularx}{\linewidth}{@{}p{52pt} p{32pt} *{6}{>{\centering\arraybackslash}X}@{}}\toprule
Policy & Metric & \shortstack{A\\{\scriptsize SIM / REAL}} & \shortstack{B\\{\scriptsize SIM / REAL}} & \shortstack{C\\{\scriptsize SIM / REAL}} & \shortstack{D\\{\scriptsize SIM / REAL}} & \shortstack{E\\{\scriptsize SIM / REAL}} & \shortstack{F\\{\scriptsize SIM / REAL}}\\\midrule
 & TSR $\uparrow$ & \towercompletepair{70.0}{80.0} & \towercompletepair{0.0}{10.0} & \towercompletepair{0.0}{40.0} & \towercompletepair{0.0}{0.0} & \towercompletepair{0.0}{0.0} & \towercompletepair{0.0}{0.0}\\
 & GSR $\uparrow$ & \towercompletepair{96.7}{100.0} & \towercompletepair{21.7}{38.3} & \towercompletepair{70.0}{90.0} & \towercompletepair{50.0}{95.0} & \towercompletepair{25.0}{58.3} & \towercompletepair{16.0}{21.0}\\
$\pi_{0.5}$ & PSR $\uparrow$ & \towercompletepair{86.7}{93.3} & \towercompletepair{18.3}{30.0} & \towercompletepair{50.0}{65.0} & \towercompletepair{0.0}{5.0} & \towercompletepair{10.0}{20.0} & \towercompletepair{5.0}{5.0}\\
 & LHPR $\uparrow$ & \towercompletepair{91.7}{96.7} & \towercompletepair{20.0}{34.2} & \towercompletepair{60.0}{77.5} & \towercompletepair{25.0}{50.0} & \towercompletepair{20.0}{45.6} & \towercompletepair{11.9}{15.0}\\
 & ODR $\downarrow$ & \towercompletepair{0.19}{0.02} & \towercompletepair{1.06}{0.12} & \towercompletepair{1.82}{0.68} & \towercompletepair{3.50}{2.00} & \towercompletepair{1.96}{1.00} & \towercompletepair{1.45}{1.29}\\
\addlinespace[4pt]
 & TSR $\uparrow$ & \towercompletepair{100.0}{90.0} & \towercompletepair{10.0}{70.0} & \towercompletepair{20.0}{30.0} & \towercompletepair{0.0}{0.0} & \towercompletepair{10.0}{0.0} & \towercompletepair{0.0}{10.0}\\
 & GSR $\uparrow$ & \towercompletepair{100.0}{100.0} & \towercompletepair{66.7}{90.0} & \towercompletepair{100.0}{100.0} & \towercompletepair{100.0}{90.0} & \towercompletepair{58.3}{36.7} & \towercompletepair{54.0}{57.0}\\
StarVLA-$\alpha$ & PSR $\uparrow$ & \towercompletepair{100.0}{96.7} & \towercompletepair{63.3}{85.0} & \towercompletepair{55.0}{65.0} & \towercompletepair{45.0}{10.0} & \towercompletepair{56.7}{3.3} & \towercompletepair{40.0}{41.7}\\
 & LHPR $\uparrow$ & \towercompletepair{100.0}{98.3} & \towercompletepair{65.0}{87.5} & \towercompletepair{77.5}{82.5} & \towercompletepair{72.5}{50.0} & \towercompletepair{57.8}{25.6} & \towercompletepair{48.8}{51.2}\\
 & ODR $\downarrow$ & \towercompletepair{0.00}{0.07} & \towercompletepair{0.09}{0.10} & \towercompletepair{1.97}{0.55} & \towercompletepair{0.74}{2.30} & \towercompletepair{0.51}{2.52} & \towercompletepair{0.70}{0.67}\\
\addlinespace[4pt]
 & TSR $\uparrow$ & \towercompletepair{70.0}{90.0} & \towercompletepair{100.0}{30.0} & \towercompletepair{70.0}{90.0} & \towercompletepair{10.0}{0.0} & \towercompletepair{0.0}{50.0} & \towercompletepair{20.0}{30.0}\\
 & GSR $\uparrow$ & \towercompletepair{93.3}{93.3} & \towercompletepair{100.0}{83.3} & \towercompletepair{100.0}{100.0} & \towercompletepair{95.0}{80.0} & \towercompletepair{48.3}{90.0} & \towercompletepair{74.0}{73.0}\\
OpenWAM & PSR $\uparrow$ & \towercompletepair{80.0}{90.0} & \towercompletepair{100.0}{81.7} & \towercompletepair{90.0}{100.0} & \towercompletepair{50.0}{30.0} & \towercompletepair{0.0}{96.7} & \towercompletepair{66.7}{63.3}\\
 & LHPR $\uparrow$ & \towercompletepair{86.7}{91.7} & \towercompletepair{100.0}{82.5} & \towercompletepair{95.0}{100.0} & \towercompletepair{72.5}{55.0} & \towercompletepair{32.2}{92.2} & \towercompletepair{71.2}{69.4}\\
 & ODR $\downarrow$ & \towercompletepair{0.13}{0.11} & \towercompletepair{0.00}{0.08} & \towercompletepair{1.00}{0.24} & \towercompletepair{1.11}{2.81} & \towercompletepair{0.62}{0.11} & \towercompletepair{0.39}{0.39}\\
\addlinespace[4pt]
 & TSR $\uparrow$ & \towercompletepair{40.0}{100.0} & \towercompletepair{0.0}{90.0} & \towercompletepair{0.0}{30.0} & \towercompletepair{0.0}{0.0} & \towercompletepair{0.0}{0.0} & \towercompletepair{20.0}{30.0}\\
 & GSR $\uparrow$ & \towercompletepair{83.3}{100.0} & \towercompletepair{63.3}{95.0} & \towercompletepair{50.0}{90.0} & \towercompletepair{55.0}{100.0} & \towercompletepair{23.3}{21.7} & \towercompletepair{63.0}{62.0}\\
Fast-WAM & PSR $\uparrow$ & \towercompletepair{63.3}{100.0} & \towercompletepair{53.3}{95.0} & \towercompletepair{50.0}{85.0} & \towercompletepair{5.0}{55.0} & \towercompletepair{0.0}{0.0} & \towercompletepair{55.0}{53.3}\\
 & LHPR $\uparrow$ & \towercompletepair{73.3}{100.0} & \towercompletepair{58.3}{95.0} & \towercompletepair{50.0}{87.5} & \towercompletepair{30.0}{77.5} & \towercompletepair{15.6}{14.4} & \towercompletepair{60.0}{58.8}\\
 & ODR $\downarrow$ & \towercompletepair{0.14}{0.02} & \towercompletepair{0.21}{0.03} & \towercompletepair{0.67}{0.57} & \towercompletepair{2.73}{1.29} & \towercompletepair{0.04}{5.00} & \towercompletepair{0.98}{0.94}\\
\addlinespace[4pt]
\bottomrule\end{tabularx}\par\endgroup
\vspace{4pt}\parbox{\linewidth}{\footnotesize TSR: task success rate; GSR: planned G-operation success rate; PSR: planned P-operation success rate; LHPR: successful operations divided by planned operations; ODR: cumulative disturbance divided by counted steps. Each configuration uses 10 episodes per domain. Ratios are computed after pooling their numerators and denominators within each configuration. Counted steps follow $E_i=C_i+1-s_i$. Planned G/P counts and operation definitions follow Appendix~\ref{sec:task-details}.}
\end{table}

\clearpage
\begin{table}[H]\centering
\caption{Episode-level means and standard deviations: Two-layer configurations. Each cell reports mean $\pm$ sample standard deviation, with SIM above REAL ($n=10$ per domain and configuration).}
\label{tab:episode-stats-2l}
\begingroup\fontsize{9}{10.5}\selectfont\renewcommand{\arraystretch}{1.02}\setlength{\tabcolsep}{1.5pt}
\begin{tabularx}{\linewidth}{@{}p{52pt} p{22pt} *{6}{>{\centering\arraybackslash}X}@{}}\toprule
Policy & Field & \shortstack{A\\{\scriptsize SIM / REAL}} & \shortstack{B\\{\scriptsize SIM / REAL}} & \shortstack{C\\{\scriptsize SIM / REAL}} & \shortstack{D\\{\scriptsize SIM / REAL}} & \shortstack{E\\{\scriptsize SIM / REAL}} & \shortstack{F\\{\scriptsize SIM / REAL}}\\\midrule
 & $s$ & \towerepisodestatpair{0.80}{0.42}{1.00}{0.00} & \towerepisodestatpair{0.70}{0.48}{0.80}{0.42} & \towerepisodestatpair{1.00}{0.00}{1.00}{0.00} & \towerepisodestatpair{0.00}{0.00}{0.10}{0.32} & \towerepisodestatpair{0.00}{0.00}{0.10}{0.32} & \towerepisodestatpair{0.00}{0.00}{0.00}{0.00}\\
 & $g$ & \towerepisodestatpair{1.90}{0.32}{2.00}{0.00} & \towerepisodestatpair{3.50}{0.97}{3.60}{0.97} & \towerepisodestatpair{1.00}{0.00}{1.00}{0.00} & \towerepisodestatpair{1.00}{0.00}{1.00}{0.00} & \towerepisodestatpair{0.60}{0.70}{1.50}{1.27} & \towerepisodestatpair{1.80}{0.79}{2.20}{0.63}\\
$\pi_{0.5}$ & $p$ & \towerepisodestatpair{1.80}{0.42}{2.00}{0.00} & \towerepisodestatpair{3.40}{1.07}{3.60}{0.97} & \towerepisodestatpair{1.00}{0.00}{1.00}{0.00} & \towerepisodestatpair{0.00}{0.00}{0.30}{0.48} & \towerepisodestatpair{2.50}{0.53}{2.40}{0.70} & \towerepisodestatpair{0.00}{0.00}{0.00}{0.00}\\
 & $C$ & \towerepisodestatpair{3.70}{0.67}{4.00}{0.00} & \towerepisodestatpair{6.90}{2.02}{7.20}{1.93} & \towerepisodestatpair{2.00}{0.00}{2.00}{0.00} & \towerepisodestatpair{1.00}{0.00}{1.30}{0.48} & \towerepisodestatpair{3.10}{0.99}{3.90}{1.29} & \towerepisodestatpair{1.80}{0.79}{2.20}{0.63}\\
 & $D$ & \towerepisodestatpair{0.20}{0.42}{0.00}{0.00} & \towerepisodestatpair{0.50}{0.71}{0.40}{0.52} & \towerepisodestatpair{1.00}{0.00}{1.00}{0.00} & \towerepisodestatpair{0.00}{0.00}{2.30}{1.64} & \towerepisodestatpair{2.50}{1.58}{1.00}{0.82} & \towerepisodestatpair{4.20}{1.14}{4.30}{1.49}\\
\addlinespace[4pt]
 & $s$ & \towerepisodestatpair{0.40}{0.52}{0.20}{0.42} & \towerepisodestatpair{0.90}{0.32}{0.70}{0.48} & \towerepisodestatpair{1.00}{0.00}{0.90}{0.32} & \towerepisodestatpair{0.50}{0.53}{0.00}{0.00} & \towerepisodestatpair{0.60}{0.52}{0.10}{0.32} & \towerepisodestatpair{0.60}{0.52}{1.00}{0.00}\\
 & $g$ & \towerepisodestatpair{1.90}{0.32}{1.90}{0.32} & \towerepisodestatpair{4.00}{0.00}{3.50}{0.85} & \towerepisodestatpair{1.00}{0.00}{1.00}{0.00} & \towerepisodestatpair{1.00}{0.00}{1.00}{0.00} & \towerepisodestatpair{2.60}{0.70}{1.70}{0.95} & \towerepisodestatpair{5.00}{0.00}{5.00}{0.00}\\
StarVLA-$\alpha$ & $p$ & \towerepisodestatpair{1.40}{0.52}{1.20}{0.42} & \towerepisodestatpair{3.90}{0.32}{3.50}{0.85} & \towerepisodestatpair{1.00}{0.00}{0.90}{0.32} & \towerepisodestatpair{0.70}{0.48}{0.00}{0.00} & \towerepisodestatpair{2.60}{0.70}{2.70}{0.48} & \towerepisodestatpair{3.00}{0.00}{3.00}{0.00}\\
 & $C$ & \towerepisodestatpair{3.30}{0.67}{3.10}{0.57} & \towerepisodestatpair{7.90}{0.32}{7.00}{1.70} & \towerepisodestatpair{2.00}{0.00}{1.90}{0.32} & \towerepisodestatpair{1.70}{0.48}{1.00}{0.00} & \towerepisodestatpair{5.20}{1.32}{4.40}{0.84} & \towerepisodestatpair{8.00}{0.00}{8.00}{0.00}\\
 & $D$ & \towerepisodestatpair{0.00}{0.00}{0.10}{0.32} & \towerepisodestatpair{0.00}{0.00}{0.80}{0.63} & \towerepisodestatpair{0.60}{0.84}{1.00}{0.00} & \towerepisodestatpair{3.00}{2.58}{0.00}{0.00} & \towerepisodestatpair{0.60}{0.84}{0.80}{0.79} & \towerepisodestatpair{0.00}{0.00}{0.00}{0.00}\\
\addlinespace[4pt]
 & $s$ & \towerepisodestatpair{1.00}{0.00}{0.00}{0.00} & \towerepisodestatpair{1.00}{0.00}{1.00}{0.00} & \towerepisodestatpair{0.10}{0.32}{0.60}{0.52} & \towerepisodestatpair{0.40}{0.52}{0.20}{0.42} & \towerepisodestatpair{0.00}{0.00}{0.90}{0.32} & \towerepisodestatpair{0.20}{0.42}{0.80}{0.42}\\
 & $g$ & \towerepisodestatpair{2.00}{0.00}{2.00}{0.00} & \towerepisodestatpair{4.00}{0.00}{4.00}{0.00} & \towerepisodestatpair{1.00}{0.00}{1.00}{0.00} & \towerepisodestatpair{1.00}{0.00}{1.00}{0.00} & \towerepisodestatpair{0.80}{0.42}{2.90}{0.32} & \towerepisodestatpair{4.50}{0.53}{5.00}{0.00}\\
OpenWAM & $p$ & \towerepisodestatpair{2.00}{0.00}{1.00}{0.00} & \towerepisodestatpair{4.00}{0.00}{4.00}{0.00} & \towerepisodestatpair{0.10}{0.32}{0.80}{0.42} & \towerepisodestatpair{0.40}{0.52}{0.40}{0.52} & \towerepisodestatpair{2.90}{0.32}{3.00}{0.00} & \towerepisodestatpair{2.40}{0.52}{3.00}{0.00}\\
 & $C$ & \towerepisodestatpair{4.00}{0.00}{3.00}{0.00} & \towerepisodestatpair{8.00}{0.00}{8.00}{0.00} & \towerepisodestatpair{1.10}{0.32}{1.80}{0.42} & \towerepisodestatpair{1.40}{0.52}{1.40}{0.52} & \towerepisodestatpair{3.70}{0.67}{5.90}{0.32} & \towerepisodestatpair{6.90}{0.74}{8.00}{0.00}\\
 & $D$ & \towerepisodestatpair{0.00}{0.00}{0.00}{0.00} & \towerepisodestatpair{0.00}{0.00}{0.30}{0.95} & \towerepisodestatpair{5.00}{0.00}{0.40}{0.52} & \towerepisodestatpair{2.80}{2.30}{2.30}{2.06} & \towerepisodestatpair{0.40}{1.26}{0.30}{0.67} & \towerepisodestatpair{2.60}{2.37}{1.70}{2.21}\\
\addlinespace[4pt]
 & $s$ & \towerepisodestatpair{1.00}{0.00}{1.00}{0.00} & \towerepisodestatpair{1.00}{0.00}{1.00}{0.00} & \towerepisodestatpair{0.00}{0.00}{1.00}{0.00} & \towerepisodestatpair{0.00}{0.00}{0.00}{0.00} & \towerepisodestatpair{0.00}{0.00}{0.60}{0.52} & \towerepisodestatpair{0.20}{0.42}{0.70}{0.48}\\
 & $g$ & \towerepisodestatpair{2.00}{0.00}{2.00}{0.00} & \towerepisodestatpair{4.00}{0.00}{4.00}{0.00} & \towerepisodestatpair{0.90}{0.32}{1.00}{0.00} & \towerepisodestatpair{0.40}{0.52}{1.00}{0.00} & \towerepisodestatpair{1.10}{0.88}{2.80}{0.42} & \towerepisodestatpair{4.30}{0.67}{4.80}{0.63}\\
Fast-WAM & $p$ & \towerepisodestatpair{2.00}{0.00}{2.00}{0.00} & \towerepisodestatpair{4.00}{0.00}{4.00}{0.00} & \towerepisodestatpair{0.00}{0.00}{1.00}{0.00} & \towerepisodestatpair{0.00}{0.00}{0.00}{0.00} & \towerepisodestatpair{1.40}{0.52}{2.80}{0.42} & \towerepisodestatpair{2.50}{0.97}{2.70}{0.95}\\
 & $C$ & \towerepisodestatpair{4.00}{0.00}{4.00}{0.00} & \towerepisodestatpair{8.00}{0.00}{8.00}{0.00} & \towerepisodestatpair{0.90}{0.32}{2.00}{0.00} & \towerepisodestatpair{0.40}{0.52}{1.00}{0.00} & \towerepisodestatpair{2.50}{1.18}{5.60}{0.52} & \towerepisodestatpair{6.80}{1.55}{7.50}{1.58}\\
 & $D$ & \towerepisodestatpair{0.00}{0.00}{0.00}{0.00} & \towerepisodestatpair{0.00}{0.00}{0.00}{0.00} & \towerepisodestatpair{3.40}{1.07}{1.00}{0.00} & \towerepisodestatpair{1.00}{0.00}{2.00}{2.11} & \towerepisodestatpair{3.00}{1.49}{0.70}{0.67} & \towerepisodestatpair{0.70}{0.95}{0.70}{0.95}\\
\addlinespace[4pt]
\bottomrule\end{tabularx}\par\endgroup
\vspace{4pt}\parbox{\linewidth}{\footnotesize $s$: episode-level task success (1 for success, 0 for failure); \rev{$g$: successful G-group operations; $p$: successful P-group operations (task-specific definitions in Appendix~\ref{sec:appendix-collection-protocol});} $C=g+p$: total successful operation steps; $D$: cumulative number of disturbed non-target block-occurrences, counting repeated disturbance across operations. Each entry shows the mean $\pm$ sample standard deviation across 10 episodes; the standard deviation uses divisor $n-1=9$. Values are original binary labels or counts, not percentages; $D$ is a disturbance count, not ODR.}
\end{table}

\clearpage
\begin{table}[H]\centering
\caption{Episode-level means and standard deviations: Three-layer configurations. Each cell reports mean $\pm$ sample standard deviation, with SIM above REAL ($n=10$ per domain and configuration).}
\label{tab:episode-stats-3l}
\begingroup\fontsize{9}{10.5}\selectfont\renewcommand{\arraystretch}{1.02}\setlength{\tabcolsep}{1.5pt}
\begin{tabularx}{\linewidth}{@{}p{52pt} p{22pt} *{6}{>{\centering\arraybackslash}X}@{}}\toprule
Policy & Field & \shortstack{A\\{\scriptsize SIM / REAL}} & \shortstack{B\\{\scriptsize SIM / REAL}} & \shortstack{C\\{\scriptsize SIM / REAL}} & \shortstack{D\\{\scriptsize SIM / REAL}} & \shortstack{E\\{\scriptsize SIM / REAL}} & \shortstack{F\\{\scriptsize SIM / REAL}}\\\midrule
 & $s$ & \towerepisodestatpair{0.70}{0.48}{0.80}{0.42} & \towerepisodestatpair{0.00}{0.00}{0.10}{0.32} & \towerepisodestatpair{0.00}{0.00}{0.40}{0.52} & \towerepisodestatpair{0.00}{0.00}{0.00}{0.00} & \towerepisodestatpair{0.00}{0.00}{0.00}{0.00} & \towerepisodestatpair{0.00}{0.00}{0.00}{0.00}\\
 & $g$ & \towerepisodestatpair{2.90}{0.32}{3.00}{0.00} & \towerepisodestatpair{1.30}{0.67}{2.30}{2.21} & \towerepisodestatpair{1.40}{0.52}{1.80}{0.42} & \towerepisodestatpair{1.00}{0.00}{1.90}{0.32} & \towerepisodestatpair{1.50}{0.85}{3.50}{0.85} & \towerepisodestatpair{1.60}{1.17}{2.10}{2.23}\\
$\pi_{0.5}$ & $p$ & \towerepisodestatpair{2.60}{0.70}{2.80}{0.42} & \towerepisodestatpair{1.10}{0.32}{1.80}{1.81} & \towerepisodestatpair{1.00}{0.00}{1.30}{0.67} & \towerepisodestatpair{0.00}{0.00}{0.10}{0.32} & \towerepisodestatpair{0.30}{0.95}{0.60}{0.84} & \towerepisodestatpair{0.30}{0.95}{0.30}{0.95}\\
 & $C$ & \towerepisodestatpair{5.50}{0.97}{5.80}{0.42} & \towerepisodestatpair{2.40}{0.97}{4.10}{3.73} & \towerepisodestatpair{2.40}{0.52}{3.10}{0.99} & \towerepisodestatpair{1.00}{0.00}{2.00}{0.47} & \towerepisodestatpair{1.80}{1.14}{4.10}{1.60} & \towerepisodestatpair{1.90}{1.97}{2.40}{3.13}\\
 & $D$ & \towerepisodestatpair{1.10}{0.74}{0.10}{0.32} & \towerepisodestatpair{3.60}{2.76}{0.60}{0.97} & \towerepisodestatpair{6.20}{3.46}{2.50}{2.27} & \towerepisodestatpair{7.00}{0.00}{6.00}{3.02} & \towerepisodestatpair{5.50}{2.64}{5.10}{1.73} & \towerepisodestatpair{4.20}{5.27}{4.40}{5.78}\\
\addlinespace[4pt]
 & $s$ & \towerepisodestatpair{1.00}{0.00}{0.90}{0.32} & \towerepisodestatpair{0.10}{0.32}{0.70}{0.48} & \towerepisodestatpair{0.20}{0.42}{0.30}{0.48} & \towerepisodestatpair{0.00}{0.00}{0.00}{0.00} & \towerepisodestatpair{0.10}{0.32}{0.00}{0.00} & \towerepisodestatpair{0.00}{0.00}{0.10}{0.32}\\
 & $g$ & \towerepisodestatpair{3.00}{0.00}{3.00}{0.00} & \towerepisodestatpair{4.00}{1.41}{5.40}{1.26} & \towerepisodestatpair{2.00}{0.00}{2.00}{0.00} & \towerepisodestatpair{2.00}{0.00}{1.80}{0.42} & \towerepisodestatpair{3.50}{1.18}{2.20}{1.69} & \towerepisodestatpair{5.40}{3.20}{5.70}{3.13}\\
StarVLA-$\alpha$ & $p$ & \towerepisodestatpair{3.00}{0.00}{2.90}{0.32} & \towerepisodestatpair{3.80}{1.40}{5.10}{1.45} & \towerepisodestatpair{1.10}{0.57}{1.30}{0.48} & \towerepisodestatpair{0.90}{0.32}{0.20}{0.42} & \towerepisodestatpair{1.70}{0.82}{0.10}{0.32} & \towerepisodestatpair{2.40}{1.96}{2.50}{1.90}\\
 & $C$ & \towerepisodestatpair{6.00}{0.00}{5.90}{0.32} & \towerepisodestatpair{7.80}{2.78}{10.50}{2.55} & \towerepisodestatpair{3.10}{0.57}{3.30}{0.48} & \towerepisodestatpair{2.90}{0.32}{2.00}{0.67} & \towerepisodestatpair{5.20}{1.75}{2.30}{1.83} & \towerepisodestatpair{7.80}{5.05}{8.20}{4.96}\\
 & $D$ & \towerepisodestatpair{0.00}{0.00}{0.40}{0.52} & \towerepisodestatpair{0.80}{1.23}{1.10}{1.37} & \towerepisodestatpair{7.70}{2.71}{2.20}{1.48} & \towerepisodestatpair{2.90}{3.90}{6.90}{0.74} & \towerepisodestatpair{3.10}{2.47}{8.30}{4.06} & \towerepisodestatpair{6.20}{2.53}{6.10}{2.33}\\
\addlinespace[4pt]
 & $s$ & \towerepisodestatpair{0.70}{0.48}{0.90}{0.32} & \towerepisodestatpair{1.00}{0.00}{0.30}{0.48} & \towerepisodestatpair{0.70}{0.48}{0.90}{0.32} & \towerepisodestatpair{0.10}{0.32}{0.00}{0.00} & \towerepisodestatpair{0.00}{0.00}{0.50}{0.53} & \towerepisodestatpair{0.20}{0.42}{0.30}{0.48}\\
 & $g$ & \towerepisodestatpair{2.80}{0.63}{2.80}{0.63} & \towerepisodestatpair{6.00}{0.00}{5.00}{1.05} & \towerepisodestatpair{2.00}{0.00}{2.00}{0.00} & \towerepisodestatpair{1.90}{0.32}{1.60}{0.52} & \towerepisodestatpair{2.90}{0.32}{5.40}{0.70} & \towerepisodestatpair{7.40}{2.01}{7.30}{2.06}\\
OpenWAM & $p$ & \towerepisodestatpair{2.40}{0.97}{2.70}{0.95} & \towerepisodestatpair{6.00}{0.00}{4.90}{0.99} & \towerepisodestatpair{1.80}{0.42}{2.00}{0.00} & \towerepisodestatpair{1.00}{0.47}{0.60}{0.84} & \towerepisodestatpair{0.00}{0.00}{2.90}{0.32} & \towerepisodestatpair{4.00}{1.63}{3.80}{1.69}\\
 & $C$ & \towerepisodestatpair{5.20}{1.40}{5.50}{1.58} & \towerepisodestatpair{12.00}{0.00}{9.90}{2.02} & \towerepisodestatpair{3.80}{0.42}{4.00}{0.00} & \towerepisodestatpair{2.90}{0.74}{2.20}{1.23} & \towerepisodestatpair{2.90}{0.32}{8.30}{0.82} & \towerepisodestatpair{11.40}{3.53}{11.10}{3.73}\\
 & $D$ & \towerepisodestatpair{0.70}{0.95}{0.60}{0.70} & \towerepisodestatpair{0.00}{0.00}{0.90}{1.60} & \towerepisodestatpair{4.10}{0.88}{1.00}{0.00} & \towerepisodestatpair{4.20}{3.01}{9.00}{3.02} & \towerepisodestatpair{2.40}{1.96}{1.00}{0.94} & \towerepisodestatpair{4.80}{1.62}{4.60}{2.37}\\
\addlinespace[4pt]
 & $s$ & \towerepisodestatpair{0.40}{0.52}{1.00}{0.00} & \towerepisodestatpair{0.00}{0.00}{0.90}{0.32} & \towerepisodestatpair{0.00}{0.00}{0.30}{0.48} & \towerepisodestatpair{0.00}{0.00}{0.00}{0.00} & \towerepisodestatpair{0.00}{0.00}{0.00}{0.00} & \towerepisodestatpair{0.20}{0.42}{0.30}{0.48}\\
 & $g$ & \towerepisodestatpair{2.50}{0.53}{3.00}{0.00} & \towerepisodestatpair{3.80}{0.79}{5.70}{0.95} & \towerepisodestatpair{1.00}{0.00}{1.80}{0.42} & \towerepisodestatpair{1.10}{0.32}{2.00}{0.00} & \towerepisodestatpair{1.40}{0.52}{1.30}{1.95} & \towerepisodestatpair{6.30}{2.67}{6.20}{2.90}\\
Fast-WAM & $p$ & \towerepisodestatpair{1.90}{0.99}{3.00}{0.00} & \towerepisodestatpair{3.20}{0.79}{5.70}{0.95} & \towerepisodestatpair{1.00}{0.00}{1.70}{0.48} & \towerepisodestatpair{0.10}{0.32}{1.10}{0.32} & \towerepisodestatpair{0.00}{0.00}{0.00}{0.00} & \towerepisodestatpair{3.30}{1.95}{3.20}{2.10}\\
 & $C$ & \towerepisodestatpair{4.40}{1.51}{6.00}{0.00} & \towerepisodestatpair{7.00}{1.49}{11.40}{1.90} & \towerepisodestatpair{2.00}{0.00}{3.50}{0.85} & \towerepisodestatpair{1.20}{0.63}{3.10}{0.32} & \towerepisodestatpair{1.40}{0.52}{1.30}{1.95} & \towerepisodestatpair{9.60}{4.50}{9.40}{4.97}\\
 & $D$ & \towerepisodestatpair{0.70}{0.82}{0.10}{0.32} & \towerepisodestatpair{1.70}{1.06}{0.30}{0.95} & \towerepisodestatpair{2.00}{1.76}{2.40}{1.71} & \towerepisodestatpair{6.00}{0.94}{5.30}{1.64} & \towerepisodestatpair{0.10}{0.32}{11.50}{4.62} & \towerepisodestatpair{10.20}{4.29}{9.50}{4.60}\\
\addlinespace[4pt]
\bottomrule\end{tabularx}\par\endgroup
\vspace{4pt}\parbox{\linewidth}{\footnotesize $s$: episode-level task success (1 for success, 0 for failure); \rev{$g$: successful G-group operations; $p$: successful P-group operations (task-specific definitions in Appendix~\ref{sec:appendix-collection-protocol});} $C=g+p$: total successful operation steps; $D$: cumulative number of disturbed non-target block-occurrences, counting repeated disturbance across operations. Each entry shows the mean $\pm$ sample standard deviation across 10 episodes; the standard deviation uses divisor $n-1=9$. Values are original binary labels or counts, not percentages; $D$ is a disturbance count, not ODR.}
\end{table}

\endgroup

\section{Failure Analysis}
\label{sec:appendix-additional-analysis}

\subsection{Screening and Failure Definitions}

\label{sec:failure-taxonomy}

\paragraph{Evidence and assignment unit.}
The failure analysis assigns one provisional primary visible mode to each
screened episode using sampled-frame overviews and selected temporal windows.
Task-failure episodes enter mode screening; successful episodes retain their
success status. Assignment follows the visible interaction stage and the
existing screening note, with task-specific mappings listed in
Table~\ref{tab:failure-mapping}. This mode-screening procedure is distinct from
the double-annotation and adjudication protocol for the episode~scores.\looseness=-1

\begin{table}[H]
\caption{Operational mapping of the six provisional modes displayed in
Figure~\ref{fig:cross-domain-failure-analysis}. ``Explicit'' denotes an action stage identified in the screening note;
``task-inferred'' denotes a stage assigned using the task-specific mapping.}
\label{tab:failure-mapping}
\centering\small
\begin{tabular}{@{}>{\raggedright\arraybackslash}p{0.23\linewidth}>{\raggedright\arraybackslash}p{0.36\linewidth}>{\raggedright\arraybackslash}p{0.34\linewidth}@{}}
\toprule
Displayed mode & Visible criterion & Stage evidence and permitted inference \\
\midrule
Insertion failure & The target remains misaligned, protruding, or outside its required slot. & An insertion/slot/push-in note is explicit; a generic placement-or-insertion note is mapped to insertion only for Task D. \\
Push-induced instability & Non-target blocks move or the structure tilts or separates during direct pushing. & A direct-push note is explicit; a generic contact-instability note is mapped to direct pushing only for Task E. \\
Placement/release failure & A transferred target does not remain at the required destination pose. & Placement/release notes are explicit; generic placement-or-insertion notes outside Task D receive a task-inferred placement/release stage. \\
Extraction-induced disturbance & Neighboring blocks move during target extraction. & Requires an extraction-stage note attached to a structural-disturbance label; an extraction shortfall alone is insufficient. \\
Block-grasp failure & The attempt fails to establish stable possession of the block. & Requires a block-grasp-stage note; tool grasp and unresolved grasp-versus-holding labels remain separate. \\
Tool-push instability & The structure shifts or destabilizes during tool contact or pushing. & Requires a tool-push/contact note attached to a structural-disturbance label; the task name alone is insufficient. \\
\bottomrule
\end{tabular}

\end{table}

\subsection{Selection and Quantitative Results}
\paragraph{Selection and denominators.}
The six displayed categories are the most frequent mapped action-stage--mode
combinations after excluding unknown types, unlocalized stages, and unresolved
compound stages. Selection uses pooled REAL and SIM counts, not the size of
the cross-domain gap. The two largest categories are tied. The selected
categories contain 204 records (94 REAL and 110 SIM; Table~\ref{tab:failure-mode-counts}), comprising 103
stage-explicit and 101 task-inferred assignments. Remaining records include
scored successes, unresolved labels, and other mapped categories; they are not
reassigned to the displayed modes and remain in the denominator. Each plotted
percentage is the category count divided by all 480 episodes in its domain,
including successful episodes. The six categories form a subset of the
cohort, so their percentages need not sum to 100\%.

\paragraph{Synchronization with final scores.}
Screening labels are joined to the final evaluation records by policy,
domain, and episode source path. The failure-only filter excludes nine
previously screened SIM records whose final task-success labels are positive,
including one extraction-disturbance case. Thirteen retained screened records
have updated score fields, seven within the displayed categories. Their
existing stage labels are carried forward in this score-filter update;
new failure modes are not inferred from G/P counts. Frequencies use the
retained provisional mode labels and all 480 records per domain as the
denominator.

\paragraph{Label conventions.}
Composite or unlocalized stage notes retain their existing labels. Each
episode contributes at most one screened primary mode; co-occurring phenomena
remain in the source notes. Representative frames illustrate these labels,
while category frequencies are computed from episode records. Matched-task
examples compare visible outcomes across domains and identify the policy
used in each~case.\looseness=-1

\clearpage
\subsection{Representative Cases}

Figure~\ref{fig:cross-domain-failure-analysis} pairs REAL and SIM frames from
matching tasks at comparable interaction stages. Frames are rotated, cropped,
and uniformly scaled for presentation; they are not additional observations.
Extraction and grasping examples include different policies across domains;
the panels compare task-matched visible~outcomes.\looseness=-1

\paragraph{Structural evolution across operations.}
The examples connect operation outcomes to the changing block arrangement.
Pushing and extraction can alter neighbouring contacts and support; release
transfers support from the gripper to the tower. Subsequent insertion or
placement must accommodate the resulting geometry. This interpretation links
the visible cases to the long-horizon discussion in
Section~\ref{sec:cross-domain-failure-analysis}; the mode counts summarize the \mbox{corresponding visible outcomes.}

\begin{figure}[!htbp]
\centering
\includegraphics[width=\linewidth]{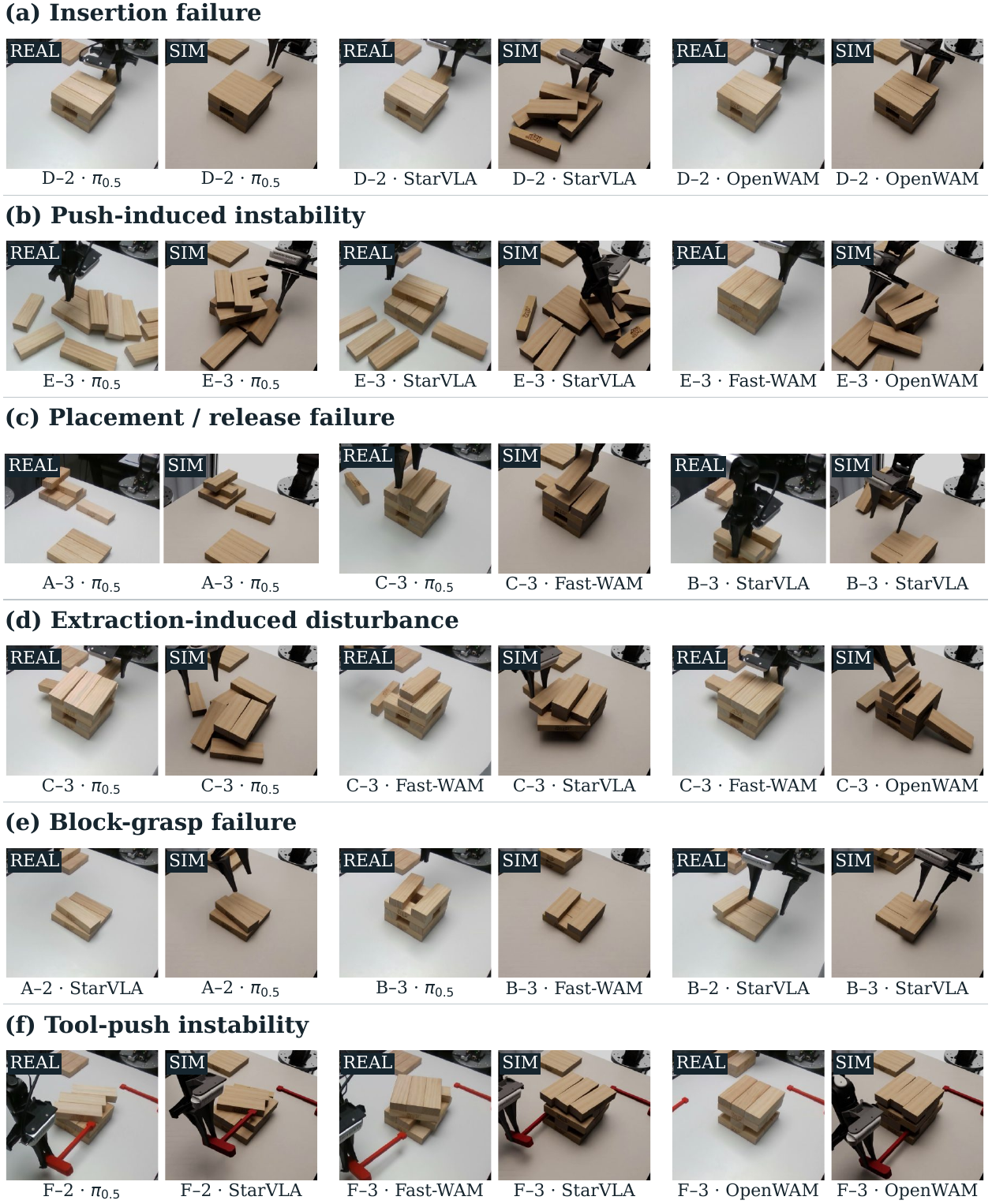}
\caption{\textbf{Additional REAL/SIM failure examples.} Each row represents
one provisional mode and contains three pairs (REAL left, SIM right).
Labels identify task, layers, and policy; some pairs use different policies,
and the third grasp pair uses different layer counts. These are qualitative
examples from the evaluation cohort, \mbox{not additional counted trials.}}
\label{fig:failure-gallery}
\end{figure}

Figure~\ref{fig:failure-gallery} expands the examples to three REAL/SIM
pairs per mode. Each image identifies its task, layer count, and policy.
All pairs share a task family; the third grasp pair compares two- and
three-layer settings. Images come from distinct episode records and show
selected states within the annotated event windows.

\begin{table}[H]
\caption{Six retained provisional modes. Percentages use all 480 evaluation records per domain (non-exhaustive).}
\label{tab:failure-mode-counts}
\centering\small
\begin{tabular}{@{}lrr@{}}
\toprule
Provisional mode & REAL, count (\%) & SIM, count (\%) \\
\midrule
Insertion failure & 26 (5.42) & 39 (8.13) \\
Push-induced instability & 31 (6.46) & 34 (7.08) \\
Placement/release failure & 20 (4.17) & 11 (2.29) \\
Extraction-induced disturbance & 7 (1.46) & 9 (1.88) \\
Block-grasp failure & 4 (0.83) & 10 (2.08) \\
Tool-push instability & 6 (1.25) & 7 (1.46) \\
\bottomrule
\end{tabular}

\end{table}

Insertion and direct-push instability are the two largest displayed categories
in both domains. The selected SIM records contain 39 insertion cases and
11 placement/release cases; the corresponding REAL counts are 26 and 20.
The labels describe operation outcomes and non-target structural changes.
The tabulated frequencies use the same domain denominators as Figure~\ref{fig:cross-domain-failure-analysis}.

\FloatBarrier
\section{Reproducibility and Evaluation Scope}
\label{sec:appendix-reproducibility}

\subsection{Reproducibility}

The benchmark code, policy adapters, and paper metric reference are available under
Apache-2.0 through \url{https://tower-benchmark.com/}. We provide 3D assets and 600 fixed evaluation
scenes (50 per task--height variant) at
\url{https://huggingface.co/datasets/tower-benchmark/TOWER-Assets} (CC~BY~4.0),
and 600 selected raw HDF5 simulation demonstrations (50 per configuration) at
\url{https://huggingface.co/datasets/tower-benchmark/TOWER-SimData}. Additional
training demonstrations, checkpoints, human annotation records, and an online
evaluation server are scheduled for subsequent release.

The SIM results in this paper were produced with the Isaac Sim 5.1.0 setup of
Appendix~\ref{app:simulator-implementation} under a $420\,\mathrm{s}$ episode
limit and scored from human episode labels (LHPR and ODR) using the criteria in
Appendix~\ref{sec:appendix-objective-criteria}. Because the public benchmark
runs on Isaac Sim 6.1 with automatic state-based scoring and shorter per-task
deadlines, results obtained with the public runtime should be reported
separately from the human-scored cohort in this paper.

\subsection{Evaluation Scope}

The evaluation covers six rigid-block task families at two tower heights under
controlled workspace lighting and geometry, with four policy architectures
trained and evaluated within each domain under shared task definitions and
scoring criteria.

\end{document}